\documentclass{article} % For LaTeX2e
\usepackage{iclr2027_conference,times}

\usepackage{amsmath,amsfonts,bm}

\def\eqref#1{equation~\ref{#1}}
\def\1{\bm{1}}

\DeclareMathAlphabet{\mathsfit}{\encodingdefault}{\sfdefault}{m}{sl}
\SetMathAlphabet{\mathsfit}{bold}{\encodingdefault}{\sfdefault}{bx}{n}

\usepackage{hyperref}
\usepackage{url}

\usepackage[utf8]{inputenc} % allow utf-8 input
\usepackage[T1]{fontenc}    % use 8-bit T1 fonts
\usepackage{hyperref}       % hyperlinks
\usepackage{url}            % simple URL typesetting
\usepackage{booktabs}       % professional-quality tables
\usepackage{amsfonts}       % blackboard math symbols
\usepackage{nicefrac}       % compact symbols for 1/2, etc.
\usepackage{microtype}      % microtypography
\usepackage{xcolor}         % colors

\usepackage{algorithm}
\usepackage{algorithmic}
\usepackage{multirow}
\usepackage{amsmath}
\usepackage{amssymb}
\usepackage{mathtools}
\usepackage{amsthm}
\usepackage{subcaption}

\title{Enhancing Reinforcement Learning for Autonomous Driving with Outcome-Related Reward Shaping}

\iclrfinalcopy

\author{Siyuan~Chen \\
The University of Tokyo \\
\texttt{alsachai@g.ecc.u-tokyo.ac.jp} \\
\And
Lei~Ma \\
The University of Tokyo\\ University of Alberta \\
\texttt{ma.lei@acm.org} 
}

\begin{document}

\maketitle

\begin{abstract}
Designing effective reward functions for autonomous driving remains a major challenge since high-level human driving concepts are difficult to translate into precise numerical signals. While current approaches attempt to address this using expert-designed rewards or semantic signals from language models, these approximations often fail to align with the actual physical outcomes of the driving task. To address this, we propose a reward shaping method utilizing empirical environment outcomes as the evaluation target. Our approach introduces Outcome-Derived State Evaluation (ODSE), a state evaluator learned from reference trajectories by using trajectory-level terminal outcomes as supervised targets for visited states. By integrating these evaluations through the potential-difference formulation of Potential-Based Reward Shaping (PBRS), we derive a dense shaping signal that improves sample efficiency while deliberately adding an explicitly characterized outcome term to the learning objective. Evaluations on the VLM-RL benchmark show that our method outperforms state-of-the-art reward models, thereby demonstrating that outcome-related signals can successfully enhance training effectiveness and establish a more robust driving strategy across diverse scenarios.
\end{abstract}

\section{Introduction}

In recent years, the field of autonomous driving has experienced rapid growth. However, finding driving policies that are both secure and capable of generalizing across various traffic scenarios still remains a major challenge~\citep{cao2022trustworthy,feng2023dense}. Reinforcement Learning (RL) has emerged as a powerful framework for this task, enabling agents to learn end-to-end control by optimizing for long-term performance through environment interaction.

The design of the reward function is a critical component of RL learning process, as it serves as the primary signal guiding the agent's behavior. However, formulating an effective reward for autonomous driving is a difficult task, since the criteria for 'good driving' are often semantically ambiguous and difficult to formally encode into a numerical reward function. Currently, these efforts largely fall into categories such as expert-designed rewards and model-generated rewards~\citep{nie2025exploring}. Traditional expert-designed approaches~\citep{cao2022trustworthy,dosovitskiy2017carla,zhang2024chatscene}, such as Chen et al.~\citep{chen2021interpretable}, rely on a carefully balanced set of manually designed penalties for unsafe actions and rewards for desirable behaviors. More recent methods automate the reward engineering process by leveraging the reasoning capabilities of Large Language Models (LLMs) to synthesize or refine reward functions from high-level task descriptions~\citep{han2024autoreward,hazra2024revolve}. Similarly, Vision-Language Model-based (VLM) approaches~\citep{baumli2023vision,rocamonde2023vision}, such as LORD~\citep{ye2025lord} or VLM-RL~\citep{huang2025vlm}, attempt to derive reward signals by mapping visual observations to semantic goals.

Despite these advancements, existing methods primarily focus on whether an immediate state appears 'good' based on external semantic approximations (e.g., speed, center deviation), without explicitly evaluating its long-term viability for the final outcome. This creates a gap where a reward model's linguistic objectives may not fully capture the relationship between the agent's states and the actual physical outcomes. To bridge this gap, we propose a grounded approach that derives evaluation signals directly from the outcomes of an agent's experience. Specifically, we leverage a reference agent to collect state trajectories and their eventual episode outcomes, and learn the empirical relationship between intermediate states and these outcomes. By assigning trajectory-level terminal outcomes as supervised targets to visited states, we transform sparse outcome information into a state value evaluator that can provide dense, step-wise guidance to a learning agent.

In this paper, we propose a reward shaping method with outcome-related evaluations to improve the training of driving agents. Unlike semantic reward models that interpret "good driving" through high-level descriptions, our method uses a learned memory module to analyze the state trajectories and terminal scores of a reference agent. From this analysis, we derive our proposed Outcome-Derived State Evaluation (ODSE), a state evaluator learned from the historical outcomes of reference trajectories. To integrate these signals without directly accumulating absolute ODSE evaluations throughout a trajectory, we employ the potential-difference formulation of Potential-Based Reward Shaping (PBRS)~\citep{ng1999policy}, with ODSE acting as the potential function. Through this combination, we deliver dense step-wise guidance while deliberately injecting the task outcome into the learning objective as a explicitly characterized term. We evaluate our framework using the VLM-RL benchmark~\citep{huang2025vlm}, comparing it against four state-of-the-art baselines including both expert-designed~\citep{zhang2024chatscene} and model-based~\citep{hazra2024revolve,ye2025lord,huang2025vlm} reward functions. Our experimental results demonstrate that our proposed method establishes a superior and more robust driving strategy. Furthermore, our ablation studies empirically reveal that our shaping signals successfully extract and evaluate distinct driving patterns from various reference agents to effectively guide policy training.

In summary, this paper makes three contributions. First, we propose a novel reward shaping approach designed to bridge the "semantic gap" in autonomous driving by grounding evaluation signals in empirical outcomes rather than external linguistic approximations. Second, we introduce ODSE, a simple and grounded state evaluator learned from trajectory-level outcome supervision, and integrate it through the potential-difference formulation of PBRS to improve sample efficiency while keeping the change to the learning objective controlled and explicit. Third, we validate our approach on the VLM-RL benchmark against state-of-the-art expert-designed and model-generated reward functions, thereby demonstrating that outcome-related reward shaping can successfully enhance training effectiveness and establish a more robust driving strategy across diverse scenarios.

\section{Related Work}

Evaluating states and actions with effective reward signals is a pivotal challenge in reinforcement learning (RL), particularly when training agents for complex, real-world autonomous driving environments. Overcoming this requires robust reward engineering, which includes both the foundational design of the reward function and supplementary reward shaping. Currently, reward designs for autonomous driving tasks fall into three primary categories: expert-designed, LLM-based, and VLM-based reward structures.

Traditional reward engineering relies on manually crafted functions~\citep{dosovitskiy2017carla,cao2022trustworthy,chen2021interpretable,zhang2024chatscene} to balance objectives from human experts. For instance, Chen et al. designed a reward function that penalizes collisions and lane deviations while incentivizing forward velocity and steering stability~\citep{chen2021interpretable}. ChatScene~\citep{zhang2024chatscene} utilizes structured weighted sums of reward terms which encourage smooth driving behaviors (longitudinal speed, lateral acceleration, and steering control) while penalizing unsafe actions (collisions, out-of-lane driving, speeding). However, these expert-designed signals require significant domain expertise and can lead to sub-optimal policies if the reward components are poorly balanced.

To overcome the limitations of manual design, several recent frameworks~\citep{han2024autoreward,hazra2024revolve} leverage Large Language Models (LLMs) to enhance expert-designed rewards with simple rules. AutoReward~\citep{han2024autoreward} integrates Chain-of-Thought environment code analysis and task requirement decomposition to refine their reward function. Focusing exclusively on the foundational reward, REvolve~\citep{hazra2024revolve} frames reward design as an evolutionary search problem, leveraging LLMs and human feedback to iteratively create more comprehensive, human-aligned reward functions.

Another prominent trend involves using Vision-Language Models (VLMs)~\citep{rocamonde2023vision,sontakke2023roboclip,ye2025lord,huang2025vlm,fu2025minddrive,wasif2025drivemind} to derive reward signals from both visual and textual inputs. VLM-RM~\citep{rocamonde2023vision} shows that VLMs can be trained as zero-shot reward models (RM) based on linguistic goals. LORD~\citep{ye2025lord} focuses on generating negative reward shaping signals through VLMs to penalize unsafe behaviors, while VLM-RL~\citep{huang2025vlm} utilizes a Contrasting Language Goal (CLG)-as-reward paradigm, using both positive and negative language goals to generate semantic reward shaping terms.

% The primary distinction between our approach and model-based designs lies in the source of evaluation. While LLM and VLM-based methods rely on external semantic approximations of what a 'good' state looks like, which is the main difficulty of reward design questions, our method derives feedback from internal outcomes.

\section{Methodology}
\label{methodology}

\subsection{Autonomous Driving Agent}
\label{model}

The training environment for the autonomous driving agent is modeled as a Markov Decision Process (MDP) defined by the tuple $\mathcal{M} = (\mathcal{S}, \mathcal{A}, \mathcal{T}, \mathcal{R}, \gamma)$. Here, $\mathcal{S}$ and $\mathcal{A}$ denote the state and action spaces, respectively. $\mathcal{T}: \mathcal{S} \times \mathcal{A} \to \Delta(\mathcal{S})$ represents the state transition function, where $\Delta(\mathcal{S})$ denotes the set of probability distributions over $\mathcal{S}$. The reward function $\mathcal{R}: \mathcal{S} \times \mathcal{A} \times \mathcal{S} \to \mathbb{R}$ maps transitions to local rewards based on the current state $s_t$, the action $a_t$, and the subsequent state $s_{t+1}$. The agent's objective is to learn an optimal policy $\pi: \mathcal{S} \to \Delta(\mathcal{A})$ that maximizes the expected discounted return: 
$ G(\pi) = \mathbb{E}_{\pi} \left[ \sum_{t=0}^{T} \gamma^t R_t \right]$,
where $\gamma \in [0, 1]$ is the discount factor and $T$ represents the terminal step of an episode.

\subsection{Overview}
\label{overview}

\begin{figure*}[t]
    \centering
    \includegraphics[width=0.9\linewidth, height=0.4\linewidth]{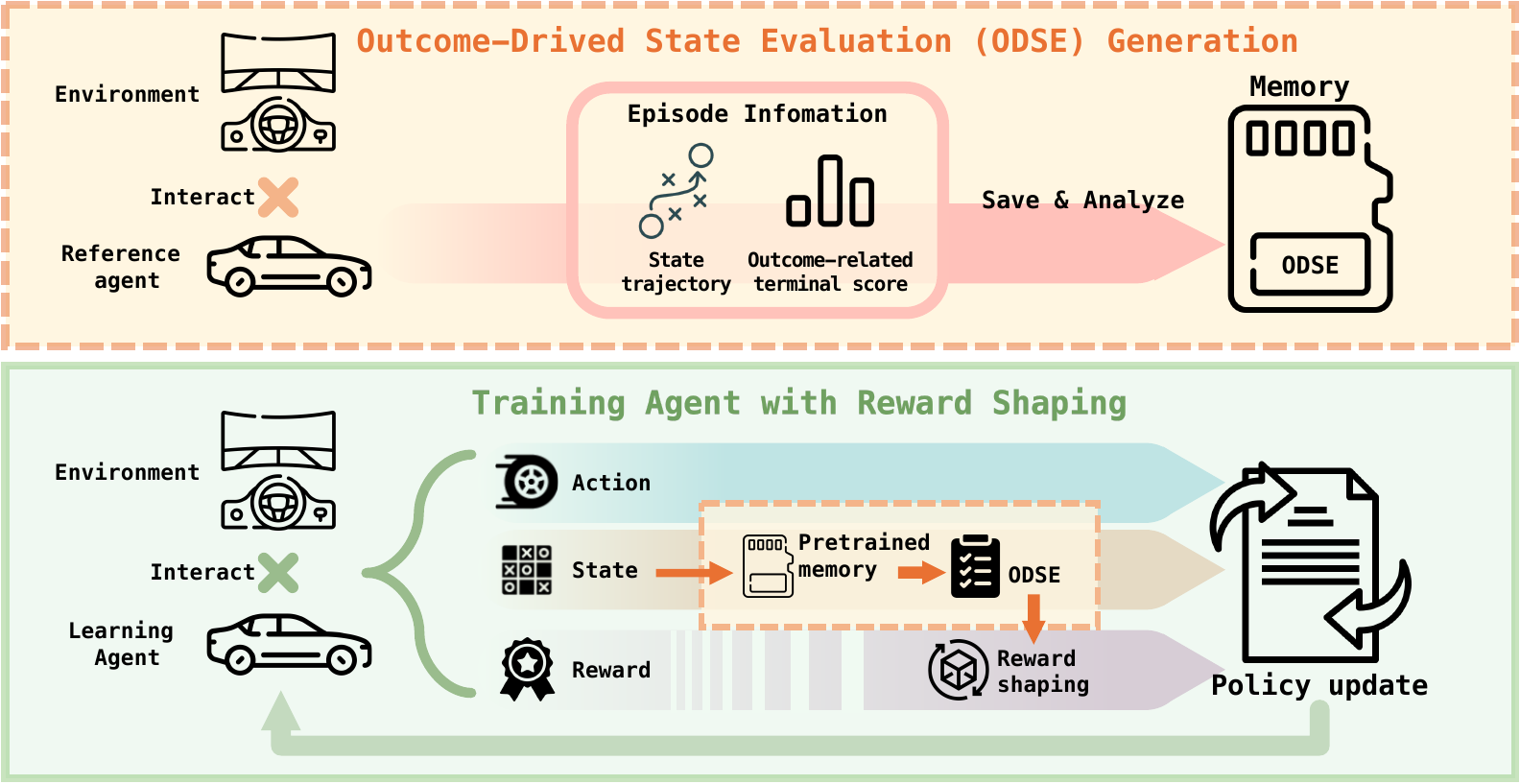}
    \caption{The overview of the driving agent training with our ODSE-based reward shaping. A detailed description of this figure is provided in Section~\ref{overview}.}
    \label{fig:workflow}
\end{figure*}

In this paper, we propose a reward shaping method that leverages Outcome-Derived State Evaluation (ODSE) to enhance the learning of end-to-end autonomous driving policies. As shown in Figure~\ref{fig:workflow}, our training framework is separated into two distinct stages: the generation of ODSE and the subsequent training of the driving agent with reward shaping. During the generation stage, a reference driving agent is implemented to interact with the environment to collect extensive episode information, specifically capturing state trajectories and outcome-related terminal scores. This data is then analyzed and stored in a specialized Memory module, which generates the ODSE by correlating historical state sequences with their eventual outcomes.

In the training stage, this pre-trained memory is integrated into the learning loop to provide step-wise guidance. As the learning agent interacts with the environment, the memory module provides the corresponding ODSE for each visited state, which the reward shaping module then uses to augment the local environmental rewards. In the following, we mainly elaborate on the details of the ODSE generation and ODSE-based reward shaping procedure.

\subsection{Outcome-Derived State Evaluation Generation}
\label{ODSE}

Previous end-to-end autonomous driving policy learning methods primarily rely on expert-designed or language model-based rewards. While these functions evaluate states based on specific physical constraints (e.g., vehicle distance, speed, center deviation), they do not contain direct information regarding whether a given state will lead to successful goal fulfillment in future steps. The most intuitive way to address this is through a sparse reward simply rewarding route completion and penalizing failures. However, this approach has proven ineffective for training drivable autonomous systems~\citep{cao2022trustworthy}, as the feedback is far too infrequent to guide continuous, complex maneuvers. Instead, our key insight is to use the outcome signal as a supervised target rather than a reward. As a reward the outcome appears only once per episode, but as a target it can be assigned to every state in the episode, so the statistical relationship can be learned by plain supervision.

As illustrated in Figure~\ref{fig:workflow}, we utilize a memory to collect and store episode trajectories. Let an episode $\tau$ consist of a state trajectory $\tau = \{s_1, s_2, \ldots, s_T\}$, where $s_T$ denotes the terminal state. Upon termination, an outcome-related terminal score $sc(\tau)$ is assigned to characterize the episode's performance (e.g., success or failure in reaching a predefined goal). To evaluate the states within $\tau$, we assign the same $sc(\tau)$ to every single state in the episode $\tau$ and save these state-label pairs in the memory. In this way, an episode that provides only one training signal as a reward provides one labeled state per step as supervision. Over multiple episodes, this memory effectively forms a dataset $\mathcal{D}$ of collected trajectories. Within this memory, the quality of a specific state $s$ can be quantified as the average terminal score of all episodes that included $s$. We define this metric as the \textbf{Outcome-Derived State Evaluation (ODSE)}:

\vspace{-5pt}
\begin{equation}
\label{eq:ODSE}
    \tilde{V}(s) = \frac{\sum_{\tau_i \in \mathcal{D}} \mathbb{I}(s \in \tau_i) \cdot sc(\tau_i)}{\sum_{\tau_i \in \mathcal{D}} \mathbb{I}(s \in \tau_i)},
\end{equation}
\vspace{-5pt}

where $\tilde{V}(s)$ represents the ODSE for state $s$, $sc(\tau_i)$ is the terminal score of episode $\tau_i$ and $\mathbb{I}(s \in \tau_i)$ is an indicator that equals 1 if state $s$ is visited in episode $\tau_i$, and 0 otherwise. Formally, the ODSE is a Monte Carlo (MC) estimate of the reference policy’s expected outcome under a non-discounted ($\gamma = 1$) setting where the terminal score is the only reward. In this setting, the return from every state equals the terminal score of its episode, so the step-wise MC value estimation of the reference collapses into a supervised regression on state-label pairs and is off-policy with respect to the learning agent.

Technically, we implement the ODSE generation with a neural network-based memory. This architecture consists of a Transformer encoder~\citep{vaswani2017attention} followed by a multi-layer perceptron (MLP). Once an episode ends, the states within the episode are encoded into latent representations by the Transformer, and the MLP is trained by regression to predict the episode terminal score from each representation. We adopt this specific design for two primary reasons. First, the Transformer encoder can efficiently process the high dimensionality of states inherent in autonomous driving environment. Second, it bridges a critical gap between theory and practice: while ODSE theoretically requires averaging over identical states, the vastness of the state space makes some state revisitings highly improbable. By learning to generalize across similar latent representations, the network overcomes this limitation by functioning as a learned k-Nearest Neighbors aggregation process. The pseudo-code of memory training and the implementation details are shown in Appendix~\ref{Memory Details}. We also study its sensitivity to the choice of reference agent in Section~\ref{ablation_agent}, and measure the accuracy of the learned evaluation on held-out rollouts and compare whether it or the local reward better distinguishes successful routes from failed ones in Appendix~\ref{app:evaluator}.

\subsection{Reward Shaping with Outcome-derived State Evaluation}
\label{PBRS}
To incorporate the ODSE into training, directly adding its values to the reward appears straightforward, but such an approach can introduce training instability. To address this, we adopt the potential-difference structure of Potential-Based Reward Shaping (PBRS)~\citep{ng1999policy} to control the incorporation of ODSE by avoiding the accumulation of absolute state evaluations throughout a trajectory. Formally, the potential-based shaping term $\delta(s_t)$ is calculated as:

\vspace{-5pt}
\begin{equation}
\label{eq:shaping_term}
    \delta(s_t) =
    \begin{cases} 
        \gamma \tilde{V}(s_{t+1}) - \tilde{V}(s_t) & \text{if } s_{t} \text{ is non-terminal} \\
        0 & \text{if } s_{t} \text{ is terminal}
    \end{cases}
    ,
\end{equation}
\vspace{-5pt}

where $\tilde{V}$ is the ODSE function and $\gamma$ is the discount factor defined in Section~\ref{model}. For brevity, we refer to this formulation as \textbf{PBRS} hereafter. The revised reward $r'_t$ is subsequently formulated as:

\vspace{-5pt}
\begin{equation}
\label{eq:reward_shaping}
    r'_t = r_t + \epsilon \cdot \delta(s_t),
\end{equation}
\vspace{-5pt}

where $r_t$ is the local reward, and $\epsilon$ is the coefficient of the reward shaping.

For an episode, the cumulative impact of the shaping on the discounted return is the difference $\epsilon \cdot (\gamma^{T-t} \tilde{V}(s_T) - \tilde{V}(s_t))$, which contains two parts with different roles. The state part $\tilde{V}(s_t)$ only depends on the current state, so it works as a value baseline~\citep{williams1992simple} that does not change the expected policy gradient. The terminal part $\gamma^{T-t}\tilde{V}(s_T)$ adds the predicted terminal outcome to the learning objective with a small weight $\epsilon$. Unlike the standard use of PBRS, which sets the terminal potential to zero so that the objective stays unchanged, we keep the terminal evaluation as the exact outcome term injected into the objective. The theoretical analysis is shown in Appendix~\ref{proof_ODSE} and an ablation of the two parts in Section~\ref{ablation_decompose}. We also share the pseudo-code in Algorithm~\ref{algo:PBRS_revision} in Appendix~\ref{Memory Details}.

% \begin{algorithm}[tb]
%     \caption{Reward Shaping with ODSE}
%     \label{algo:PBRS_revision}
%     \begin{algorithmic}[1]
%         \STATE \textbf{Input}: $E$: Environment, $M$: Pre-trained ODSE Memory
%         \STATE \textbf{Parameter}: $\epsilon$: Revision Coefficient
%         \STATE \textbf{Output}: Revised transition $(s_t, a_t, r'_t, s_{t+1})$
        
%         \WHILE{Target Agent interacts with $E$}
%             \STATE Observe current transition $(s_t, a_t, r_t, s_{t+1})$
%             \STATE Query evaluations $\tilde{V}(s_{t}) \gets M(s_t)$ and $\tilde{V}(s_{t+1}) \gets M(s_{t+1})$
            
%             \IF{$s_t$ is non-terminal}
%                 \STATE $\delta(s_t) \gets \gamma \tilde{V}(s_{t+1}) - \tilde{V}(s_{t})$ 
%             \ELSE
%                 \STATE $\delta(s_t) \gets 0$
%             \ENDIF
            
%             \STATE $r'_t \gets r_t + \epsilon \cdot \delta(s_t)$
%             \STATE \textbf{return} $(s_t, a_t, r'_t, s_{t+1})$
%         \ENDWHILE
%     \end{algorithmic}
% \end{algorithm}

% The practical implementation of the reward engineering process with ODSE is detailed in Algorithm~\ref{algo:PBRS_revision}. During the training phase, the pre-trained memory $M$ serves as a fixed evaluator to augment the local rewards from the environment. For each transition $(s_t, a_t, r_t, s_{t+1})$, we calculate the state value differential. By querying the ODSE values for both the current and successor states, we compute $\delta(s_t)$, which is then incorporated into the original reward signal to improve the training process.

\section{Evaluation}

\subsection{Main Experiment setup}
\label{main_experiment_setup}

To evaluate the effectiveness of our proposed framework, we conduct our experiments using the VLM-RL benchmark \citep{huang2025vlm}, which is built upon the Stable-Baselines3 library \citep{raffin2021stable} and the CARLA 0.9.13 simulator \citep{dosovitskiy2017carla}. This benchmark supports end-to-end driving policy training and integrates various state-of-the-art reward design methods, ranging from expert-defined structures \citep{chen2021interpretable, cao2022trustworthy, wang2023efficient, zhang2024chatscene} to rewards generated by LLMs or VLMs~\citep{baumli2023vision, hazra2024revolve, rocamonde2023vision, ye2025lord}. The environment from the benchmark involves five distinct town maps populated with 20 CARLA autopilot-controlled vehicles to simulate realistic traffic. Navigation routes are dynamically generated with randomized start and end points. An episode is terminated if the training agent collides with an object, remains stationary for more than 90 seconds, or deviates from the road centerline by more than 3 meters. A \textbf{successful} episode is defined by the agent reaching a cumulative driving distance of 3,000 meters, which may contain multiple individual routes.

We design our main experiments to address two questions: (Q1) Does adding ODSE to a local reward significantly enhance training effectiveness? and (Q2) How does our ODSE-enhanced reward compare to state-of-the-art reward design methods?

For Q1, we utilize PPO~\citep{schulman2017proximal} and SAC~\citep{haarnoja2018soft} as base learners, both using the default benchmark local reward. We pre-train vanilla PPO and SAC agents which also serve as the vanilla baselines, and then collect $5\times10^5$ steps of trajectories from each agent, which are used to train two distinct ODSE memory modules. For ODSE training, since one episode can contain multiple routes, we use single route outcome instead of episode outcome as the terminal score. Each reference route is assigned a sparse terminal outcome score of $+1$ for success and $-1$ for failure and these scores are used only as supervision. The resulting memory modules provide shaping signals to their respective learners, denoted as MEM-PPO and MEM-SAC, using a shaping coefficient of $\epsilon=0.5$. Following standard VLM-RL protocols, agents are trained in Town 2 for $1\times10^6$ steps across three seeds. Note that each memory is trained once and shared by all runs that use it, so the collection is a one-time cost and all methods are trained and compared under the same learner budget. We also provide the parameter analysis for the memory training steps and shaping coefficient in Appendix~\ref{parameter analysis}, and the cross-town training and evaluation in Appendix~\ref{app:cross-town}.

For Q2, we compare our approach against four representative baselines from the VLM-RL benchmark: expert-designed ChatScene \citep{zhang2024chatscene}, LLM-based REvolve \citep{hazra2024revolve}, VLM-based LORD \citep{ye2025lord}, and VLM-RL \citep{huang2025vlm}. While ChatScene and REvolve utilize their own generated local rewards, VLM-RL and LORD share a common local reward and apply their respective proposed shaping terms. This is also the benchmark local reward used for the PPO, SAC, MEM-PPO, and MEM-SAC experiments in Q1. All Q2 methods use the SAC backbone to ensure a fair comparative analysis.

% \subsection{Evaluation Metrics}

To comprehensively evaluate the baselines and our method, we utilize the quantitative metrics from VLM-RL benchmark. For driving efficiency assessment, we measure the average speed \textbf{(AS)} maintained by the vehicle throughout episodes, the route completion \textbf{(RC)} which represents the number of successfully completed routes during one episode, and the total traveled distance \textbf{(TD)} which captures the cumulative distance covered by the vehicle during each episode. For safety performance evaluation, the fundamental collision rate \textbf{(CR)} measures the percentage of episodes containing collision events and collision speed \textbf{(CS)} measures the speed of the agent at the moment of the collisions. We further measure the success rate \textbf{(SR)}, defined as the percentage of \textbf{individual routes} successfully completed to the destination.

\begin{figure*}[t]
\centering
\includegraphics[width=.8\linewidth]{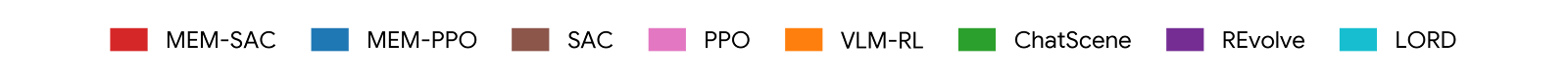}
\begin{subfigure}{\textwidth}
    \centering
    \includegraphics[width=0.15\textwidth]{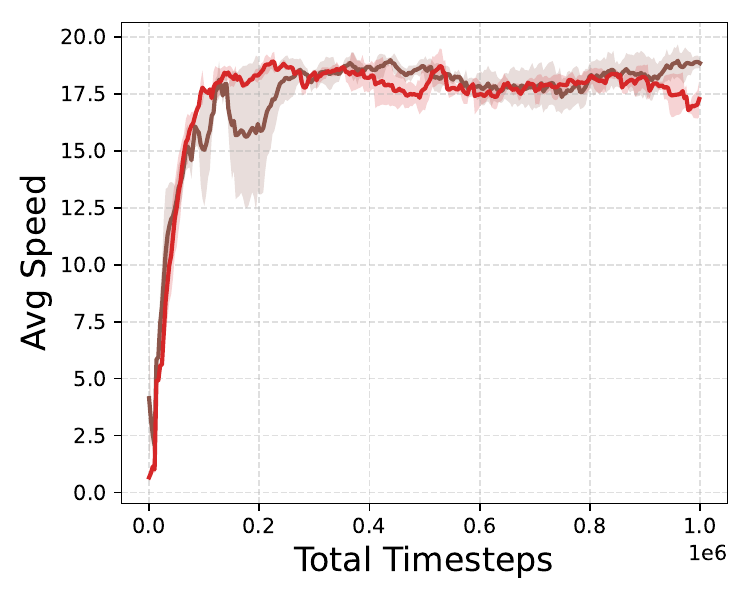}\hfill
    \includegraphics[width=0.15\textwidth]{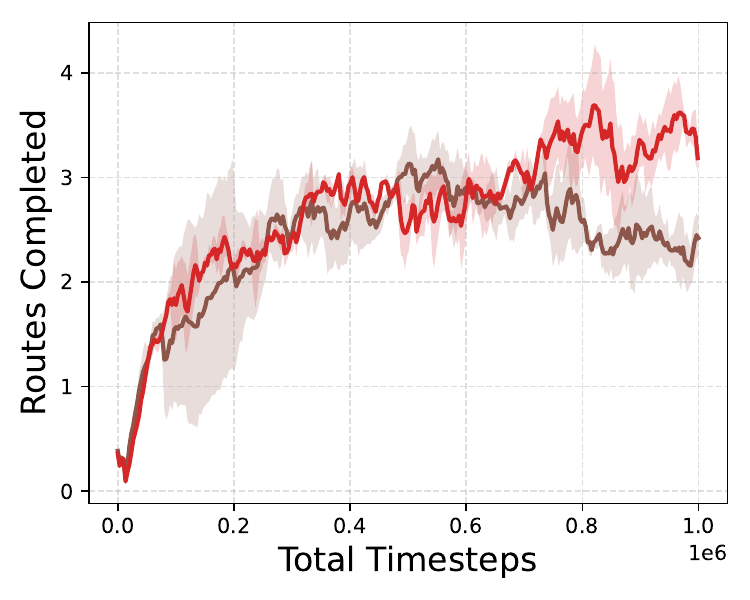}\hfill
    \includegraphics[width=0.15\textwidth]{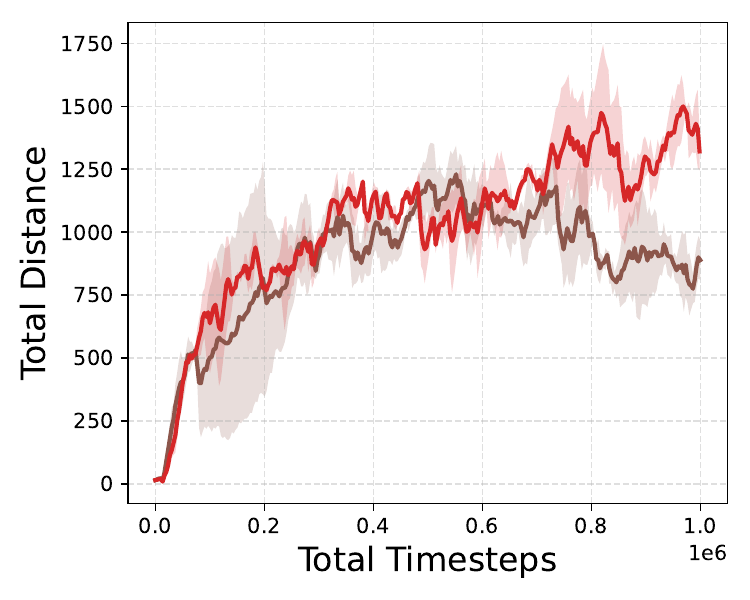}\hfill
    \includegraphics[width=0.15\textwidth]{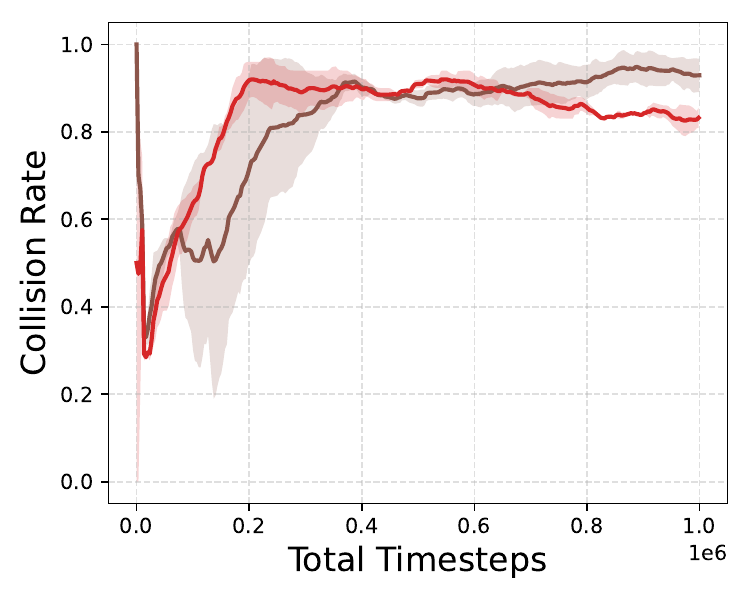}\hfill
    \includegraphics[width=0.15\textwidth]{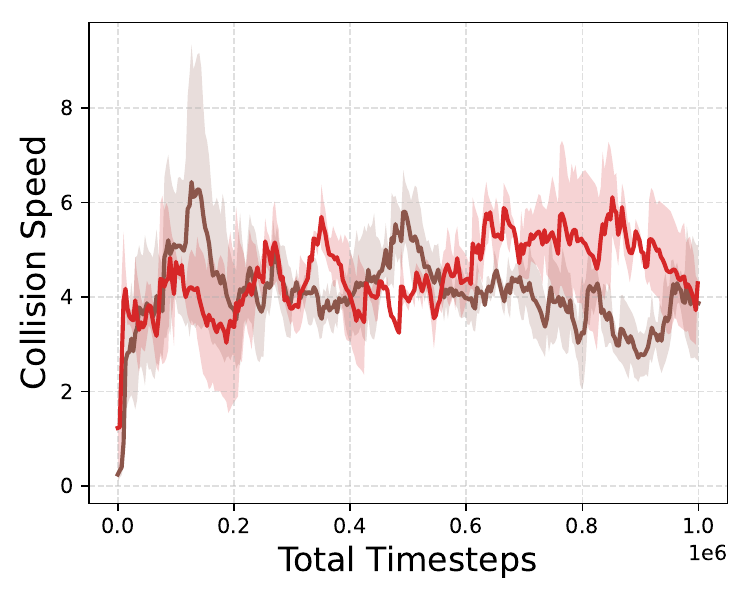}\hfill
    \includegraphics[width=0.15\textwidth]{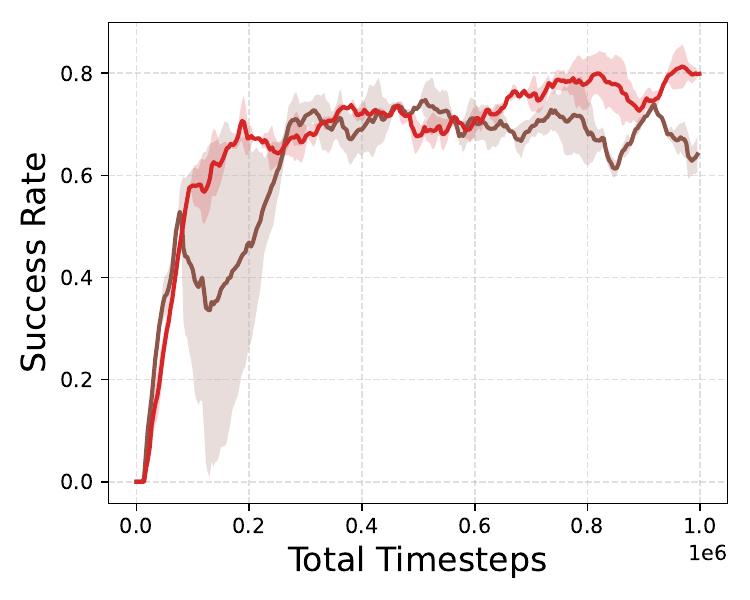}
    \caption{Performance comparison between MEM-SAC and SAC, categorized by Average Speed, Route Completion, Total Distance, Collision Rate, Collision Speed, and Success Rate.}
    \label{fig:mainresults_SAC}
\end{subfigure}

\medskip
\begin{subfigure}{\textwidth}
    \centering
    \includegraphics[width=0.15\textwidth]{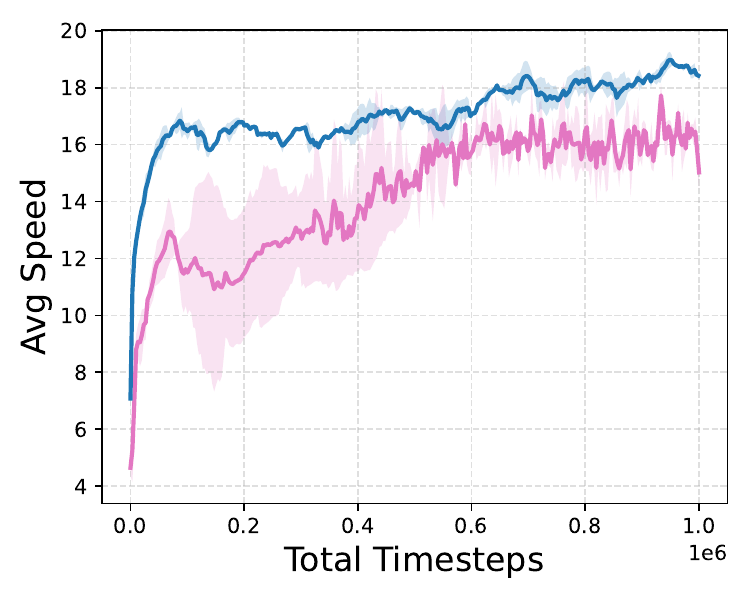}\hfill
    \includegraphics[width=0.15\textwidth]{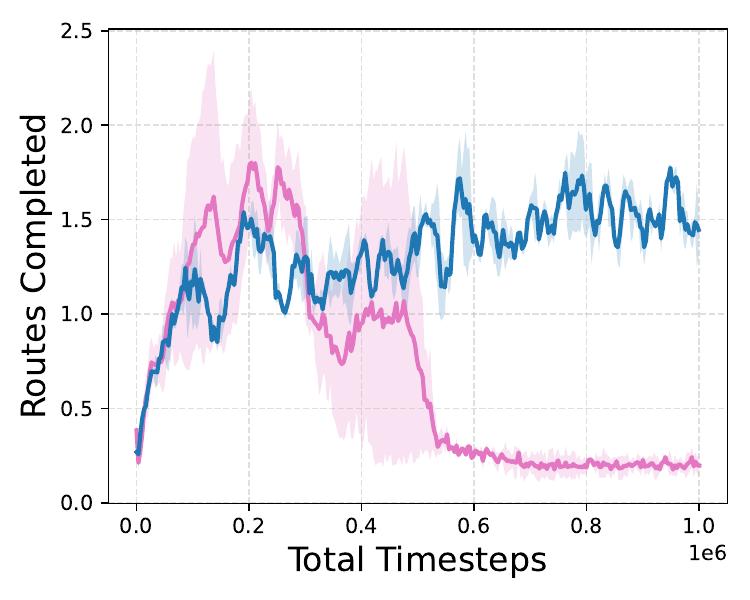}\hfill
    \includegraphics[width=0.15\textwidth]{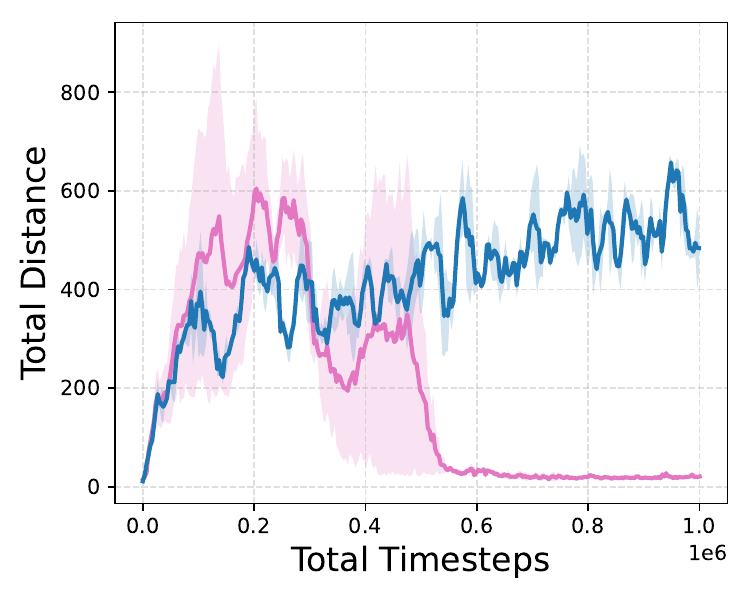}\hfill
    \includegraphics[width=0.15\textwidth]{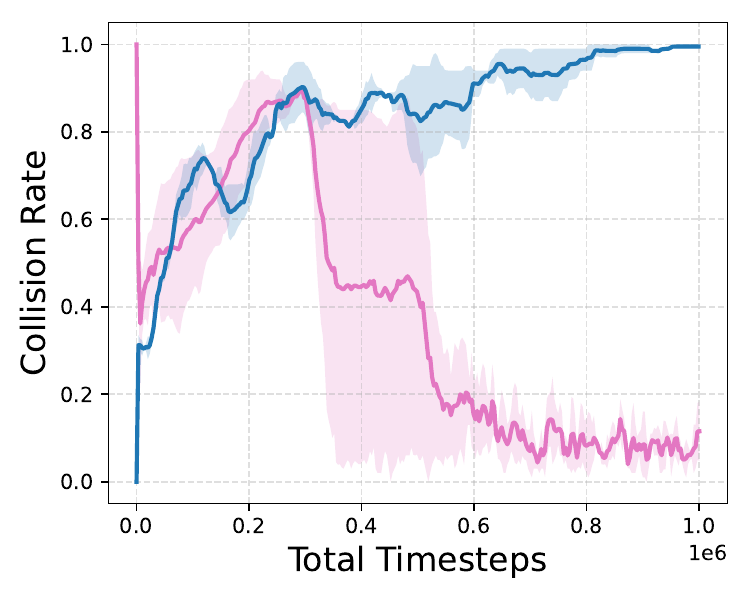}\hfill
    \includegraphics[width=0.15\textwidth]{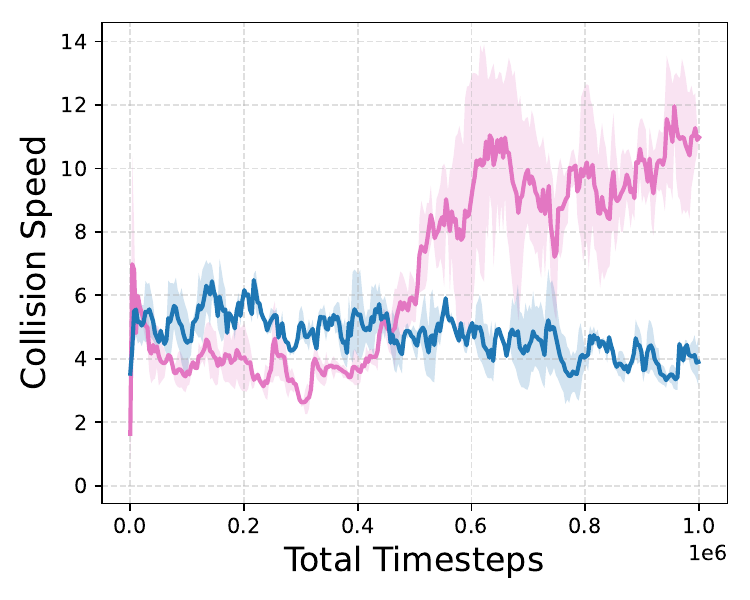}\hfill
    \includegraphics[width=0.15\textwidth]{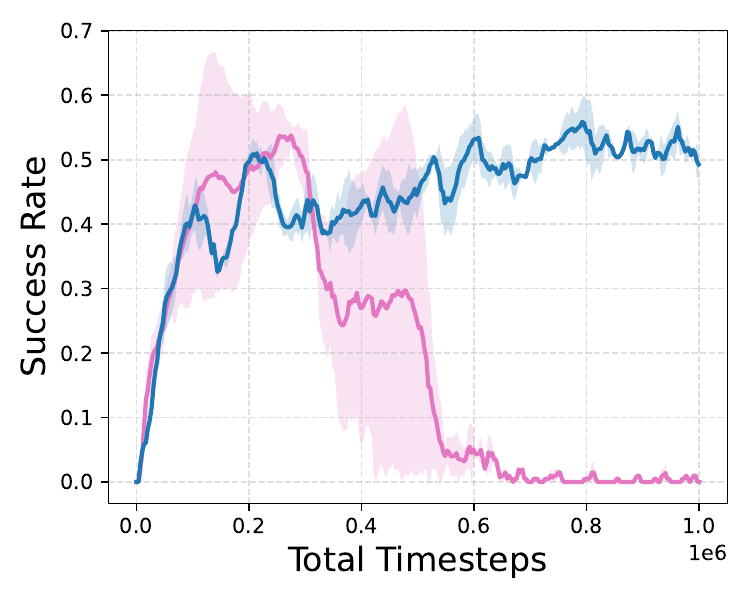}
    \caption{Performance comparison between MEM-PPO and PPO, categorized by Average Speed, Route Completion, Total Distance, Collision Rate, Collision Speed, and Success Rate.}
    \label{fig:mainresults_PPO}
\end{subfigure}

\medskip
\begin{subfigure}{\textwidth}
    \centering
    \includegraphics[width=0.15\textwidth]{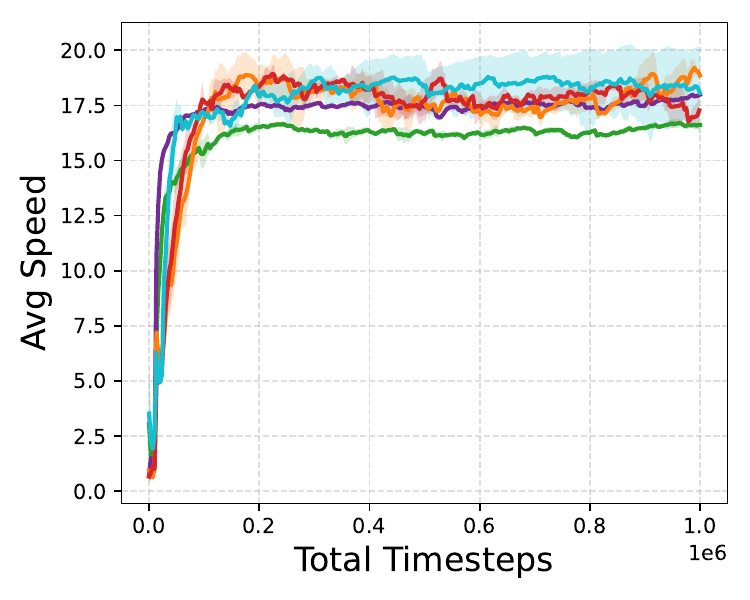}\hfill
    \includegraphics[width=0.15\textwidth]{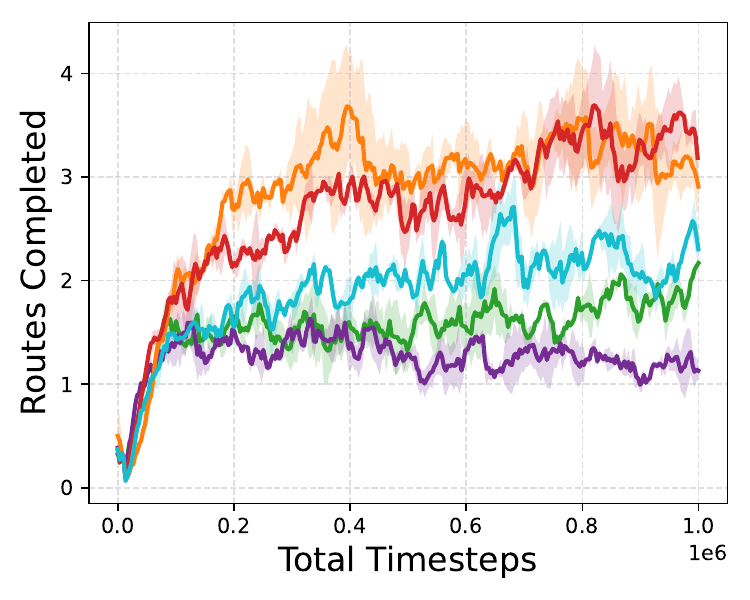}\hfill
    \includegraphics[width=0.15\textwidth]{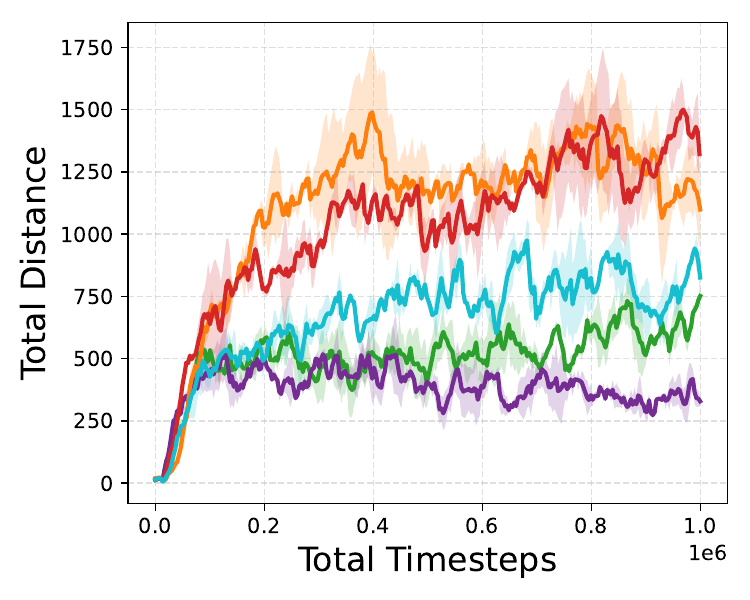}\hfill
    \includegraphics[width=0.15\textwidth]{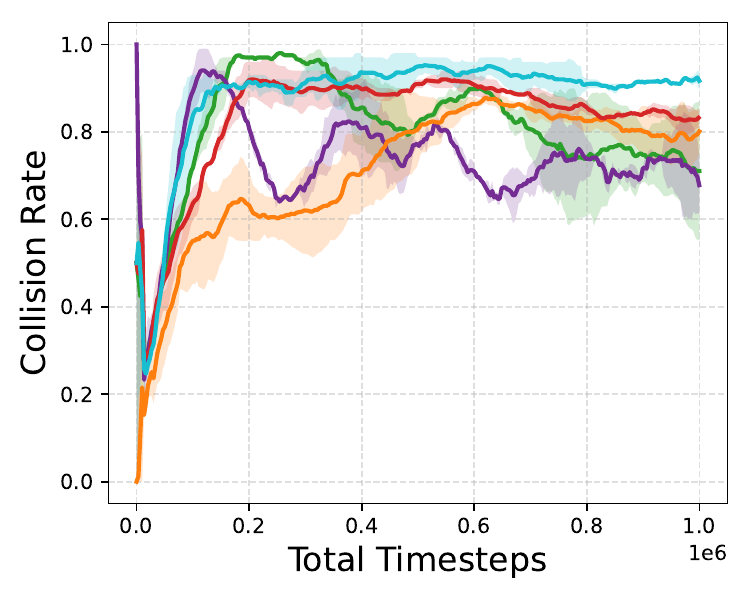}\hfill
    \includegraphics[width=0.15\textwidth]{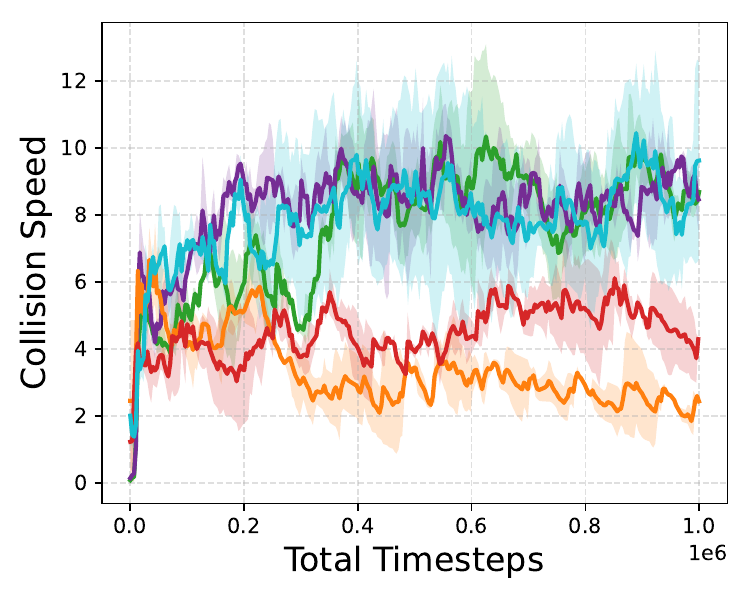}\hfill
    \includegraphics[width=0.15\textwidth]{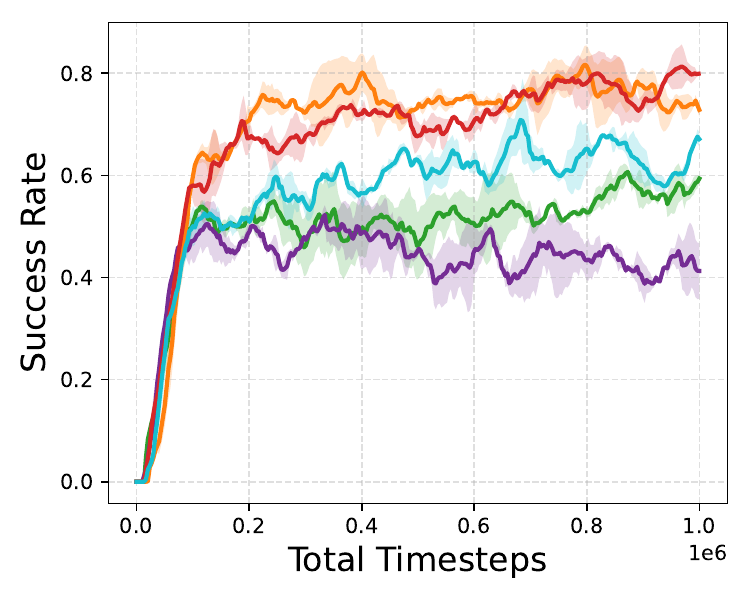}
    \caption{The performance comparison between MEM-SAC, VLM-RL, ChatScene, REvolve and LORD, categorized by Average Speed, Route Completion, Total Distance, Collision Rate, Collision Speed, and Success Rate.}
    \label{fig:mainresults_baseline}
\end{subfigure}

\caption{Performance comparison between our methods and the baselines. To reduce the influence of fluctuations at any single training step, we average each metric over the final 10\% of training for each seed and report the mean and standard deviation across three seeds. The same setting is used for the remaining figures. Details are shown in Table~\ref{main_table}.}
\label{figure:main_result}
\end{figure*} 

\subsection{Main Results}
\label{main_results}

In Figure~\ref{fig:mainresults_SAC} and Figure~\ref{fig:mainresults_PPO}, we compare the performance of our proposed methods (MEM-SAC and MEM-PPO) against their respective base learners (SAC and PPO) to answer Q1. For the PPO-based agents, vanilla PPO exhibits a low episode collision rate of $8\%$. However, this does not reflect superior safety but instead results from the agent's failure to drive. The agent frequently drives off the track, resulting in a near-zero route completion of $0.20$ and a total distance of only $19.72$m. In contrast, MEM-PPO successfully enables the agent to complete the task, achieving a route success rate of $51.8\%$ and a route completion of $1.53$. While active driving naturally leads to a higher collision rate ($99\%$), the average speed increases from $16.27$ km/h to $18.60$ km/h, and the total distance reaches $539.59$m. In the SAC-based comparison, MEM-SAC demonstrates consistent improvements across nearly all primary driving metrics, increasing the success rate from $68.5\%$ to $78.4\%$ and the route completion from $2.36$ to $3.41$. Although the average speed decreases slightly, the total distance improves from $877.40$m to $1369.75$m and the collision rate is notably reduced from $94\%$ to $84\%$. These results indicate that our outcome-derived rewards significantly enhance the effectiveness and sample efficiency for both on-policy and off-policy end-to-end training.
 
For Q2, the results of the comparison between our method (MEM-SAC) and the baselines are shown in Figure~\ref{fig:mainresults_baseline}. Compared to state-of-the-art baselines, MEM-SAC achieves superior performance in task completion and driving efficiency. Most notably, MEM-SAC reaches the highest success rate of $78.4\%$ and route completion of $3.41$, surpassing the strongest baseline, VLM-RL, which achieves $74.4\%$ and $3.15$, respectively. Other methods, such as LORD and ChatScene, exhibit lower success rates ($61.0\%$ and $56.7\%$) and cover significantly less distance per episode. Specifically, MEM-SAC maintains a total distance of $1369.75$m, whereas VLM-RL and LORD cover $1183.94$m and $766.30$m. While the increased driving activity naturally leads to a higher collision rate than more conservative baselines like REvolve ($73\%$) and ChatScene ($74\%$), the collision speed of MEM-SAC ($4.59$ km/h) is substantially lower than that of LORD ($8.71$ km/h), ChatScene ($8.81$ km/h), and REvolve ($9.01$ km/h). These results demonstrate that our outcome-derived shaping signals provide strong guidance for training an effective and efficient end-to-end driving agent.

\begin{figure*}[t]
\centering
\includegraphics[width=.65\linewidth]{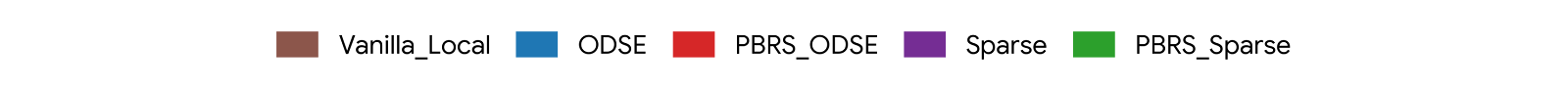}
\begin{subfigure}{\textwidth}
    \centering
    \includegraphics[width=0.15\textwidth]{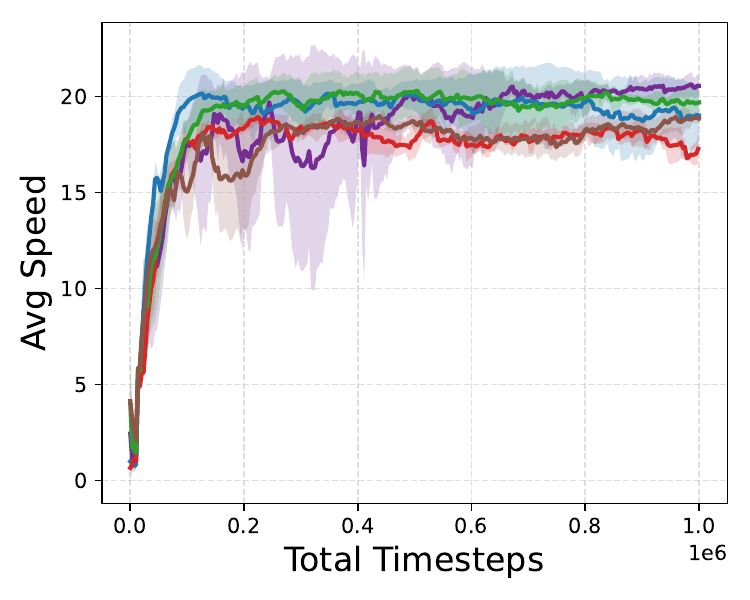}\hfill
    \includegraphics[width=0.15\textwidth]{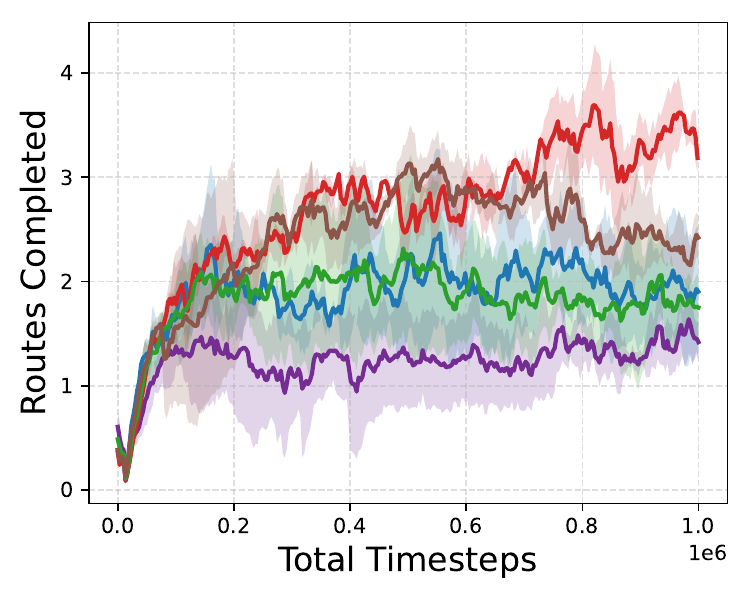}\hfill
    \includegraphics[width=0.15\textwidth]{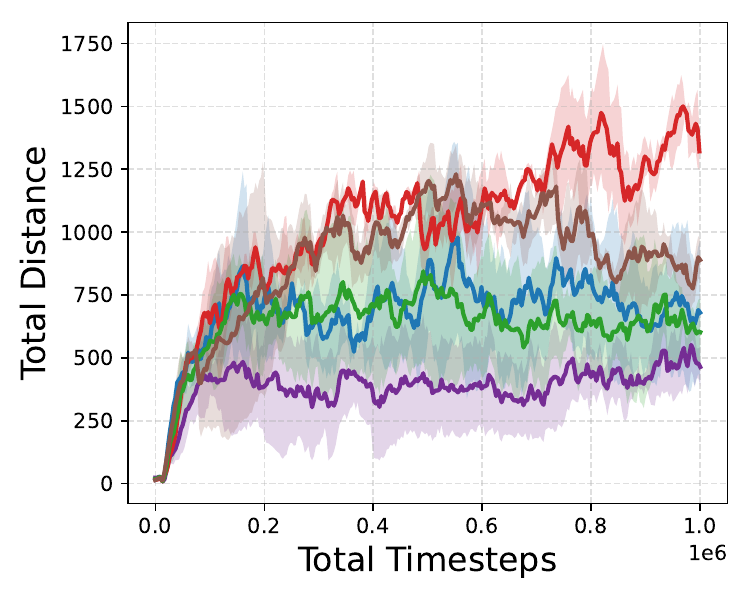}\hfill
    \includegraphics[width=0.15\textwidth]{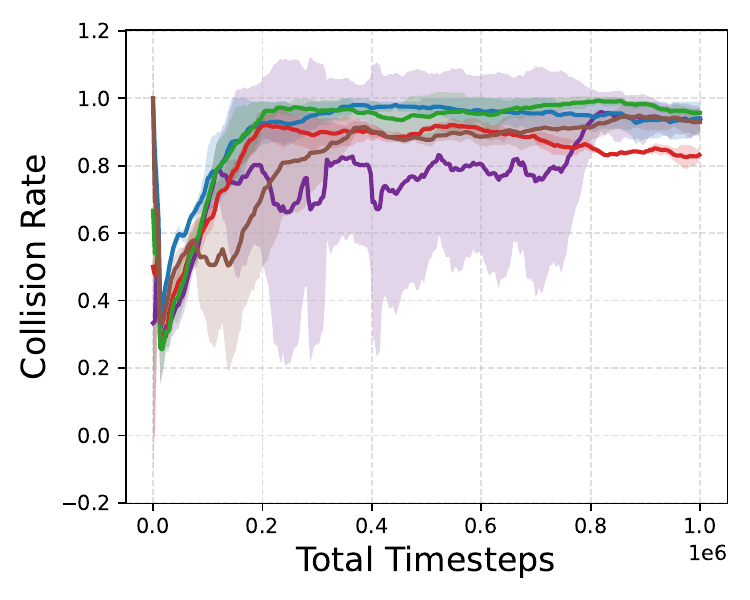}\hfill
    \includegraphics[width=0.15\textwidth]{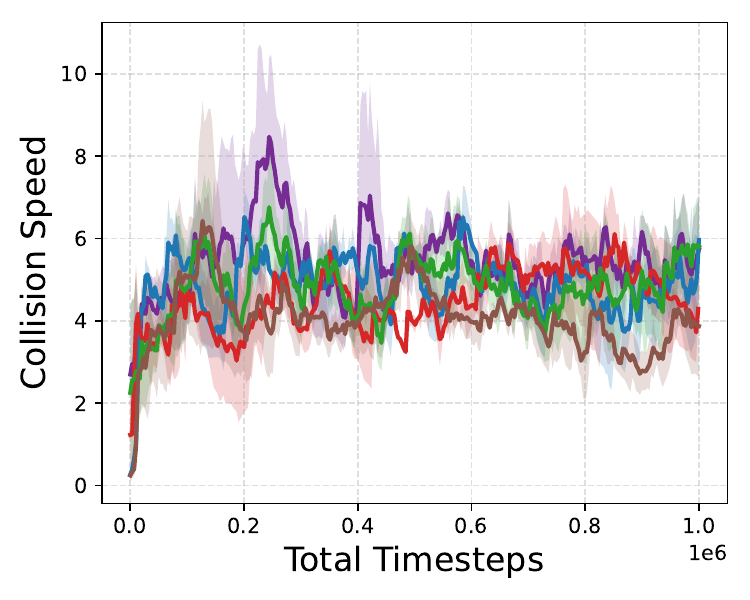}\hfill
    \includegraphics[width=0.15\textwidth]{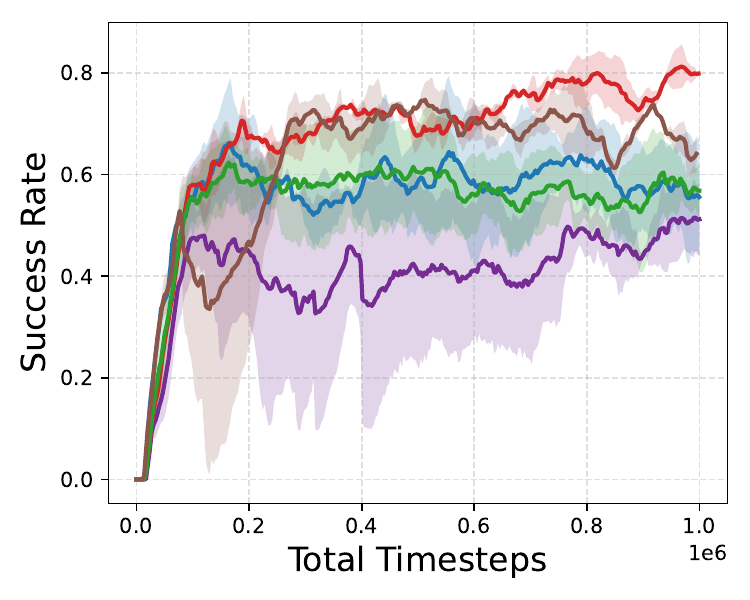}
    \caption{Performance comparison for the ablation of \textit{Vanilla\_Local}, \textit{ODSE}, \textit{PBRS\_ODSE}, \textit{Sparse} and \textit{PBRS\_Sparse}. Details are shown in Table~\ref{ablation_ODSE_table}.}
    \label{fig:ablation_odse}
\end{subfigure}

\begin{subfigure}{\textwidth}
    \centering
    \includegraphics[width=0.6\linewidth, height=0.15\linewidth]{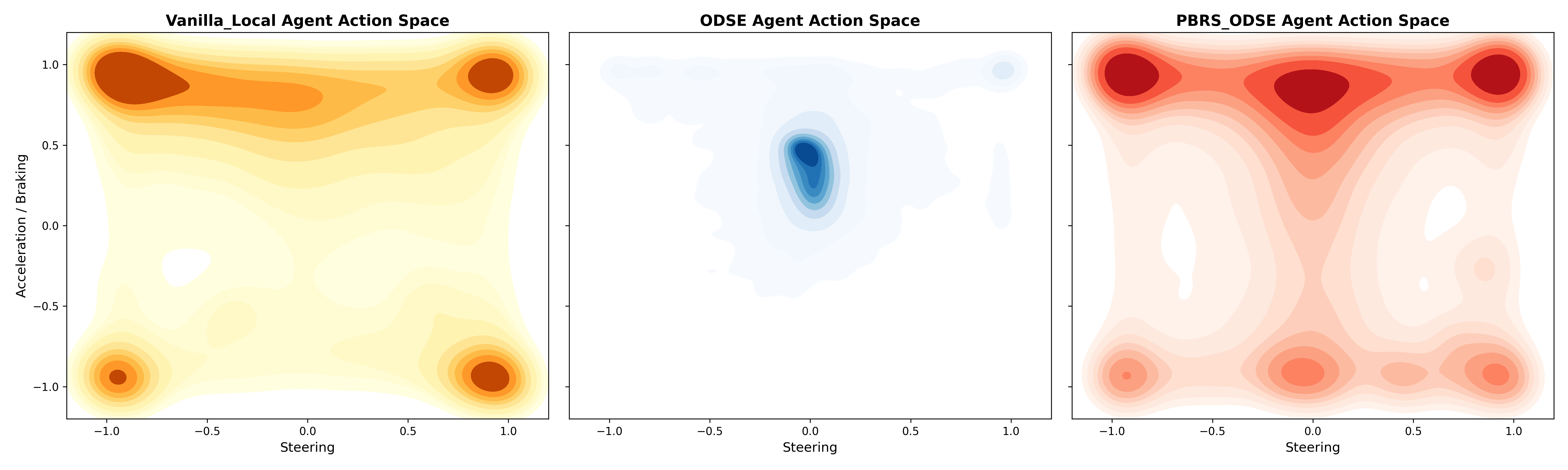}\hfill
    \caption{KDE action distribution of \textit{Vanilla\_Local}, \textit{ODSE} and \textit{PBRS\_ODSE}. The x-axis denotes steering, where 0 corresponds to driving straight. The y-axis denotes throttle, where positive values represent acceleration and negative values represent braking.}
    \label{fig:ablation_ODSE_KDE}
\end{subfigure}

\caption{Performance comparison for the ablation of ODSE and PBRS.}
\end{figure*}

\subsection{Ablation Study}

\subsubsection{Understanding the Roles of ODSE and PBRS}
\label{ablation_ODSE}

To understand why both ODSE and PBRS are needed, we compare five strategies: no reward shaping (\textit{Vanilla\_Local}), direct shaping with the SAC-ref ODSE (\textit{ODSE}), PBRS with ODSE (\textit{PBRS\_ODSE}), direct shaping with a $\pm1$ sparse outcome signal (\textit{Sparse}), and PBRS with the same sparse signal (\textit{PBRS\_Sparse}). For clarity, we use the SAC configuration detailed in Q1 as the basis for all the ablation experimental setups, including those in the remaining ablation studies. 

As shown in Figure~\ref{fig:ablation_odse}, both \textit{Sparse} and \textit{PBRS\_Sparse} remain inferior to \textit{Vanilla\_Local}, while \textit{PBRS\_ODSE} clearly improves training. Since ODSE is learned from the same terminal outcome information, this comparison shows that the benefit does not come from introducing the terminal outcomes themselves. Instead, ODSE makes this information available at intermediate states by estimating their relationship with eventual episode outcomes, providing richer guidance than the original sparse terminal signal. However, these intermediate evaluations are not effective when directly added to the reward. Compared with \textit{Vanilla\_Local}, \textit{ODSE} may reduce the success rate and total driving distance and also produces larger standard deviations. Directly adding ODSE causes its absolute state evaluations to accumulate throughout the trajectory, which can strongly modify the learning objective. PBRS instead incorporates the difference between consecutive ODSE values. As analyzed in Appendix~\ref{proof_ODSE}, the intermediate ODSE terms provide step-wise guidance while telescoping in the trajectory return, leaving only an explicitly characterized outcome-related terminal term in the learning objective. Therefore, ODSE provides informative evaluations of intermediate states, while PBRS provides a controlled way to use these evaluations during training.

To further examine how these different shaping strategies affect the learned behavior, we analyze the action distributions of \textit{Vanilla\_Local}, \textit{ODSE}, and \textit{PBRS\_ODSE}. Although ODSE evaluates states rather than actions, changing the evaluation of successor states changes the actions preferred by the learned policy. We therefore record actions across 100 episodes on fixed routes in Town 2 and generate Kernel Density Estimate (KDE) distributions over steering and throttle. As shown in Figure~\ref{fig:ablation_ODSE_KDE}, \textit{Vanilla\_Local} concentrates many actions near the boundaries of the action space, while directly injecting ODSE produces an overly centralized distribution and reduces braking behavior. \textit{PBRS\_ODSE} retains the tendency toward more centralized driving while avoiding the stronger behavioral deviation caused by direct ODSE injection. We also share the KDE action distribution comparison of using different reference agents in Appendix~\ref{app:ODSE_PBRS}. In conclusion, these results suggest that ODSE has the ability to implicitly extract driving patterns through state evaluation, and incorporating PBRS helps avoid the policy deviations that direct ODSE injection might otherwise introduce.

\begin{figure*}[t]
\centering
\includegraphics[width=.25\linewidth]{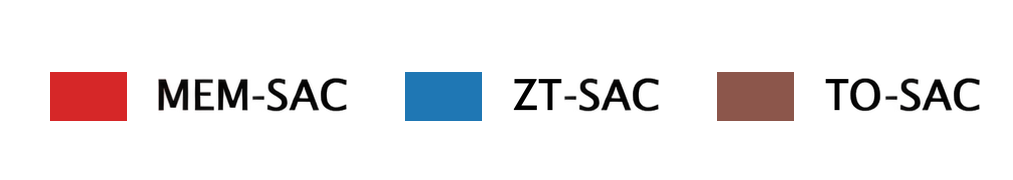}
\begin{subfigure}{\textwidth}
    \centering
    \includegraphics[width=0.15\textwidth]{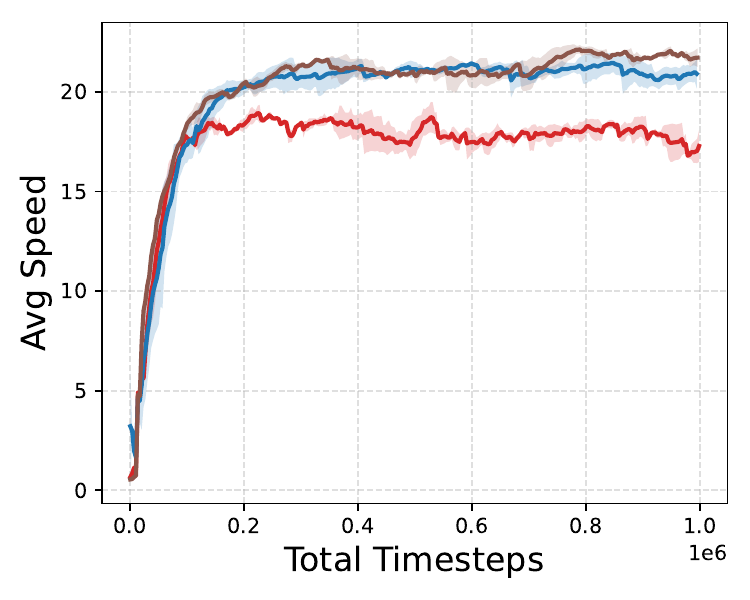}\hfill
    \includegraphics[width=0.15\textwidth]{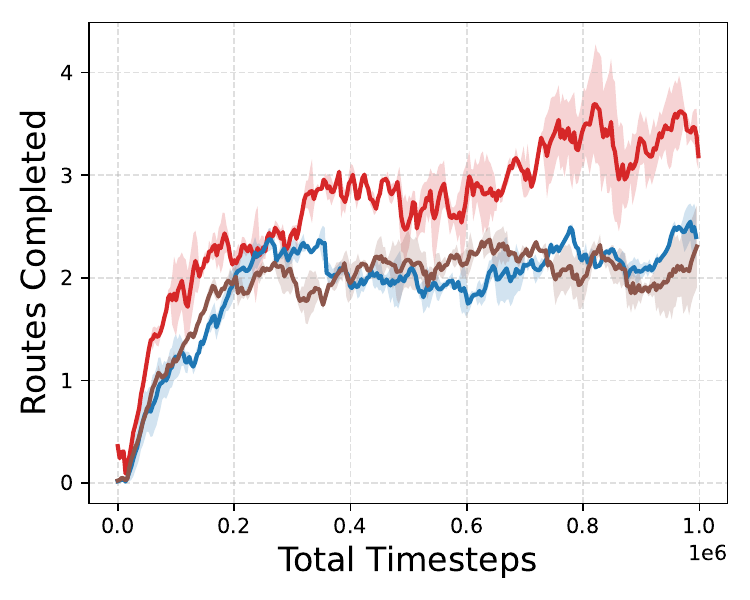}\hfill
    \includegraphics[width=0.15\textwidth]{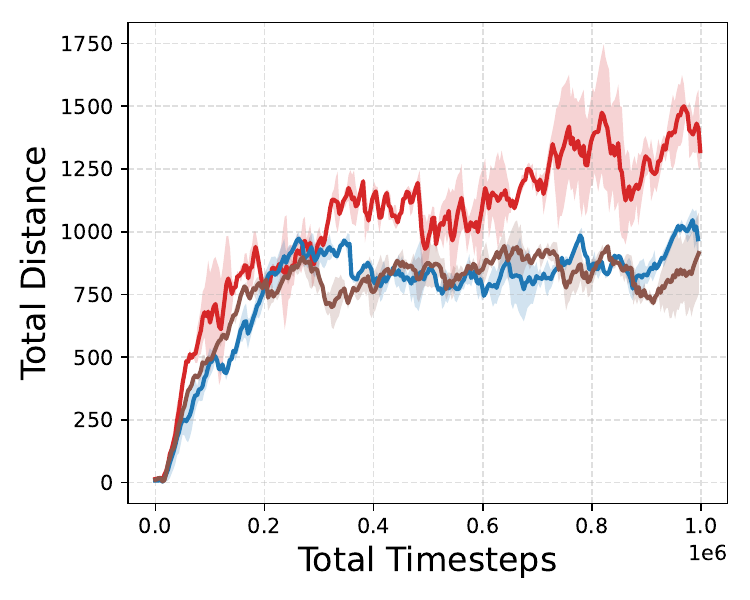}\hfill
    \includegraphics[width=0.15\textwidth]{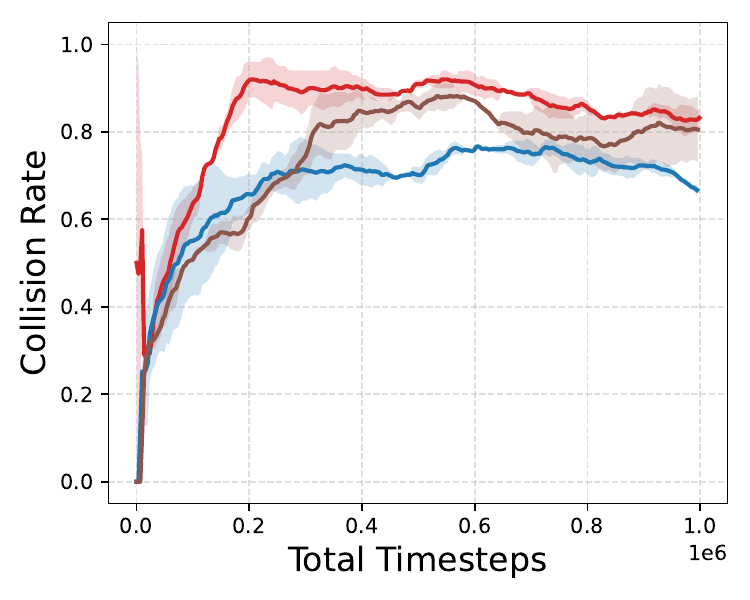}\hfill
    \includegraphics[width=0.15\textwidth]{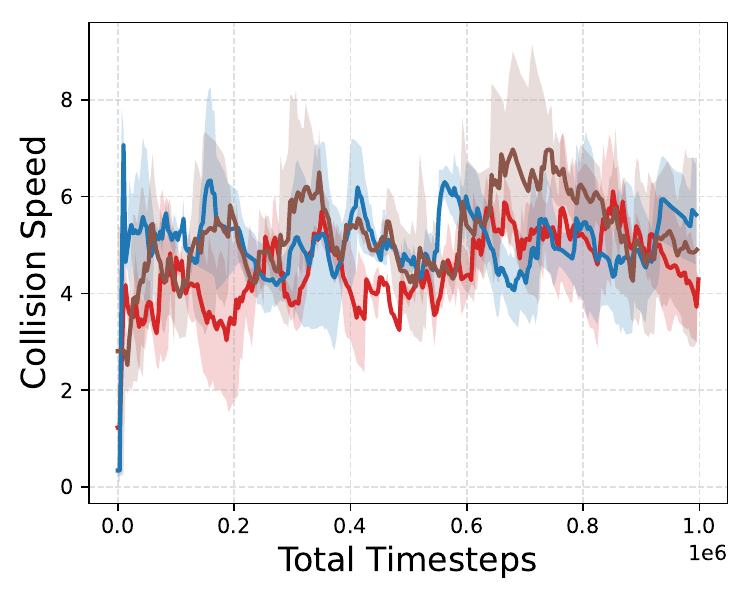}\hfill
    \includegraphics[width=0.15\textwidth]{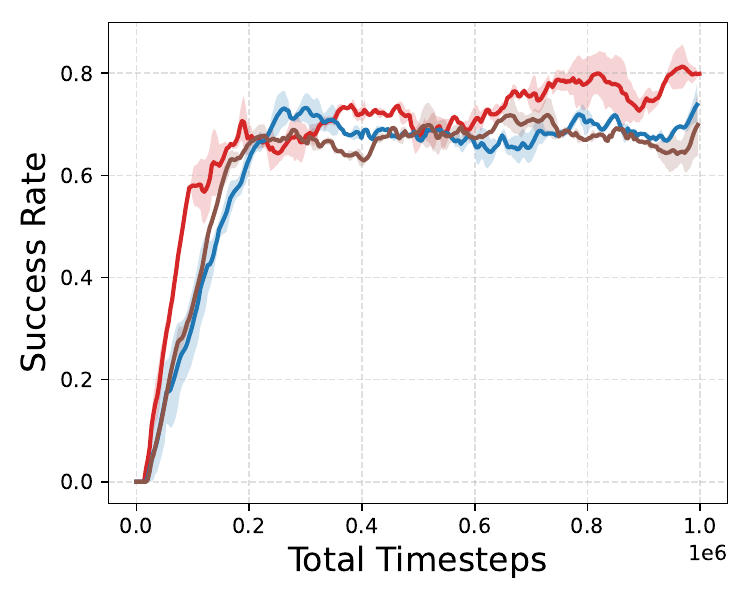}
\end{subfigure}
 
\caption{Performance comparison for the ablation of the two parts of our shaping. Details are shown in Table~\ref{ablation_terminal_table}.}
\label{fig:ablation_terminal}
\end{figure*}

\begin{figure*}[t]
\centering
\includegraphics[width=.4\linewidth]{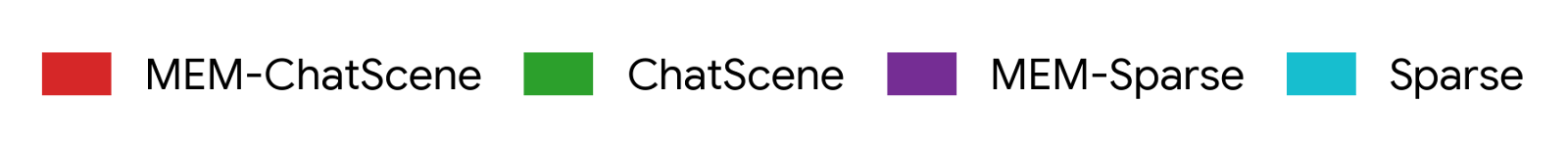}
\begin{subfigure}{\textwidth}
    \centering
    \includegraphics[width=0.15\textwidth]{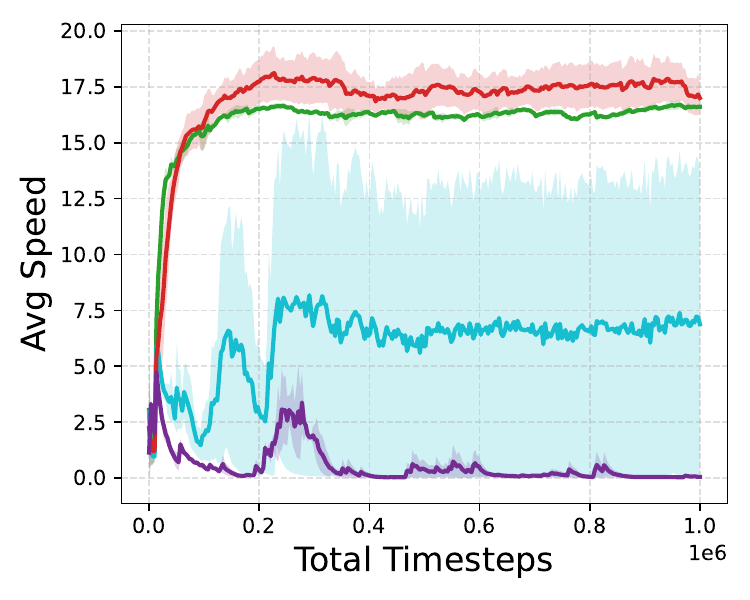}\hfill
    \includegraphics[width=0.15\textwidth]{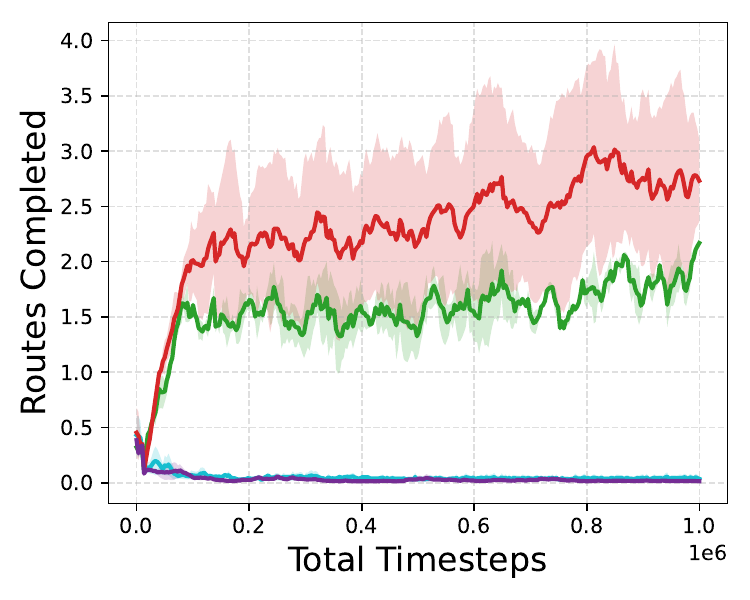}\hfill
    \includegraphics[width=0.15\textwidth]{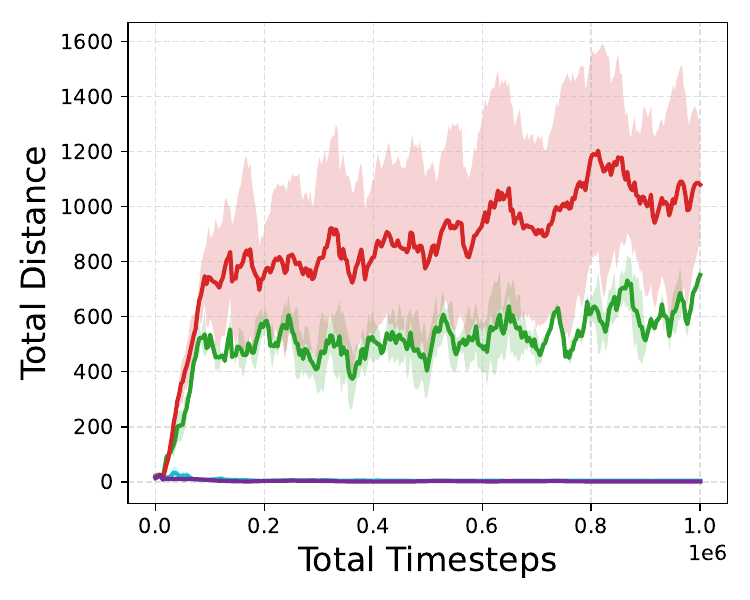}\hfill
    \includegraphics[width=0.15\textwidth]{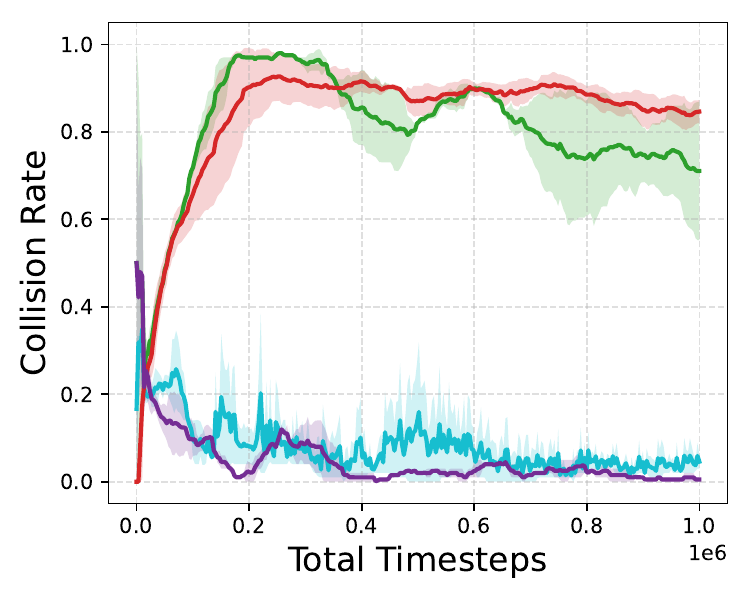}\hfill
    \includegraphics[width=0.15\textwidth]{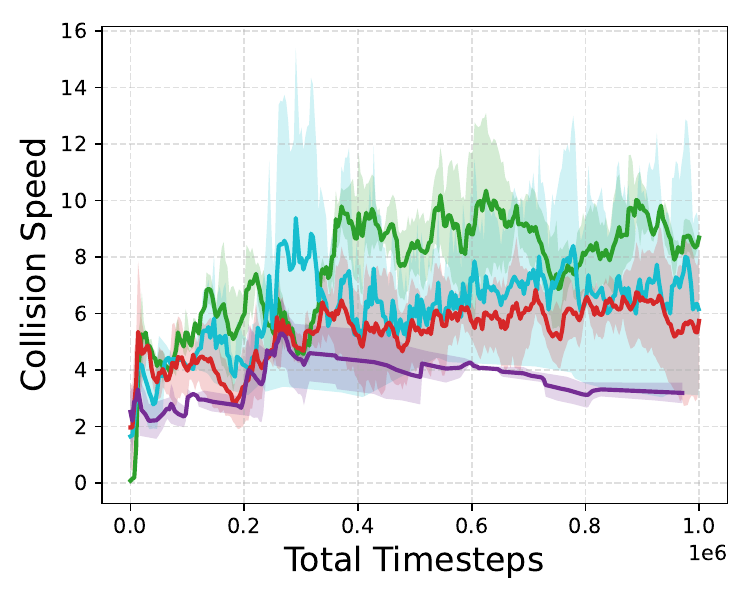}\hfill
    \includegraphics[width=0.15\textwidth]{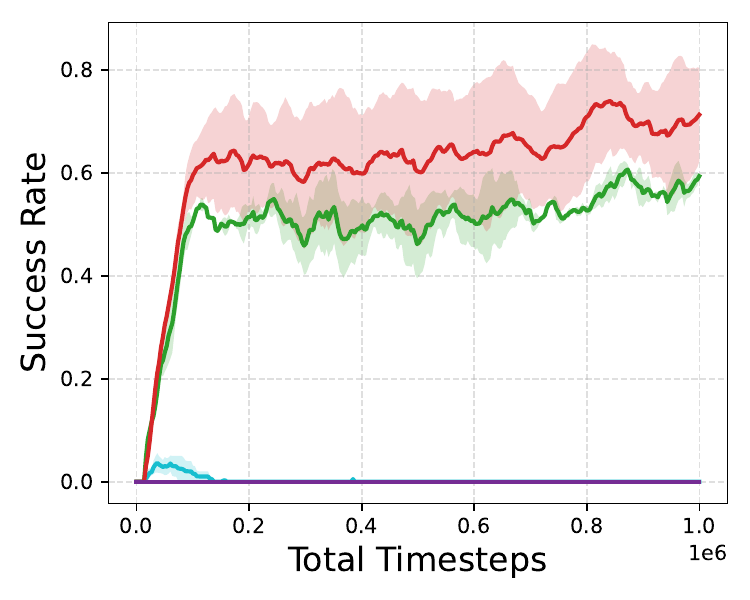}
\end{subfigure}

\caption{Performance comparison for the ablation of different local rewards. Details are shown in Table~\ref{ablation_reward_table}.}
\label{fig:ablation_local_reward}
\end{figure*}

\subsubsection{Decomposing Two Parts of the ODSE Shaping}
\label{ablation_decompose}
 
Section 4.3.1 shows which shaping strategy improves training and how it changes the driving behavior. However, as shown in Appendix~\ref{proof_ODSE}, the shaping delivers dense step-wise ODSE-based guidance and leaves an outcome term in the learning objective through the terminal evaluation, and the effect of these two parts are not explored. To separate the two effects, we train two variants of MEM-SAC. The first one is the zero-terminal variant (\textit{ZT-SAC}) which sets the potential of terminal states to zero. This cancels the outcome term and strictly preserves the optimal policy of the original MDP as the standard PBRS, so only the guidance remains. The second one is the terminal-only variant (\textit{TO-SAC}) which only shapes the final transition with $\epsilon\tilde{V}(s_T)$, so the objective change remains but no step-wise guidance is provided.
 
As shown in Figure~\ref{fig:ablation_terminal}, neither variant alone reaches the performance of our method. \textit{ZT-SAC} lowers the collision rate from $94\%$ to $70\%$, but its success rate ($69.9\%$) stays close to vanilla SAC ($68.5\%$). \textit{TO-SAC} does not improve the success rate either ($65.6\%$), since the outcome term alone appears only once per episode and remains hard to exploit. In contrast, MEM-SAC reaches $78.4\%$ with the highest route completion and total distance. These results show that the two parts work at different levels and both are necessary. \textit{ZT-SAC} keeps the original objective, and its success rate stays near vanilla SAC, so the completion improvement requires the outcome term in the objective. \textit{TO-SAC} changes the objective in the same way as our method but provides no step-wise signal and it fails to improve the learning process, so the changed objective is not effective without the dense guidance.

\subsubsection{Improving Different Local Rewards}
\label{ablation_reward}

In our main experiments, we utilize the local reward from VLM-RL and LORD. To verify our framework across diverse reward structures, we compare the original ChatScene local reward against its improved version (MEM-ChatScene), as well as a sparse local reward configured with a $\pm 1$ signal identical to our ODSE generation rules against its improved version (MEM-Sparse).

As shown in Figure~\ref{fig:ablation_local_reward}, when applied to the ChatScene reward, our framework improves the success rate from $56.7\%$ to $69.1\%$ and substantially increases the total distance. This confirms that outcome-derived signals can effectively augment diverse expert-designed reward structures. However, in the sparse reward configuration, both the vanilla baseline and MEM-Sparse converge to a "stopping" behavior, resulting in near-zero total distance. Notably, MEM-Sparse reaches this state significantly faster than the vanilla baseline, which is reflected in their respective average speeds. Since the sparse local reward is already fundamentally defined by task outcomes, the addition of outcome-derived shaping signals may not provide sufficient additional information to improve the agent's strategy. These results suggest that while our framework is effective at optimizing more informative reward structures, it does not overcome the inherent challenges of learning from strictly sparse local signals in complex driving tasks.

\begin{figure*}[t]
\centering
\includegraphics[width=.5\linewidth]{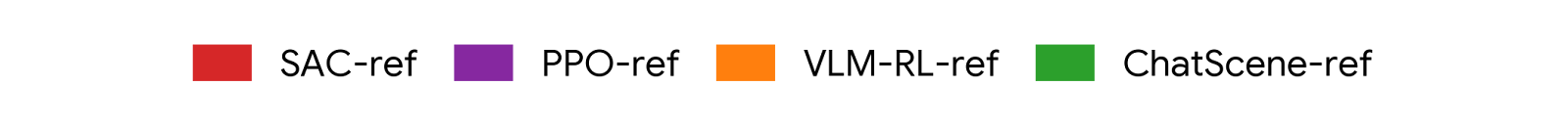}
\begin{subfigure}{\textwidth}
    \centering
    \includegraphics[width=0.15\textwidth]{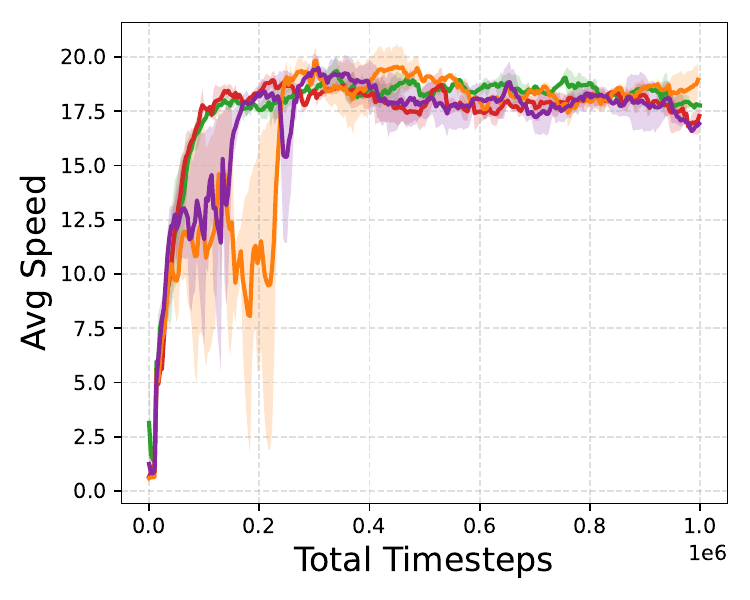}\hfill
    \includegraphics[width=0.15\textwidth]{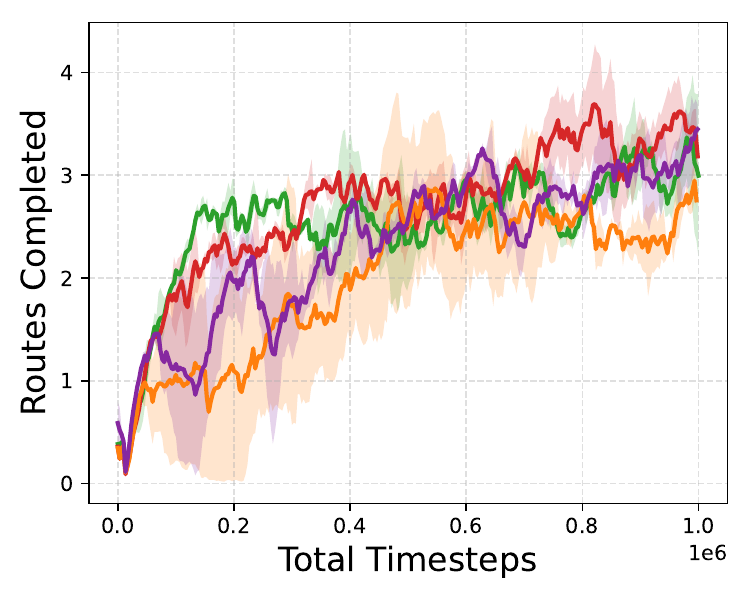}\hfill
    \includegraphics[width=0.15\textwidth]{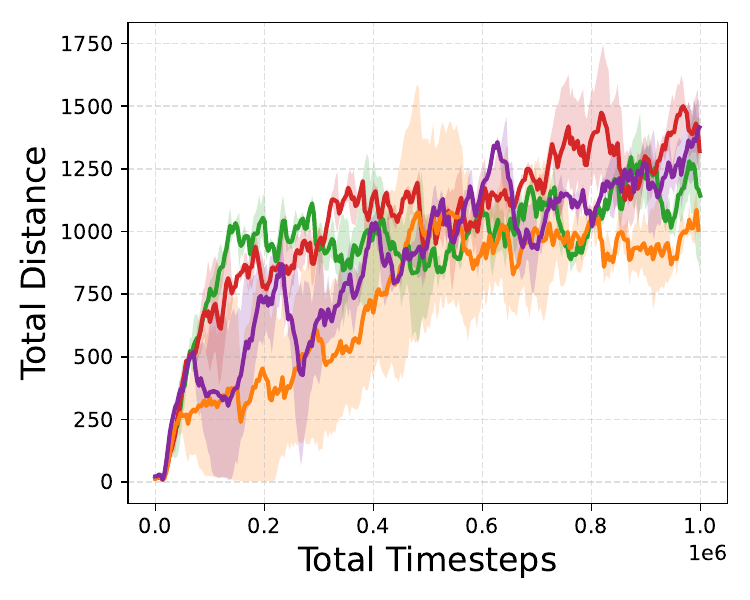}\hfill
    \includegraphics[width=0.15\textwidth]{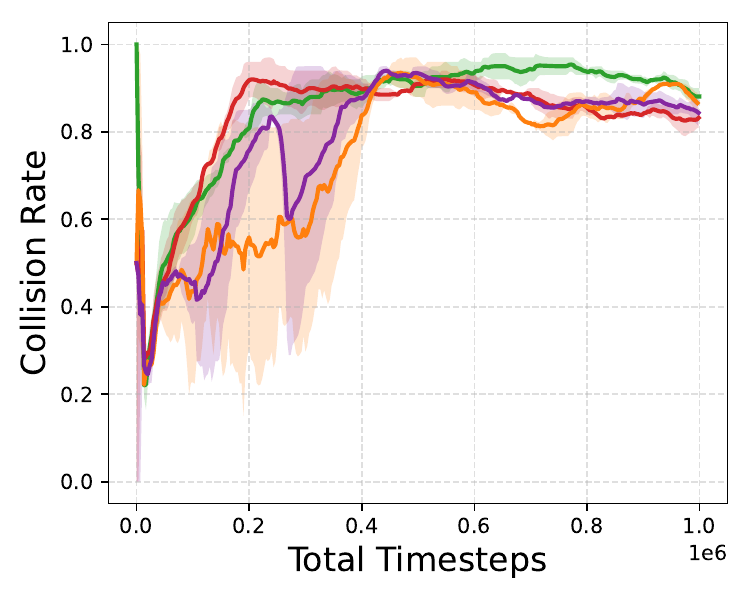}\hfill
    \includegraphics[width=0.15\textwidth]{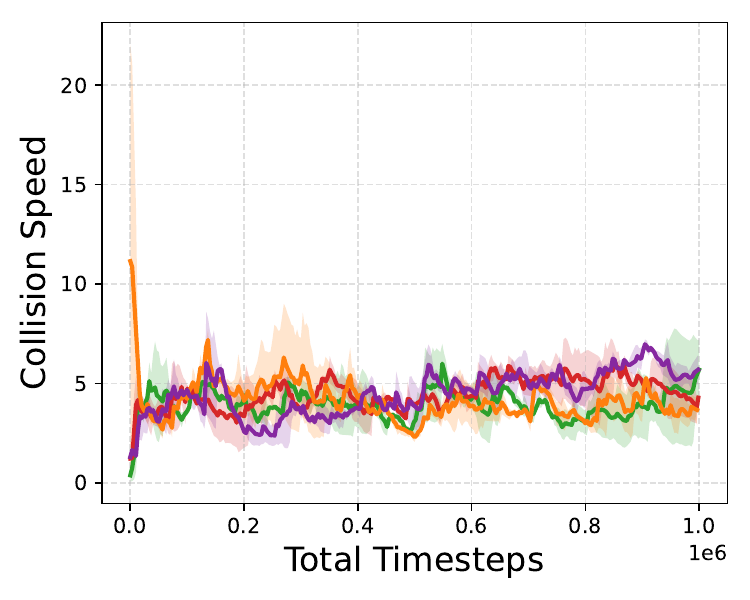}\hfill
    \includegraphics[width=0.15\textwidth]{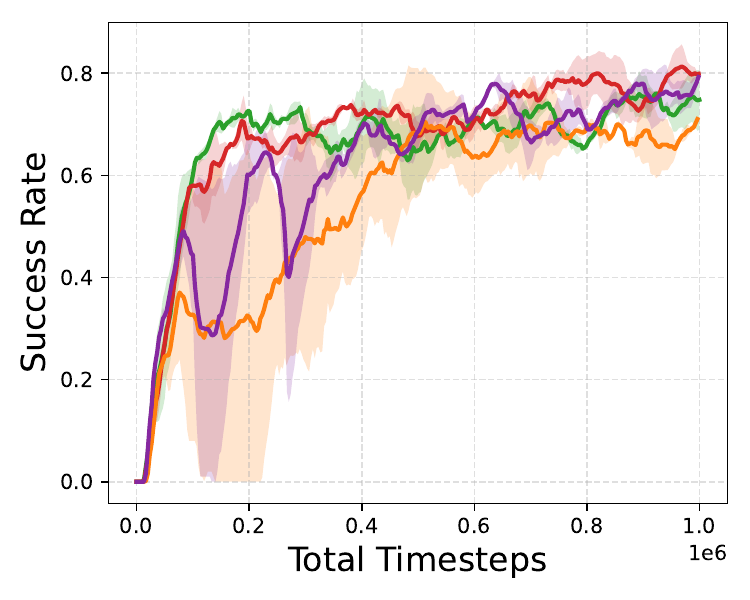}
    \caption{Performance comparison for the ablation of reference pre-trained agents used for memory training. Details are shown in Table~\ref{ablation_agent_table}.}
    \label{fig:ablation_reference}
\end{subfigure}

\begin{subfigure}{\textwidth}
    \centering
    \includegraphics[width=0.75\linewidth, height=0.15\linewidth]{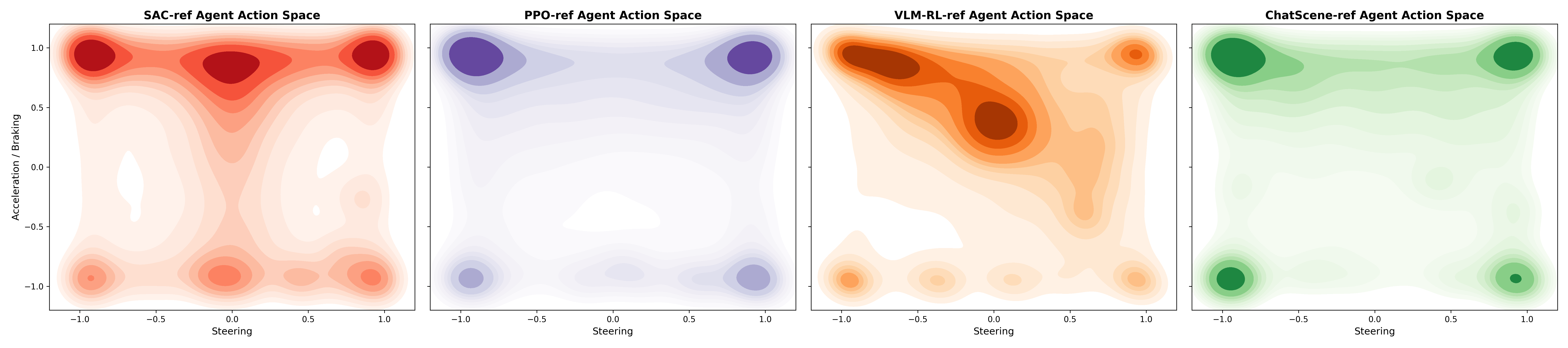}\hfill
    \caption{KDE action distribution of agents guided by ODSE trained with four different references, SAC, PPO, VLM-RL and ChatScene. The x-axis denotes steering, where 0 corresponds to driving straight. The y-axis denotes throttle, where positive values represent acceleration and negative values represent braking.}
    \label{fig:ablation_reference_KDE}
\end{subfigure}

\caption{Performance comparison for the ablation of reference agents.}
\end{figure*}

\subsubsection{Memory Training with Different Reference Agents}
\label{ablation_agent}

Because ODSE memory training can learn from various reference agents, a natural question is whether its effectiveness varies depending on the agent chosen. To investigate this, we conduct an ablation study by training the ODSE memory with four distinct reference agents, including the vanilla SAC (\textit{SAC-ref}) and PPO (\textit{PPO-ref}) agents from Q1, and agents trained with the ChatScene local reward (\textit{ChatScene-ref}) and VLM-RL shaped rewards (\textit{VLM-RL-ref}) from Q2.

As shown in Figure~\ref{fig:ablation_reference}, our method maintains high performance and stability across reference agents with different learning algorithms and reward structures. It remains effective when referencing agents trained with ChatScene and VLM-RL, reaching success rates of 74.1\% and 72.3\%. Notably, deriving ODSE from a \textbf{highly suboptimal} PPO reference agent (with a success rate of only 0.4\% during training in Section~\ref{main_results} and 8\% during evaluation in Appendix~\ref{app:evaluator}) still achieves a success rate of 76.1\% and a total driving distance of 1259.32\,m. This shows that reference-policy performance itself need not be high, since both successful and failed trajectories provide outcome supervision. Following the KDE analysis in Section~\ref{ablation_ODSE}, we apply the same analysis to agents guided by ODSEs learned from different reference policies. Figure~\ref{fig:ablation_reference_KDE} shows that the resulting policies exhibit distinct action distributions. \textit{SAC-ref} displays a relatively centralized driving pattern, \textit{VLM-RL-ref} also exhibits centralized driving but uses less throttle, and \textit{ChatScene-ref} brakes more frequently than the other references. These results show that ODSEs learned from different reference agents can induce different driving behaviors.

% \textbf{Direct reuse of reference trajectories.} Since SAC is off-policy, an alternative use of the reference data is to mix reference transitions directly into its replay batches. We evaluate this baseline using the same \(5\times10^5\) reference-transition budget. As shown in Appendix~\ref{app:reference_replay}, reference replay substantially reduces collisions and improves SAC, providing independent support for the premise underlying ODSE that useful information can be extracted and transferred from reference trajectories. However, ODSE shaping achieves higher SR, RC, and TD, while also being applicable to on-policy learners such as PPO. Thus, direct transition reuse and outcome-derived shaping constitute distinct ways of exploiting the same reference experience.

% \paragraph{Direct reuse of reference trajectories.}
% Since SAC is off-policy, we also test mixing the same \(5\times10^5\) reference transitions into its replay batches. Reference replay reduces collisions and improves SAC, providing independent support for ODSE's premise that reference trajectories contain transferable information. However, ODSE achieves higher SR, RC, and TD and also applies to on-policy learners such as PPO. The details are shown in Appendix~\ref{app:reference_replay}.

\textbf{Direct reuse of the reference.} Our method uses the reference agent only through the trained memory, so a natural question is whether the same gains can be obtained by reusing the reference directly. We test two ways, mixing the same $5 \times 10^{5}$ reference transitions (reference trajectory reuse) into the replay batches of SAC, and taking the critic of the SAC reference as the shaping potential in place of the ODSE memory (reference critic reuse). Reference trajectory reuse reduces collisions and improves SAC, providing independent support for ODSE's premise that reference trajectories contain transferable information, but it falls short of our method on SR, RC, and TD and is limited to off-policy learners. Reference critic reuse does not improve over vanilla SAC since the critic predicts the remaining local rewards rather than the route outcome. These results show that neither reuse can replace our ODSE memory, and the details are shown in Appendix~\ref{app:reuse}.
\section{Discussion and Conclusion}
\label{discussion}

Regarding the scope of our empirical validation, all experiments are conducted within the CARLA-based VLM-RL benchmark. This reliance raises potential questions regarding how broadly our proposed framework might transfer to other simulators or real-world driving datasets. However, to the best of our knowledge, VLM-RL remains the only end-to-end autonomous driving benchmark specifically tailored for evaluating and comparing diverse reward designs. Other benchmarks in the autonomous driving domain are typically not equipped for this specific type of reward-centric evaluation, and may function as non-interactive simulators (e.g., NAVSIM~\cite{Dauner2024NEURIPS}), which cannot support the closed-loop, online policy exploration required by RL approaches. Consequently, while our evaluation scope is constrained to this single benchmark, it currently represents the most appropriate and rigorous environment available for validating our reward shaping strategy.

The primary limitation of our method lies in understanding the training dynamics induced by ODSE-based reward shaping. Appendix~\ref{proof_ODSE} shows that the intermediate ODSE terms are absorbed by the learners, leaving an explicitly characterized outcome term in the objective, but it does not reveal how different ODSE evaluations affect the optimization process. We therefore investigate this question empirically. Our ablation studies show that ODSE can identify and evaluate distinct driving patterns exhibited by different reference agents. We think a formal theoretical analysis of the relationship between the scale and variance of our shaping signals and optimization stability remains a promising direction for future research.

In this paper, we propose a reward shaping method utilizing Outcome-Derived State Evaluation (ODSE) to bridge the gap between semantic approximations and physical outcomes. Our method introduces a learned memory module to leverage experiences from reference agents, generating state evaluations from trajectory-level terminal outcome supervision. By integrating these evaluations through the potential-difference formulation of Potential-Based Reward Shaping (PBRS), we derive a dense shaping signal that provides step-wise guidance while introducing an explicitly characterized outcome term into the learning objective. Our experiments on the VLM-RL benchmark demonstrate that our approach outperforms state-of-the-art expert-designed and model-generated reward functions. We believe our exploration of the relationship between states and terminal outcomes advances the development of effective autonomous driving policies.

\bibliographystyle{unsrtnat}
\bibliography{ref}

\appendix
\section{Appendix}

\subsection{Implementation Details}
\label{Memory Details}

\subsubsection{ODSE Memory Structure}
\begin{table}[h]
\caption{The architecture of the ODSE memory}
\label{ODSE_table_detail}
\begin{center}
    \begin{small}
      \begin{sc}
        \begin{tabular}{lcr}
            \toprule
            Module                &    Shape   \\
            \midrule
            Token Projection      &  $(N, 1) \to (N, 256)$   \\
            Feature ID Embedding   &  $(N, 256)$   \\
            Transformer Encoder   &  $(N, 256)$  \\
            Global Mean Pooling   &  $(256)$ \\
            Linear 1                  &  $(256, 512)$ \\
            ReLU                      &             \\
            Linear 2                  &  $(512, 1)$   \\
            \bottomrule
        \end{tabular}
      \end{sc}
    \end{small}
  \end{center}
\end{table}

In Table~\ref{ODSE_table_detail}, we give the architecture of the ODSE memory. The input of the memory is a state vector with N dimensions. Initially, a Token Projection layer transforms each of the $N$ state dimensions into a 256-dimensional vector, which is then combined with a Feature ID embedding to maintain the identity of each feature. These tokens are processed by a Transformer Encoder followed by mean pooling to generate latent representations. Finally, we use a two-layer MLP network (Linear1 + ReLU + Linear2) to output the predicted scalar ODSE value for the input state. During the update process, we use Adam as the optimizer and MSELoss as the loss function.

\subsubsection{ODSE Memory Training}

\begin{algorithm}[h]
    \caption{Memory Training for ODSE Generation}
    \label{algo:ODSE_generation}
    \begin{algorithmic}[1]
        \STATE \textbf{Input}: $E$: Environment, $\mathcal{A}_{pre}$: Pre-trained Agent, $M$: Neural Memory
        \STATE \textbf{Parameter}: $N_{steps}$: Total collection steps
        \STATE \textbf{Output}: $M$: Trained ODSE Memory
        
        \FOR{$step = 1$ to $N_{steps}$}
            \STATE $\mathcal{A}_{pre}$ interacts with $E$ to generate state $s_t$ and reward $r_t$
            \STATE Add $s_t$ to current trajectory $\tau$
            \IF{episode ends at step $T$}
                \STATE Observe outcome-related terminal score $sc(\tau)$
                \STATE Assign $sc(\tau)$ to each $s_t \in \tau$
                \STATE Train $M$ with the $s_t$-$sc(\tau)$ pairs from $\tau$
                \STATE Clear $\tau$
            \ENDIF
        \ENDFOR
        \STATE \textbf{return} $M$
    \end{algorithmic}
\end{algorithm}

Algorithm~\ref{algo:ODSE_generation} details the data collection and training procedure for the ODSE neural memory ($M$). During this process, a pre-trained reference agent ($\mathcal{A}_{pre}$) interacts with the environment ($E$) for a predefined total of $N_{steps}$ steps, sequentially appending each encountered state ($s_t$) to an ongoing trajectory buffer ($\tau$). When an episode terminates at step $T$, an outcome-related terminal score ($sc(\tau)$) is observed to characterize the episode's performance. Crucially, this single terminal score is retroactively assigned to every individual state $s_t \in \tau$ to form a dataset of state-score pairs. The neural memory $M$ is then trained on these pairs, utilizing its network architecture to map the individual states to their ultimate episode outcomes. After the memory is updated, the trajectory buffer is cleared to begin the next episode. This iterative cycle of interaction, retroactive scoring, and memory training continues until the total step limit is reached, yielding the final trained ODSE memory.

\subsubsection{Reward Shaping with ODSE}
 
\begin{algorithm}[tb]
    \caption{Reward Shaping with ODSE}
    \label{algo:PBRS_revision}
    \begin{algorithmic}[1]
        \STATE \textbf{Input}: $E$: Environment, $M$: Pre-trained ODSE Memory
        \STATE \textbf{Parameter}: $\epsilon$: Revision Coefficient
        \STATE \textbf{Output}: Revised transition $(s_t, a_t, r'_t, s_{t+1})$
        
        \WHILE{Target Agent interacts with $E$}
            \STATE Observe current transition $(s_t, a_t, r_t, s_{t+1})$
            \STATE Query evaluations $\tilde{V}(s_{t}) \gets M(s_t)$ and $\tilde{V}(s_{t+1}) \gets M(s_{t+1})$
            
            \IF{$s_t$ is non-terminal}
                \STATE $\delta(s_t) \gets \gamma \tilde{V}(s_{t+1}) - \tilde{V}(s_{t})$ 
            \ELSE
                \STATE $\delta(s_t) \gets 0$
            \ENDIF
            
            \STATE $r'_t \gets r_t + \epsilon \cdot \delta(s_t)$
            \STATE \textbf{return} $(s_t, a_t, r'_t, s_{t+1})$
        \ENDWHILE
    \end{algorithmic}
\end{algorithm}
 
Algorithm~\ref{algo:PBRS_revision} details the reward shaping procedure during the training of the learning agent. The pre-trained memory $M$ serves as a fixed evaluator to augment the local rewards from the environment. For each transition $(s_t, a_t, r_t, s_{t+1})$, we calculate the state value differential. By querying the ODSE values for both the current and successor states, we compute $\delta(s_t)$, which is then incorporated into the original reward signal to improve the training process.

\subsection{Theoretical Analysis of ODSE-based PBRS}
\label{proof_ODSE}

Using the definition in Equation~\ref{eq:reward_shaping}, the shaped discounted return at step $t$ is expressed as:

\begin{equation}
\label{eq:cumulative_difference}
\begin{split}
    G'_t = \sum_{l=0}^{T-t}\gamma^{l} r'_{t+l} &= \sum_{l=0}^{T-t}\gamma^{l} (r_{t+l} + \epsilon \cdot \delta(s_{t+l})) \\
    &= \sum_{l=0}^{T-t}\gamma^{l} r_{t+l} - \epsilon \cdot \sum_{l=0}^{T-t}-\gamma^{l}\delta(s_{t+l}) \\
    &= G_t - \epsilon \cdot (\tilde{V}(s_t) - \gamma^{T-t} \tilde{V}(s_{T})),
\end{split}
\end{equation}

where $\delta(s_{t})$ is the potential-based shaping term for state $s_t$, $\tilde{V}(s_t)$ is the ODSE of $s_t$, and $G_t$ is the unshaped discounted return. Therefore, the revised policy gradient $\nabla_\theta J'(\theta)$ becomes:

\begin{equation}
\label{eq:revised_gradient}
\begin{split}
  \nabla_\theta J'(\theta)
  &= \mathbb{E} \left[ \sum_{t=0}^{T} \nabla_\theta \log \pi_\theta(a_t | s_t) G'_t \right] \\
  &= \mathbb{E} \left[ \sum_{t=0}^{T} \nabla_\theta \log \pi_\theta(a_t | s_t) G_t \right] \\
  &\quad - \epsilon \cdot \mathbb{E} \left[ \sum_{t=0}^{T} \nabla_\theta \log \pi_\theta(a_t | s_t) \tilde{V}(s_t) \right] \\
  &\quad + \epsilon \cdot \mathbb{E} \left[ \sum_{t=0}^{T} \nabla_\theta \log \pi_\theta(a_t | s_t) \gamma^{T-t} \tilde{V}(s_{T}) \right].
\end{split}
\end{equation}

The second term in Equation~\ref{eq:revised_gradient} involves $\tilde{V}(s_t)$, which is fully determined by the current state $s_t$, so it is a standard value baseline~\citep{williams1992simple} and contributes zero to the expectation:

\begin{equation}
\label{eq:baseline_term}
\mathbb{E}\left[\nabla_\theta \log \pi_\theta(a_t | s_t)\, \tilde{V}(s_t)\right] = \mathbb{E}\left[\tilde{V}(s_t)\, \mathbb{E}\left[\nabla_\theta \log \pi_\theta(a_t | s_t) \mid s_t\right]\right] = 0.
\end{equation}

The third term involves the terminal evaluation $\tilde{V}(s_T)$ and does not vanish. The revised policy gradient is therefore:

\begin{equation}
\label{eq:gradient_difference}
\nabla_\theta J'(\theta) = \nabla_\theta J(\theta) + \epsilon \cdot \mathbb{E}\left[\sum_{t=0}^{T} \nabla_\theta \log \pi_\theta(a_t | s_t)\, \gamma^{T-t} \tilde{V}(s_T)\right].
\end{equation}

To further understand what the learner optimizes in total, we set $t = 0$ in Equation~\ref{eq:cumulative_difference} and take the expectation, which gives:

\begin{equation}
\label{eq:augmented_objective}
J'(\theta) = J(\theta) + \epsilon \cdot \mathbb{E}_{\tau \sim \pi_\theta}\left[\gamma^{T} \tilde{V}(s_T)\right] - \epsilon \cdot \mathbb{E}\left[\tilde{V}(s_0)\right].
\end{equation}

The last term depends only on the initial states and not on the policy, so it does not affect learning. The only change to what the learner optimizes is therefore an $\epsilon$-weighted terminal evaluation, and $\epsilon \to 0$ recovers the original objective.

This outcome term is part of our design to fix the outcome problem. The standard use of PBRS in episodic tasks sets the terminal potential to zero, which cancels this outcome term and strictly preserves the optimal policy of the original MDP. We keep the terminal evaluation, since this term is exactly the outcome signal our method aims to inject. Equivalently, our shaping is standard zero-terminal PBRS applied to an outcome-augmented problem, the original rewards with $\epsilon\tilde{V}(s_T)$ added at the final transition, whose objective is exactly Equation~\ref{eq:augmented_objective}. The modification of the objective is similar to directly adding the sparse outcome score at the final step, which is the most intuitive way to inject the task outcome. However, the direct addition keeps the signal as sparse as before, while ODSE spreads the same objective into dense per-step signals through the intermediate evaluations $\tilde{V}(s_t)$, and Equation~\ref{eq:augmented_objective} guarantees that this dense guidance adds nothing to the objective beyond the outcome term. Consistently, adding the outcome directly as a sparse reward does not improve training while our shaping does (see Section~\ref{ablation_ODSE}).

In addition, Equations~\ref{eq:revised_gradient} to \ref{eq:gradient_difference} use the Monte Carlo policy-gradient form, while our learners are SAC and PPO, so we state how the analysis applies to them. The ODSE memory is pre-trained and frozen, so the shaped rewards define a stationary MDP, and Equation~\ref{eq:cumulative_difference} and Equation~\ref{eq:augmented_objective} are identities of this reward stream, no matter which learner is trained on them. What remains is how each learner treats the two parts of the shaping.

For SAC, the entropy term never touches the rewards, while the critic target changes since $r_t$ becomes $r'_t$. The remaining question is the actor, whose loss is $\mathbb{E}\,[\alpha \log \pi(a|s_t) - Q(s_t, a)]$ with $a \sim \pi(\cdot|s_t)$, so what matters is how the learned Q changes. Let $Q^{+}$ denote the Q function of the outcome-augmented problem above. By the invariance result of~\citet{ng1999policy}, the Q function under our shaping is $Q'(s_t, a) = Q^{+}(s_t, a) - \epsilon \tilde{V}(s_t)$, and the shift carries over to the soft setting since a per-state constant passes through the log-sum-exp backup exactly as through the max. The actor loss therefore becomes $\mathbb{E}\,[\alpha \log \pi(a|s_t) - Q^{+}(s_t, a) + \epsilon \tilde{V}(s_t)]$, and since $\epsilon \tilde{V}(s_t)$ depends on neither the action nor the policy parameters, its gradient vanishes. The state part of the shaping is invisible to the actor, which is the SAC counterpart of the baseline cancellation in Equation~\ref{eq:baseline_term}, and the only surviving change is the outcome term of Equation~\ref{eq:augmented_objective}.

For PPO with GAE, the shaping enters through the TD residuals that GAE sums, and the residual is symmetric in where the potential sits. With the learner critic $V$,

\begin{equation}
\label{eq:residual_symmetry}
\delta'_t=r_t + \epsilon\,(\gamma \tilde{V}(s_{t+1}) - \tilde{V}(s_t)) + \gamma V(s_{t+1}) - V(s_t) = r_t + \gamma (V + \epsilon \tilde{V})(s_{t+1}) - (V + \epsilon \tilde{V})(s_t),
\end{equation}

so GAE on the shaped rewards with critic $V$ coincides with GAE on the original rewards with critic $V + \epsilon \tilde{V}$, except for the final transition, which again leaves the outcome term of Equation~\ref{eq:augmented_objective}. Training PPO on the shaped rewards is therefore equivalent to training it on the outcome-augmented problem with the critic warm-started at ODSE.

Overall, for both learners the state part of the shaping is absorbed, as a baseline in the Monte Carlo form, as a per-state shift of the critic in SAC, and as a warm start of the critic in PPO, so the outcome term is the only change to what is optimized. The theory certifies that the step-wise guidance is fully characterized, while the empirical benefit requires the step-wise form itself (see Section~\ref{ablation_agent} and Section~\ref{ablation_ODSE}). How the intermediate evaluations of a particular reference shape the training dynamics remains an open question, which we discuss in Section~\ref{discussion}.

\subsection{Parameter Analysis}
\label{parameter analysis}

\subsubsection{Shaping Coefficient}

\begin{figure*}[ht]
\centering
\includegraphics[width=.5\linewidth]{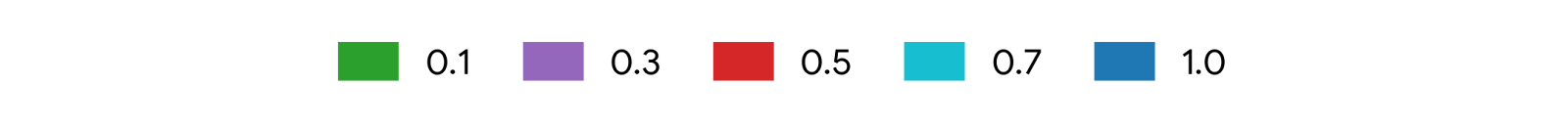}
\begin{subfigure}{\textwidth}
    \centering
    \includegraphics[width=0.15\textwidth]{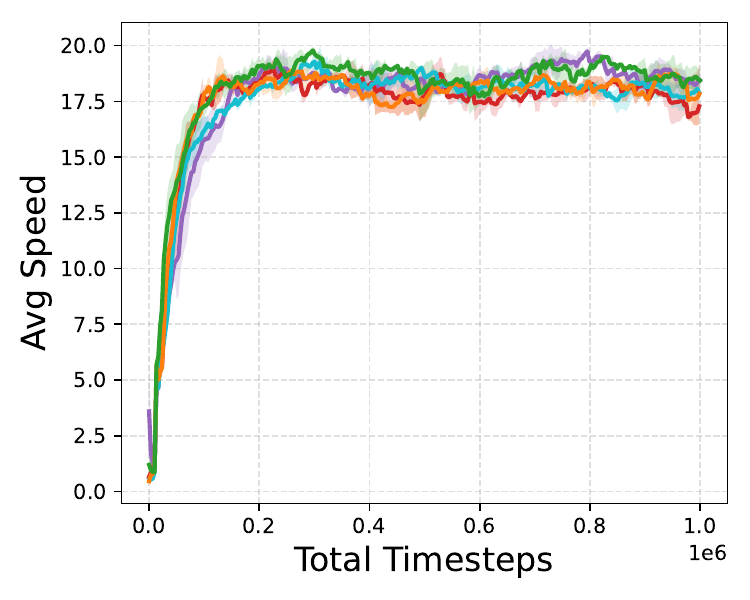}\hfill
    \includegraphics[width=0.15\textwidth]{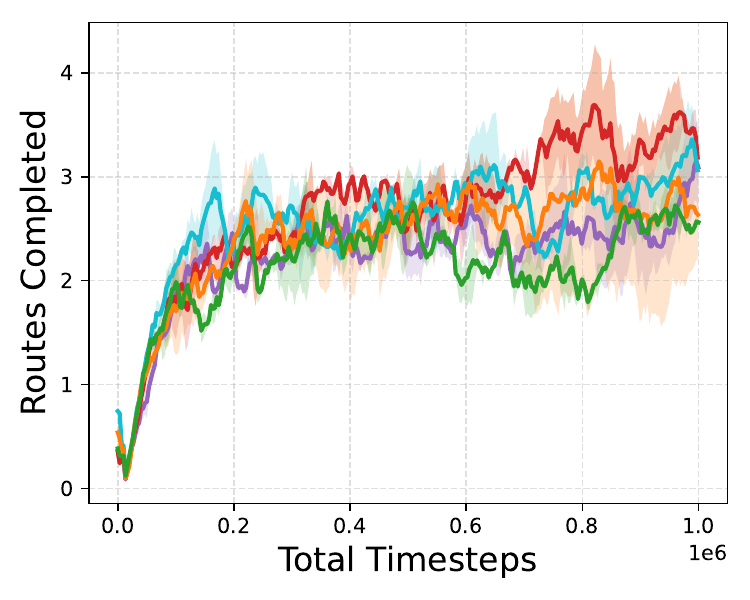}\hfill
    \includegraphics[width=0.15\textwidth]{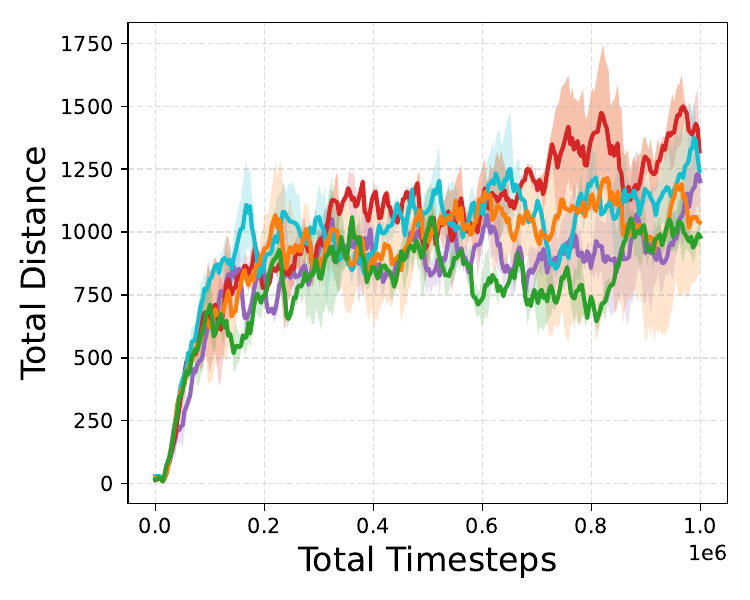}\hfill
    \includegraphics[width=0.15\textwidth]{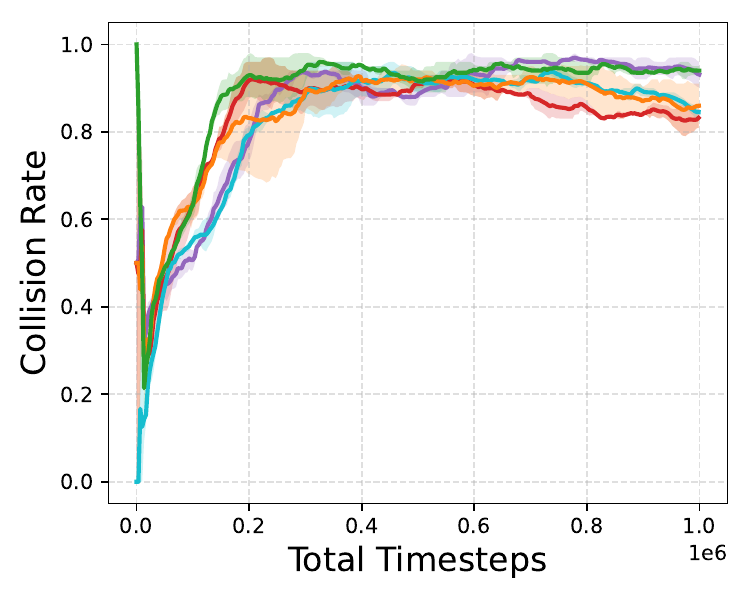}\hfill
    \includegraphics[width=0.15\textwidth]{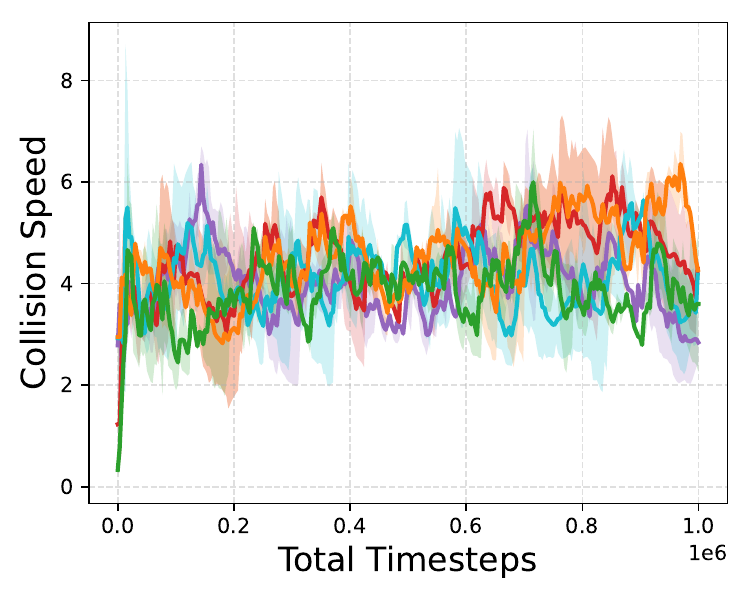}\hfill
    \includegraphics[width=0.15\textwidth]{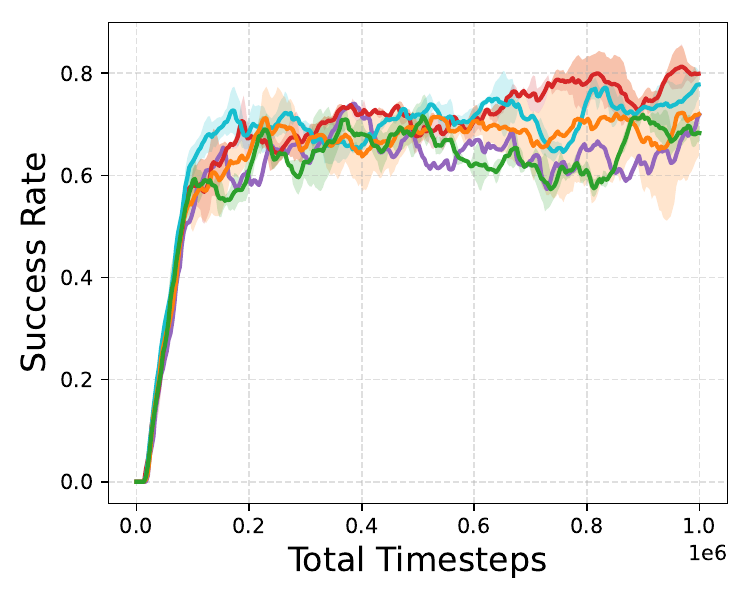}
\end{subfigure}

\caption{Parameter analysis of 5 different shaping coefficients, including 0.1, 0.3, 0.5, 0.7, 1.0. Details are shown in Table~\ref{parameter_epsilon_table}.}
\label{fig:parameter_epsilon}
\end{figure*}

In Section~\ref{PBRS}, we introduce the shaping coefficient $\epsilon$ to control the intensity of the reward shaping. If the coefficient is too large, the shaping term may overwhelm the primary environmental rewards, potentially leading to sub-optimal convergence. Conversely, if $\epsilon$ is too small, the guidance remains insufficient to effectively bridge the gap between sparse terminal outcomes and states. Therefore, we conduct an analysis of 5 different coefficients: \textit{0.1}, \textit{0.3}, \textit{0.5}, \textit{0.7}, and \textit{1.0}. As shown in Figure~\ref{fig:parameter_epsilon}, the agent achieves the most robust performance with $\epsilon = 0.5$, reaching a peak success rate of $80\%$ and the highest route completion. This demonstrates that $\epsilon = 0.5$ provides the optimal balance between empirical guidance and environment-driven exploration.

\subsubsection{Memory Training Steps}

\begin{figure*}[ht]
\centering
\includegraphics[width=.5\linewidth]{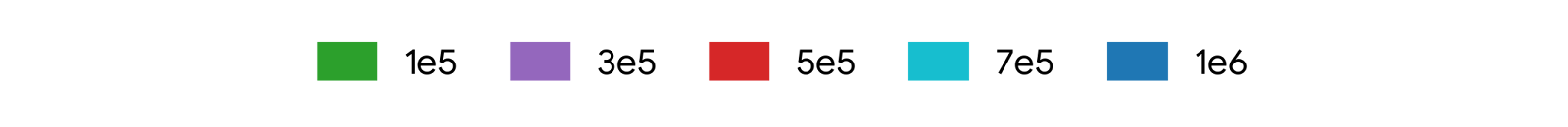}
\begin{subfigure}{\textwidth}
    \centering
    \includegraphics[width=0.15\textwidth]{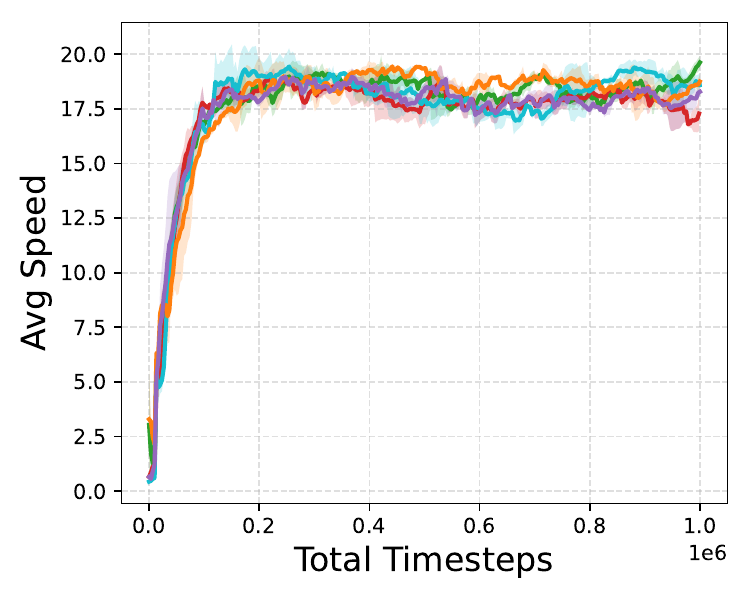}\hfill
    \includegraphics[width=0.15\textwidth]{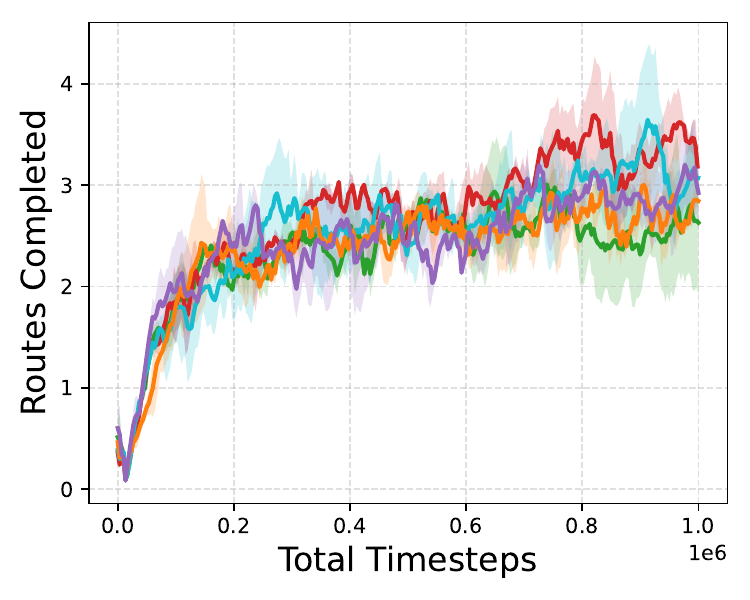}\hfill
    \includegraphics[width=0.15\textwidth]{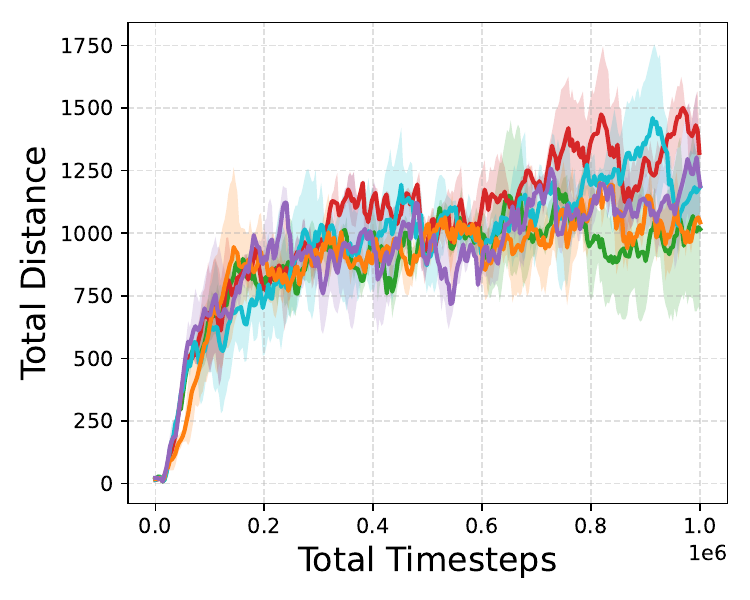}\hfill
    \includegraphics[width=0.15\textwidth]{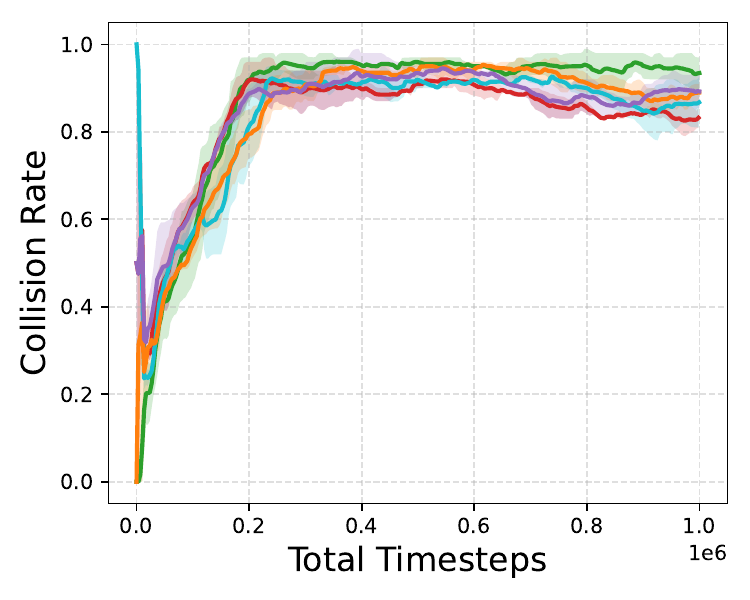}\hfill
    \includegraphics[width=0.15\textwidth]{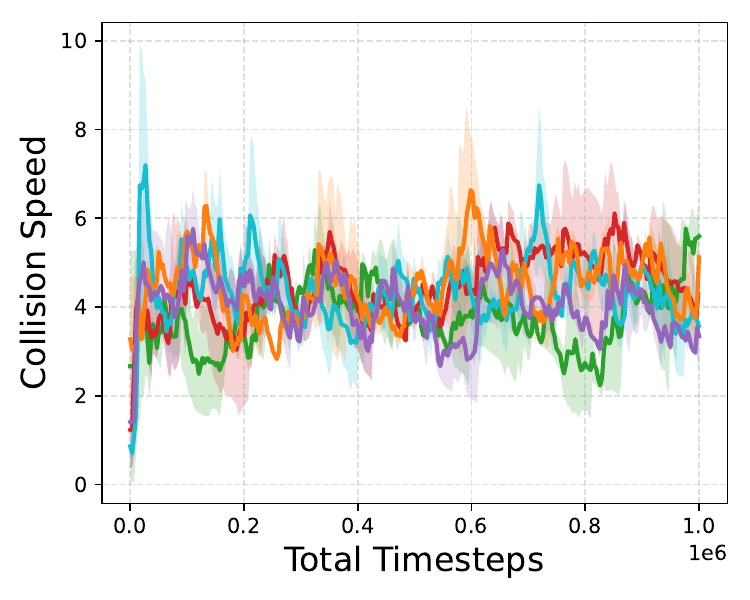}\hfill
    \includegraphics[width=0.15\textwidth]{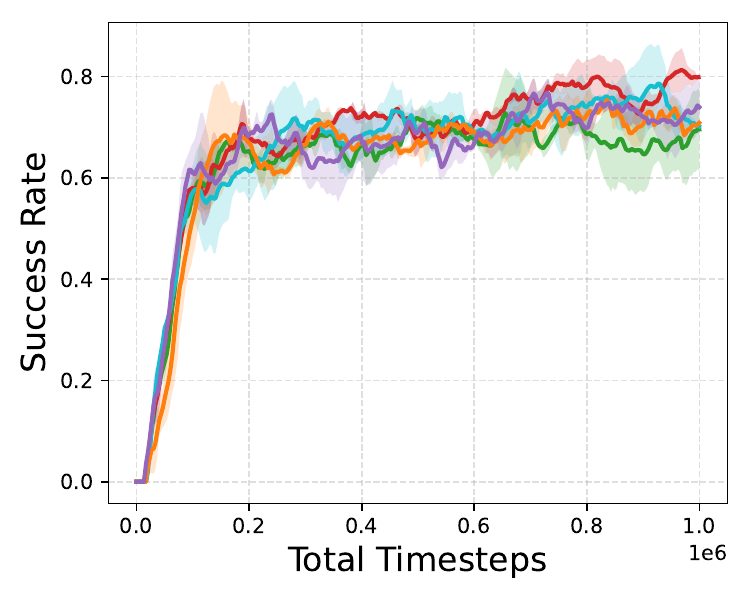}
\end{subfigure}

\caption{Parameter analysis of the total training steps of ODSE memory. Details are shown in Table~\ref{parameter_memory_step_table}.}
\label{fig:parameter_memory_step}
\end{figure*}

We also analyze the total training steps for the ODSE memory module to determine the optimization duration required for stable state evaluation. We evaluate five different durations: \textit{1e5}, \textit{3e5}, \textit{5e5}, \textit{7e5}, and \textit{1e6} steps. As shown in Figure~\ref{fig:parameter_memory_step}, our method demonstrates high robustness to this parameter, as all tested durations of at least \textit{1e5} steps yield acceptable results with success rates exceeding 0.73. This indicates that the memory module effectively captures the essential relationship between states and terminal outcomes across a wide range of training intervals. In practice, training for \textit{1e5} steps requires approximately 2 hours, while \textit{5e5} steps takes 10 hours. Training for \textit{5e5} steps is acceptable for both time consumption and effectiveness, so we select it as the total steps for ODSE memory training in our main experiments.

\subsection{Cross-Town Experiments}
\label{app:cross-town}

\subsubsection{Cross-Town Training}

\begin{figure*}[ht]
\centering
\includegraphics[width=.5\linewidth]{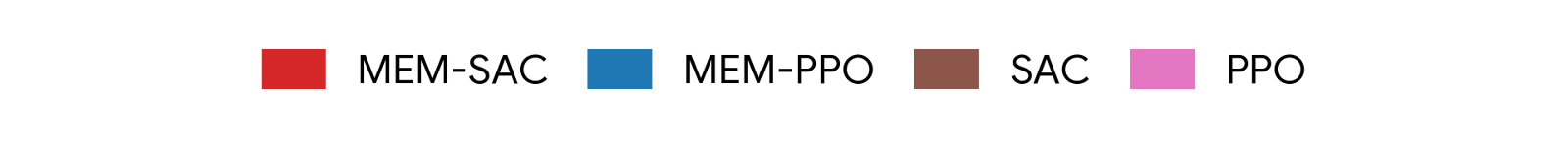}
\begin{subfigure}{\textwidth}
    \centering
    \includegraphics[width=0.15\textwidth]{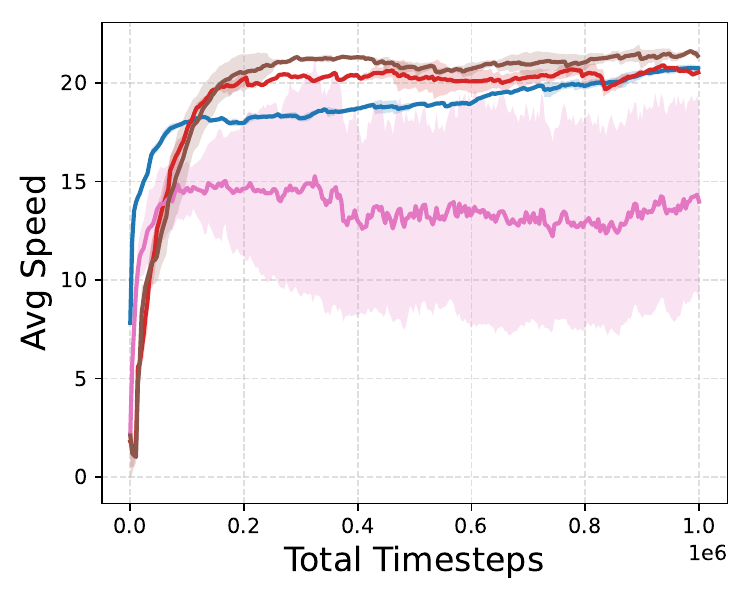}\hfill
    \includegraphics[width=0.15\textwidth]{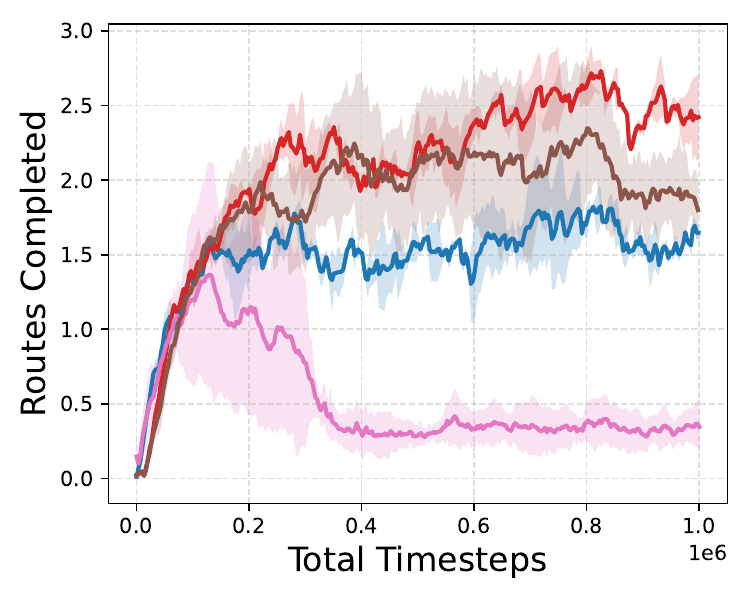}\hfill
    \includegraphics[width=0.15\textwidth]{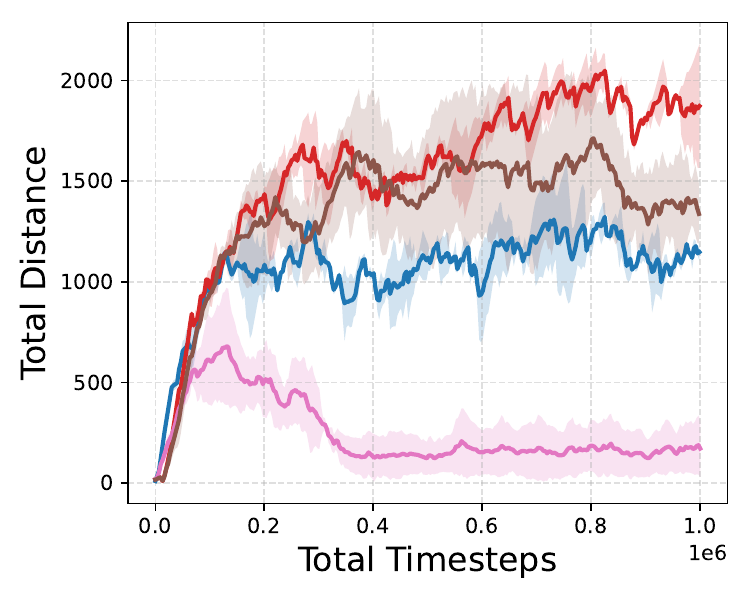}\hfill
    \includegraphics[width=0.15\textwidth]{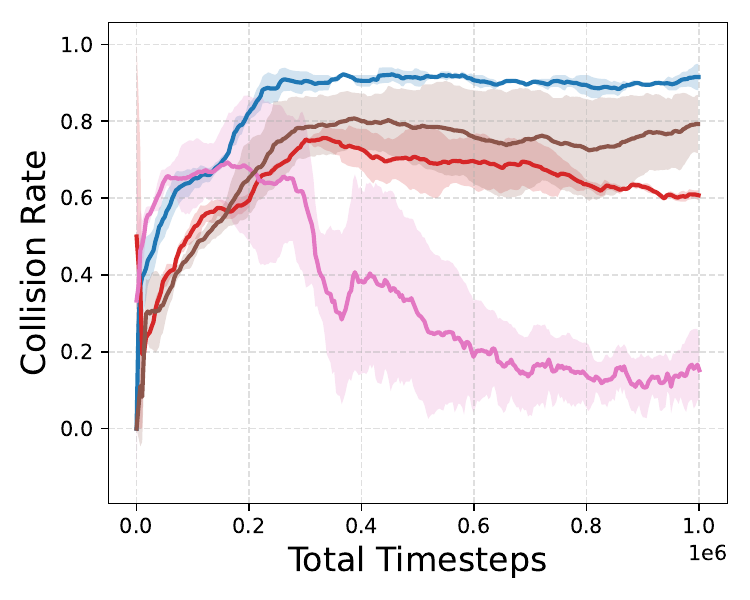}\hfill
    \includegraphics[width=0.15\textwidth]{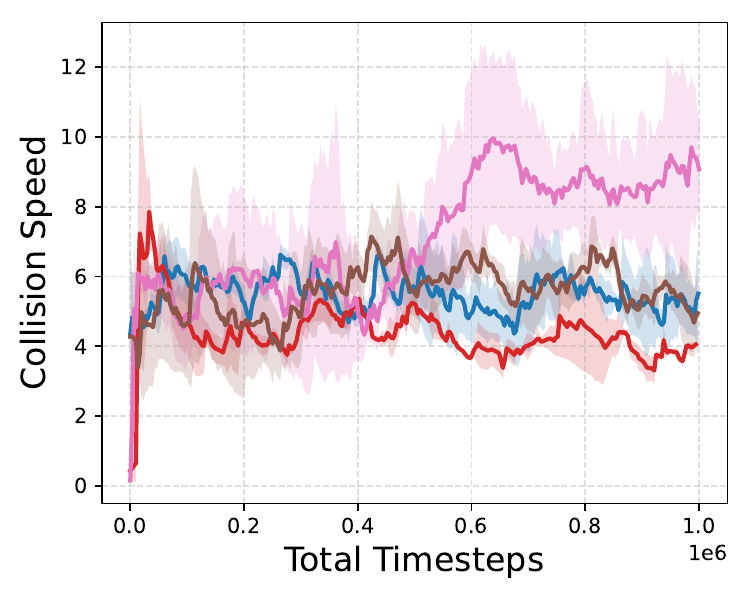}\hfill
    \includegraphics[width=0.15\textwidth]{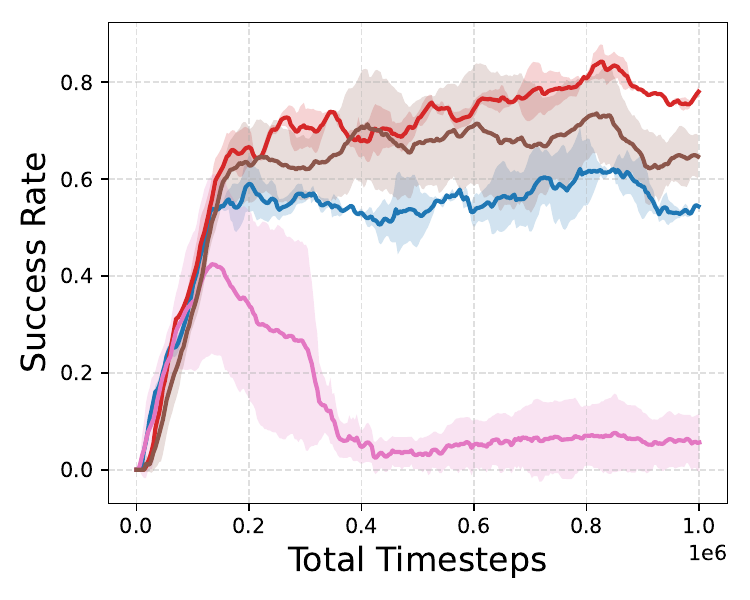}
    \caption{Performance comparison between MEM-SAC and SAC, MEM-PPO and PPO trained in Town 1, categorized by Average Speed, Route Completion, Total Distance, Collision Rate, Collision Speed, and Success Rate. Details are shown in Table~\ref{town1_table}.}
    \label{fig:town1}
\end{subfigure}

\medskip
\begin{subfigure}{\textwidth}
    \centering
    \includegraphics[width=0.15\textwidth]{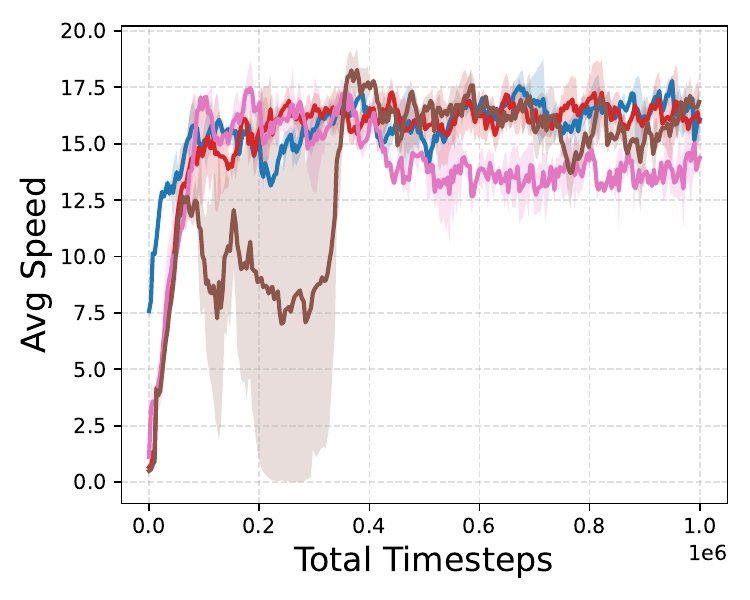}\hfill
    \includegraphics[width=0.15\textwidth]{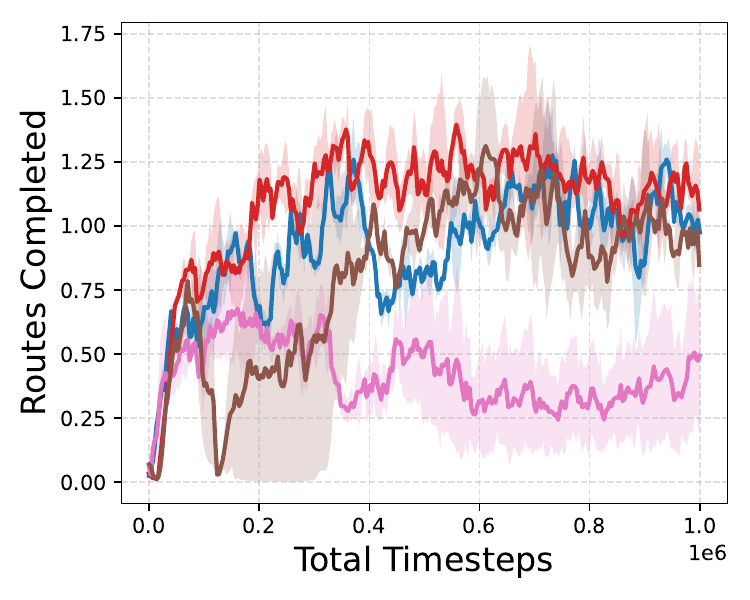}\hfill
    \includegraphics[width=0.15\textwidth]{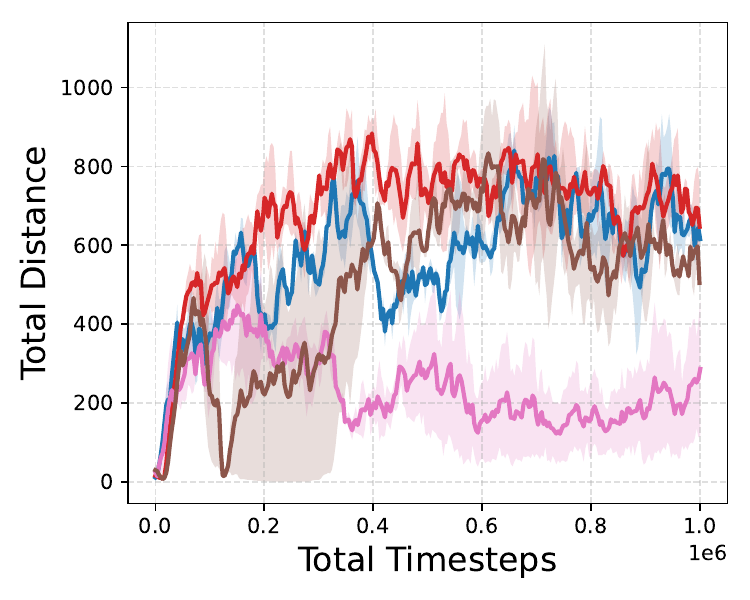}\hfill
    \includegraphics[width=0.15\textwidth]{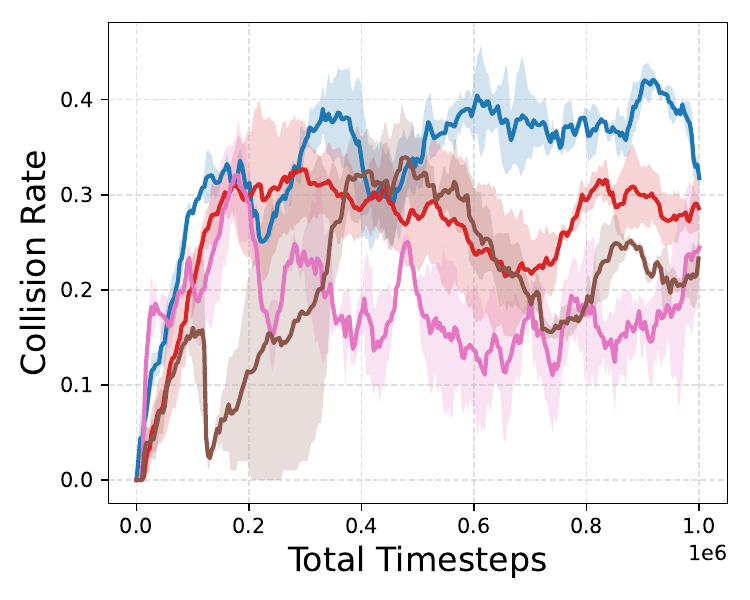}\hfill
    \includegraphics[width=0.15\textwidth]{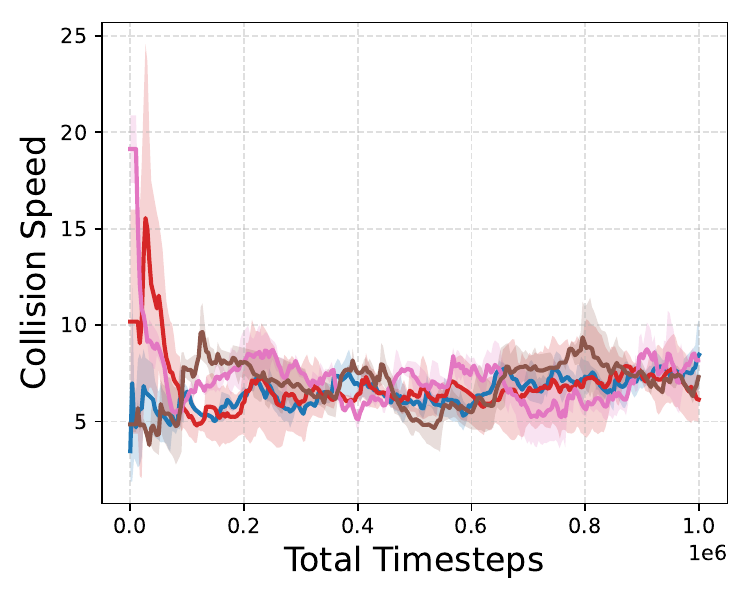}\hfill
    \includegraphics[width=0.15\textwidth]{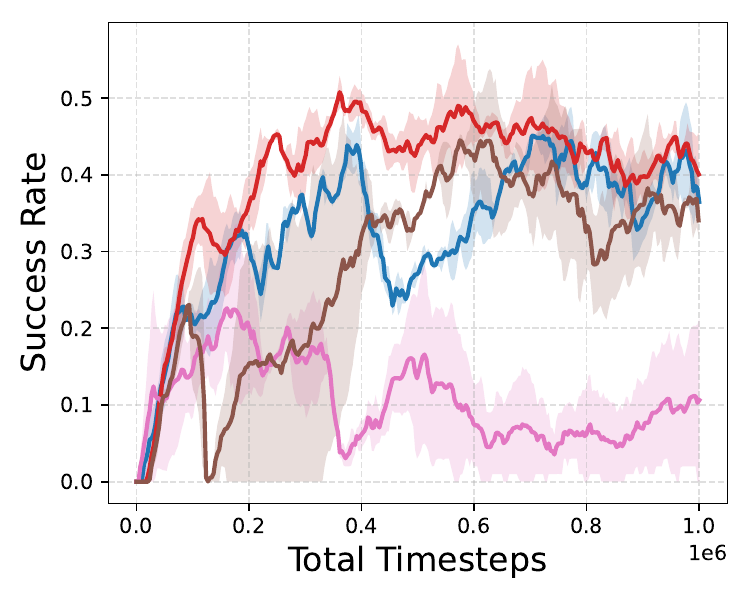}
    \caption{Performance comparison between MEM-SAC and SAC, MEM-PPO and PPO trained in Town 3, categorized by Average Speed, Route Completion, Total Distance, Collision Rate, Collision Speed, and Success Rate. Details are shown in Table~\ref{town3_table}.}
    \label{fig:town3}
\end{subfigure}

\caption{The performance comparison of agents trained in Town 1 and Town 3.}
\label{figure:town_result}
\end{figure*}

To verify that our training framework is robust across diverse environments, we conduct additional training experiments in Town 1 and Town 3, expanding upon the main experiments conducted in Town 2. Figure~\ref{figure:town_result} illustrates the performance of our methods (MEM-SAC and MEM-PPO) against their vanilla counterparts (SAC and PPO). Consistent with our observations in Town 2, vanilla PPO struggles to learn effective driving policies in both new environments. In contrast, MEM-PPO successfully stabilizes the training process and achieves competitive performance across both maps. Similarly, MEM-SAC consistently matches or outperforms vanilla SAC across crucial metrics such as Route Completion (\textbf{RC}), Total Distance (\textbf{TD}), and Success Rate (\textbf{SR}). These results empirically demonstrate that the improvements provided by our approach in boosting performance are robust and map-agnostic.

\subsubsection{Cross-Town Evaluation}

\begin{table*}[ht]
  \caption{Evaluation of MEM-SAC across different town maps. For each town map, we test the MEM-SAC agent for 100 routes and repeat this procedure three times. Note the route completion (RC) here shows the average route completion rate across 100 routes.}
  \label{town_table}
  \begin{center}
    \begin{small}
      \begin{sc}
        \begin{tabular}{lccccccr}
          \toprule
          Model  & AS (km/h) & RC & CR & CS (km/h) & SR \\
          \midrule
          Town 1    & 20.56$\pm$ 3.75 & 0.99$\pm$ 0.00 & 0.03$\pm$ 0.01 & 1.14$\pm$ 0.66 & 0.97$\pm$ 0.01 \\
          Town 2    & 18.33$\pm$ 1.40 & 0.95$\pm$ 0.04 & 0.21$\pm$ 0.03 & 2.02$\pm$ 0.54 & 0.79$\pm$ 0.03 \\
          Town 3    & 18.02$\pm$ 0.46 & 0.92$\pm$ 0.02 & 0.11$\pm$ 0.02 & 1.02$\pm$ 0.08 & 0.89$\pm$ 0.02 \\
          Town 4    & 21.00$\pm$ 2.33 & 0.81$\pm$ 0.11 & 0.32$\pm$ 0.03 & 0.21$\pm$ 0.02 & 0.68$\pm$ 0.03 \\
          Town 5    & 22.37$\pm$ 4.35 & 0.92$\pm$ 0.03 & 0.19$\pm$ 0.02 & 1.83$\pm$ 0.96 & 0.81$\pm$ 0.02 \\
          \bottomrule
        \end{tabular}
      \end{sc}
    \end{small}
  \end{center}
  \vskip -0.1in
\end{table*}

Beyond the robustness of the training process, we also assess the zero-shot transferability of the final learned policy. To this end, we evaluate the Town 2-trained MEM-SAC agent from Q1 across all town maps. As shown in Table~\ref{town_table}, the agent achieves excellent performance in environments like Town 1, reaching a success rate of 97\%, and maintains consistent route completion rates above 92\% in Towns 3 and 5. While the metrics for Town 4 are comparatively lower, the agent still demonstrates capable driving, yielding a 68\% success rate and a route completion of 0.81, alongside a notably low collision speed of 0.21 km/h. Overall, these results confirm that the driving policy learned by our agent remains highly robust when transferred from its training environment to entirely unseen map layouts.

\subsection{Accuracy of ODSE Memory}
\label{app:evaluator}
 
To evaluate whether ODSE memory can correctly learn the terminal outcome, we evaluate our ODSE memories on the rollouts collected from the vanilla SAC and PPO agent driving the same 100 routes in Section~\ref{app:cross-town}. Each visited state is labeled with the final route outcome. We report three metrics: (1) the area under the receiver operating characteristic curve (AUC): the probability that a state from a successful route receives a higher evaluation than a state from a failed route, where 1 means the evaluations separate the two perfectly and 0.5 means they carry no information. We compute it over states and over routes by representing each route with the average evaluation of its states and report in Table~\ref{evaluator_table}. (2) Terminal predictions: we record the memory's prediction at the final state of each route, and report its mean and standard deviation separately for successful and failed routes. Since the training labels are $+1$ and $-1$, these two means show how far apart the two kinds of endings are scored. (3) Reliability: we sort all states into groups by their predicted value, one group per interval and report the probability of each group's states that come from successful routes.

\begin{table*}[h]
  \caption{Evaluation of the trained memories on 100 routes of their reference agents. Routes and states are counted as successful ($+$) or failed ($-$). The $\tilde{V}(s_T)$ rows give the mean and standard deviation of the prediction at final states, split by the actual outcome.}
  \label{evaluator_table}
  \begin{center}
    \begin{small}
      \begin{sc}
        \begin{tabular}{lcc}
          \toprule
          & SAC-ref & PPO-ref \\
          \midrule
          Routes ($+$/$-$) & 75/25 & 8/92 \\
          States ($+$/$-$) & 41421/9967 & 7671/21803 \\
          AUC (state) & 0.69 & 0.91 \\
          AUC (route) & 0.81 & 1.00 \\
          $\tilde{V}(s_T)$ on $+$ & 0.72$\pm$ 0.21 & 0.27$\pm$ 0.25 \\
          $\tilde{V}(s_T)$ on $-$ & -0.17$\pm$ 0.24 & -0.54$\pm$ 0.34 \\
          \bottomrule
        \end{tabular}
      \end{sc}
    \end{small}
  \end{center}
  \vskip -0.1in
\end{table*}

\begin{table}[h]
  \caption{Reliability of the learned evaluations. States are grouped by their predicted value, and for each group we report the number of states and the probabilities of them that come from successful routes.}
  \label{reliability_table}
  \begin{center}
    \begin{small}
      \begin{sc}
        \begin{tabular}{lcccc}
          \toprule
          & \multicolumn{2}{c}{SAC-ref} & \multicolumn{2}{c}{PPO-ref} \\
          $\tilde{V}(s)$ range & States & Success & States & Success \\
          \midrule
          $[-1.0, -0.8)$ & 55 & 3.6\% & 8000 & 0.1\% \\
          $[-0.8, -0.6)$ & 53 & 1.9\% & 3741 & 1.1\% \\
          $[-0.6, -0.4)$ & 89 & 44.9\% & 2355 & 6.5\% \\
          $[-0.4, -0.2)$ & 217 & 62.7\% & 2718 & 15.6\% \\
          $[-0.2, 0.0)$ & 605 & 80.0\% & 2804 & 36.9\% \\
          $[0.0, 0.2)$ & 810 & 77.8\% & 3001 & 38.9\% \\
          $[0.2, 0.4)$ & 1347 & 74.4\% & 1992 & 44.4\% \\
          $[0.4, 0.6)$ & 7217 & 76.1\% & 1339 & 61.4\% \\
          $[0.6, 0.8)$ & 23369 & 78.9\% & 2070 & 81.6\% \\
          $[0.8, 1.0]$ & 17626 & 86.2\% & 1454 & 99.8\% \\
          \bottomrule
        \end{tabular}
      \end{sc}
    \end{small}
  \end{center}
  \vskip -0.1in
\end{table}

Table~\ref{evaluator_table} shows the results of AUC and terminal predictions. The PPO reference fails through visible driving behavior, so its states are easy to order, with a per-state AUC of 0.91 and a perfect route-level AUC. The SAC reference mostly fails through sudden collisions that look like normal driving until the final several steps, so its per-state AUC is lower as 0.69, while its route-level AUC remains clear as 0.81. The terminal predictions also separate the two outcomes in the right direction for both memories, with the mean prediction at successful endings higher than at failed endings by 0.89 for the SAC-ref memory and 0.81 for the PPO-ref memory. We also note that the PPO reference completes almost one route in ten, which is higher than its training-time success rate reported in Section~\ref{ablation_agent}. This may be due to the difference between training routes and evaluation routes, but we think this won't break the conclusion that PPO is highly suboptimal (approximately 10\% success rate) but makes the PPO-ref ODSE memory give a quarter of its collected states positive values, which avoids the extreme low evaluations from all negative training sample problem. In addition, Table~\ref{reliability_table} checks the reliability. The success probability rises with the predicted value through the table, so the evaluations behave as the average outcomes that Equation~\ref{eq:ODSE} defines. States in the lowest group succeed only $3.6\%$ of the time for the SAC reference and $0.1\%$ for the PPO reference, while the highest group reaches $86.2\%$ and $99.8\%$. These results justify that ODSE memory can learn the correct terminal outcome information.

\begin{table}[ht]
  \caption{AUC comparison between ODSE and the local reward on 100 routes of their reference agents. Local rewards are the same for SAC and PPO cases.}
  \label{semantic_table}
  \begin{center}
    \begin{small}
      \begin{sc}
        \begin{tabular}{lcccc}
          \toprule
          & \multicolumn{2}{c}{SAC} & \multicolumn{2}{c}{PPO} \\
          Score & AUC (state) & AUC (route) & AUC (state) & AUC (route) \\
          \midrule
          Local reward & 0.53 & 0.54 & 0.59 & 0.66 \\
          ODSE & 0.69 & 0.81 & 0.91 & 1.00 \\
          \bottomrule
        \end{tabular}
      \end{sc}
    \end{small}
  \end{center}
  \vskip -0.1in
\end{table}

Furthermore, our shaping is added on top of the semantic local reward. Although local reward is based on different external semantic approximations which are not ruled in [-1, 1], we can still compare our memory with the local reward at the same AUC ranking to check whether ODSE carries outcome information that the local reward does not. The results are shown in Table~\ref{semantic_table}. We can see the state-level AUCs of the local reward are both near 0.5, which shows that the local semantic reward cannot learn the terminal outcome very well. Instead ODSE ranks the outcomes better in both SAC and PPO cases, and decisively at the route level. This supports that ODSE adds outcome information that the local reward does not contain, which is a possible source of the improvement from our shaping.

\subsection{Supplementary for ODSE and PBRS Ablation}
\label{app:ODSE_PBRS}

\begin{figure*}[h]
\centering

\begin{subfigure}{\textwidth}
    \centering
    \includegraphics[width=0.8\linewidth, height=0.2\linewidth]{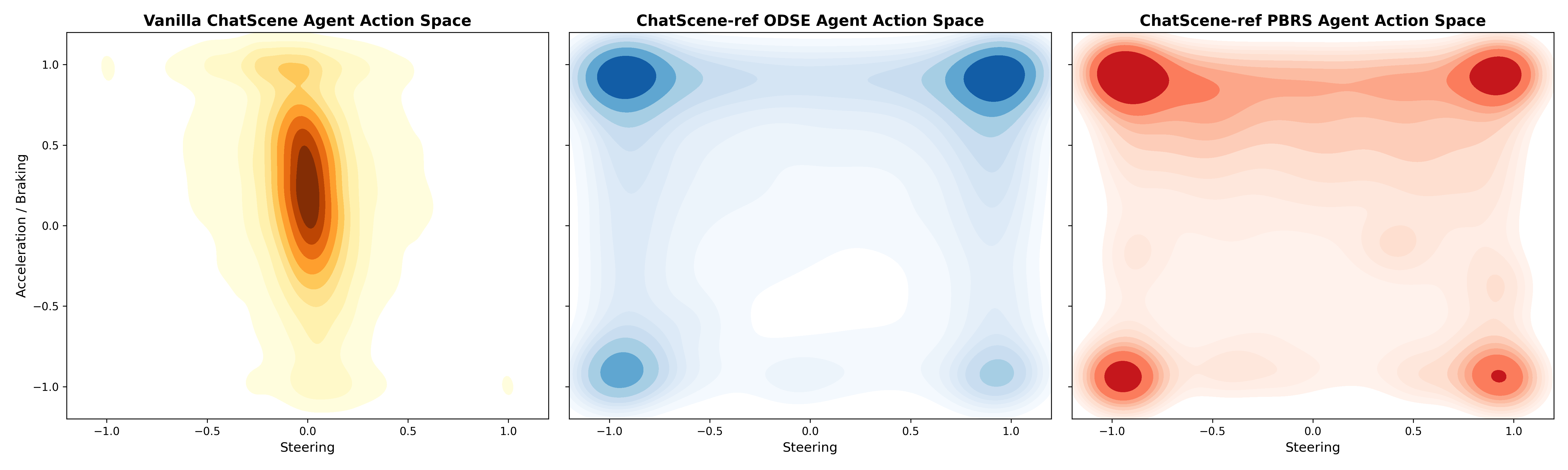}\hfill
    \caption{KDE action distribution of \textit{Vanilla ChatScene}, \textit{ChatScene-ref ODSE}, \textit{ChatScene-ref PBRS\_ODSE}. The x-axis denotes steering (0 corresponds to driving straight), and the y-axis denotes throttle (positive values represent acceleration, negative values represent braking).}
    \label{fig:ablation_chatscene_KDE}
\end{subfigure}

\begin{subfigure}{\textwidth}
    \centering
    \includegraphics[width=0.8\linewidth, height=0.2\linewidth]{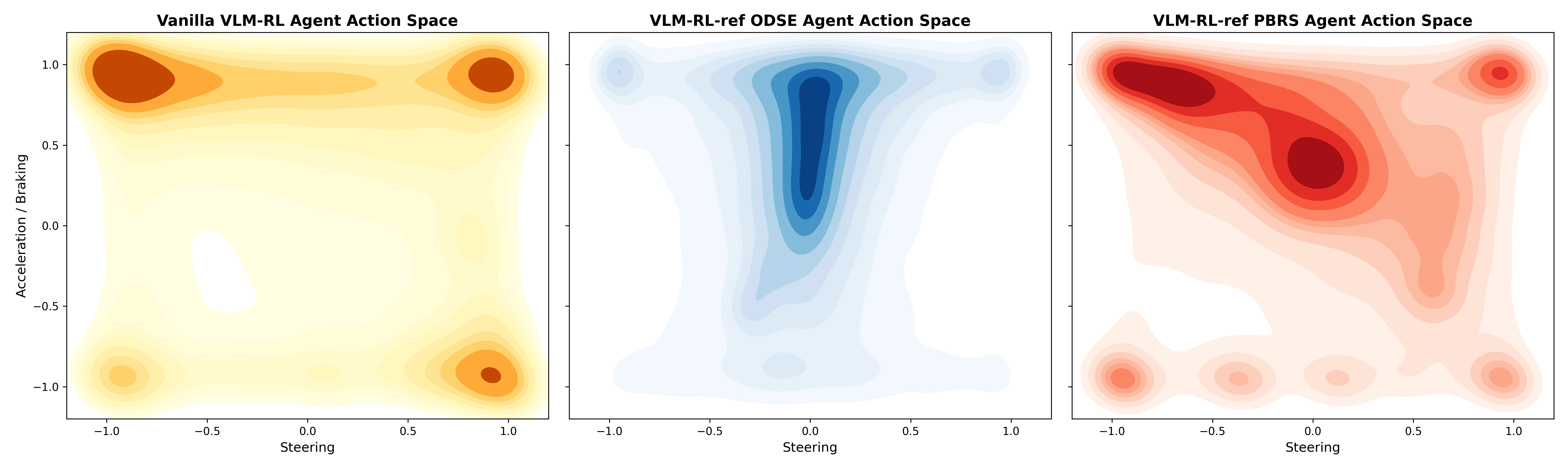}\hfill
    \caption{KDE action distribution of \textit{Vanilla VLM-RL}, \textit{VLM-RL-ref ODSE}, \textit{VLM-RL-ref PBRS\_ODSE}. The x-axis denotes steering (0 corresponds to driving straight), and the y-axis denotes throttle (positive values represent acceleration, negative values represent braking).}
    \label{fig:ablation_vlm_rl_KDE}
\end{subfigure}

\begin{subfigure}{\textwidth}
    \centering
    \includegraphics[width=0.8\linewidth, height=0.2\linewidth]{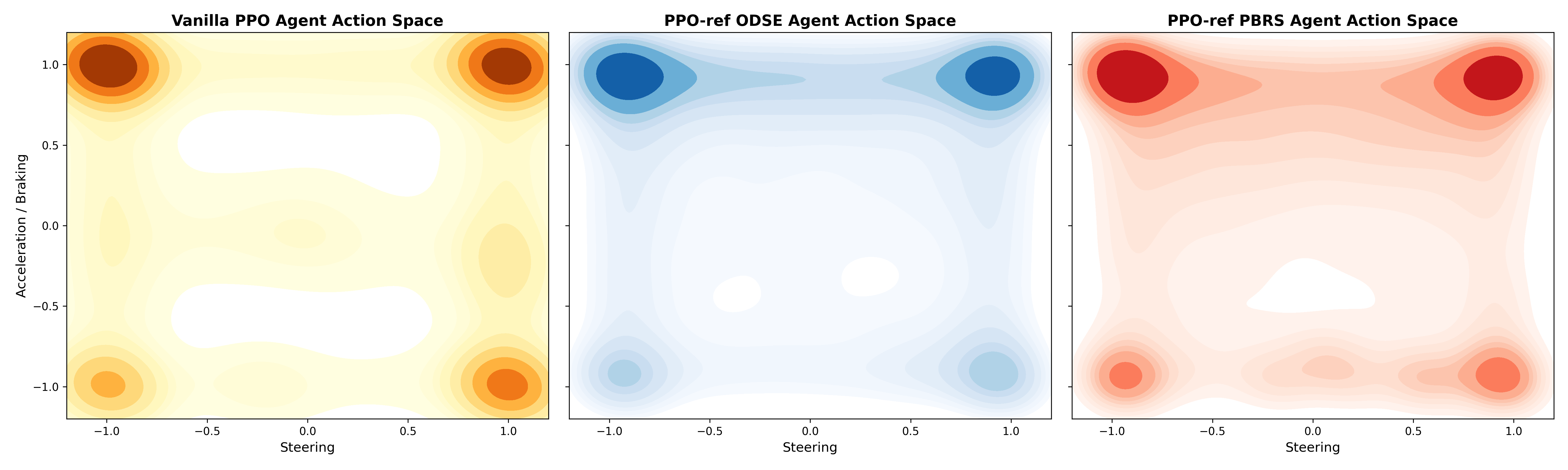}\hfill
    \caption{KDE action distribution of \textit{Vanilla PPO}, \textit{PPO-ref ODSE}, \textit{PPO-ref PBRS\_ODSE}. The x-axis denotes steering (0 corresponds to driving straight), and the y-axis denotes throttle (positive values represent acceleration, negative values represent braking).}
    \label{fig:ablation_ppo_KDE}
\end{subfigure}
\caption{Supplementary results for the ablation of ODSE and PBRS.}
\end{figure*}

In this section, we share the KDE action distribution comparison for \textit{ODSE} and \textit{PBRS\_ODSE} of \textit{PPO-ref}, \textit{ChatScene-ref}, and \textit{VLM-RL-ref} from Section~\ref{ablation_agent}. From Figure~\ref{fig:ablation_chatscene_KDE} and Figure~\ref{fig:ablation_vlm_rl_KDE}, we can easily see that the ODSEs learned from ChatScene and VLM-RL are also extracting different driving patterns to guide the training with PBRS, just like the one learned from vanilla SAC. However, the three distributions in Figure~\ref{fig:ablation_ppo_KDE} are quite similar to each other. After checking the recordings of the three agents, we find that while the vanilla PPO agent frequently drives off the track, both the \textit{PPO-ref ODSE} agent and the \textit{PPO-ref PBRS} agent can perform successful driving. This indicates that although varying action distributions correlate with distinct driving behaviors, similar distributions do not inherently guarantee comparable driving outcomes. This discrepancy underscores the need for a formal theoretical analysis to fully elucidate the underlying mechanics of the ODSE + PBRS framework.

\subsection{Direct Reuse of the Reference}
\label{app:reuse}

\begin{figure}[t]
\centering
\includegraphics[width=.65\linewidth]{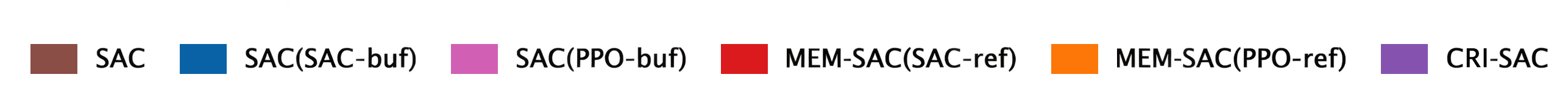}
\begin{subfigure}{\textwidth}
    \centering
    \includegraphics[width=0.15\textwidth]{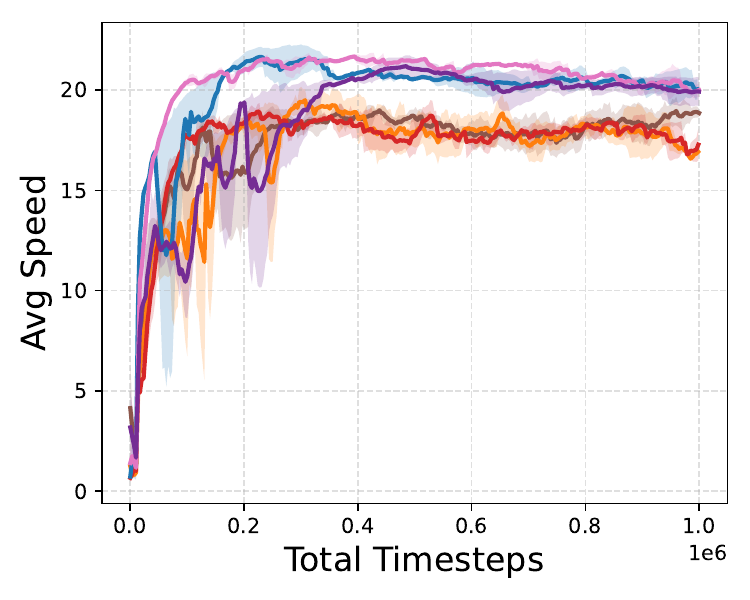}\hfill
    \includegraphics[width=0.15\textwidth]{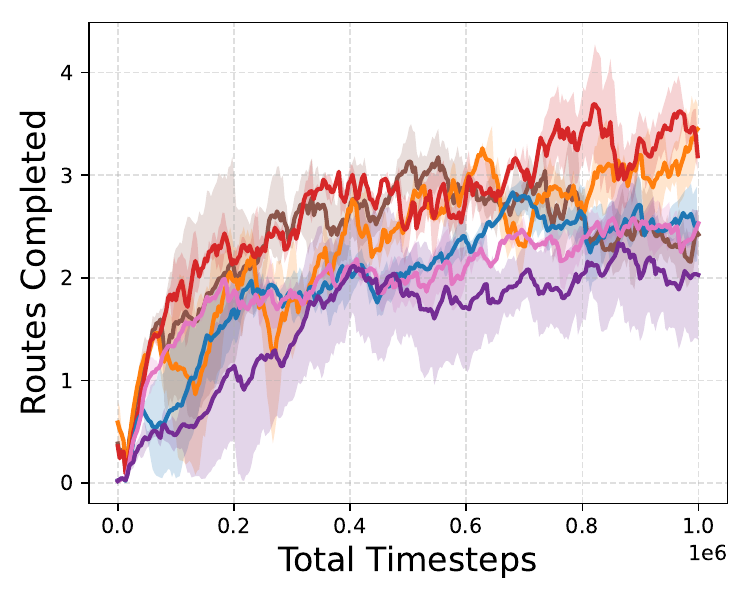}\hfill
    \includegraphics[width=0.15\textwidth]{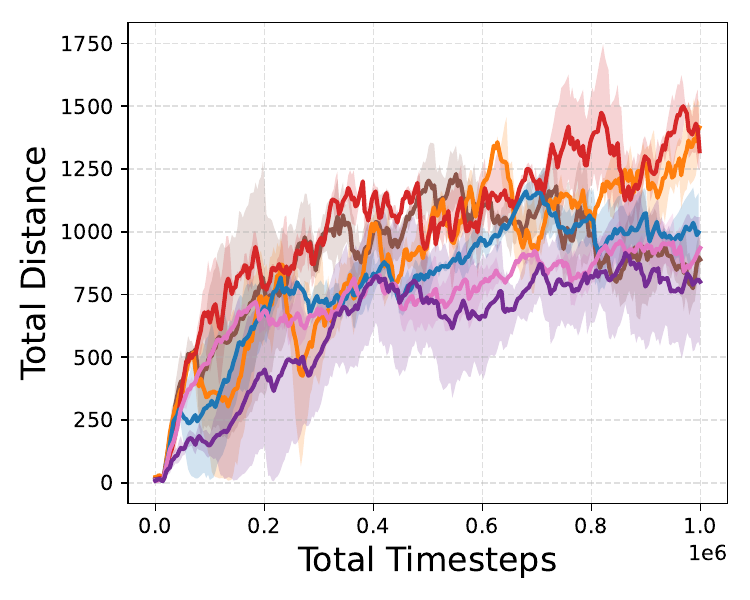}\hfill
    \includegraphics[width=0.15\textwidth]{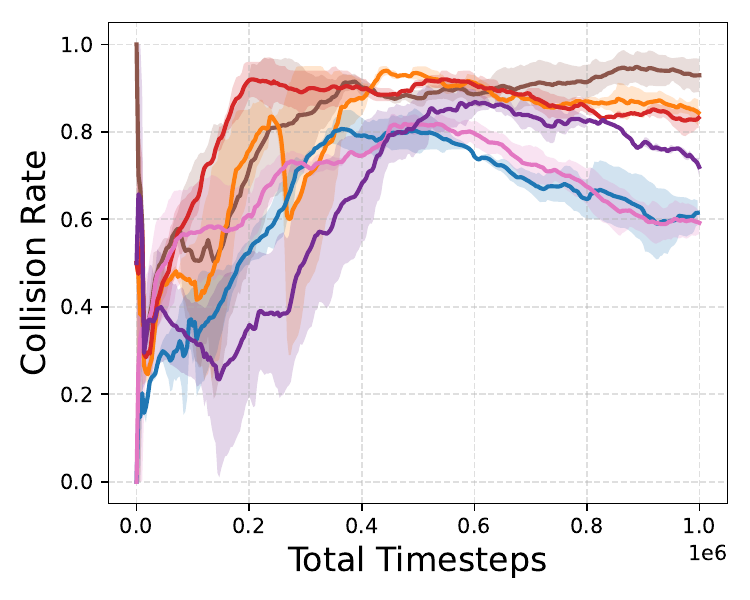}\hfill
    \includegraphics[width=0.15\textwidth]{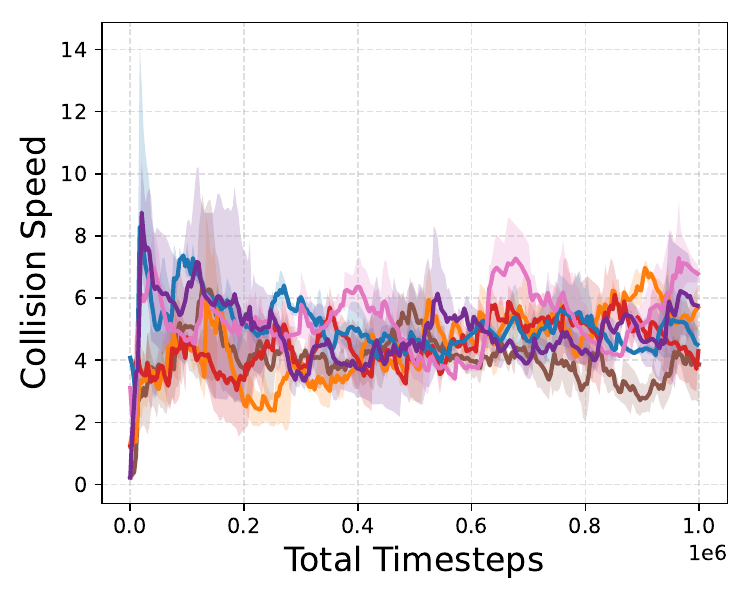}\hfill
    \includegraphics[width=0.15\textwidth]{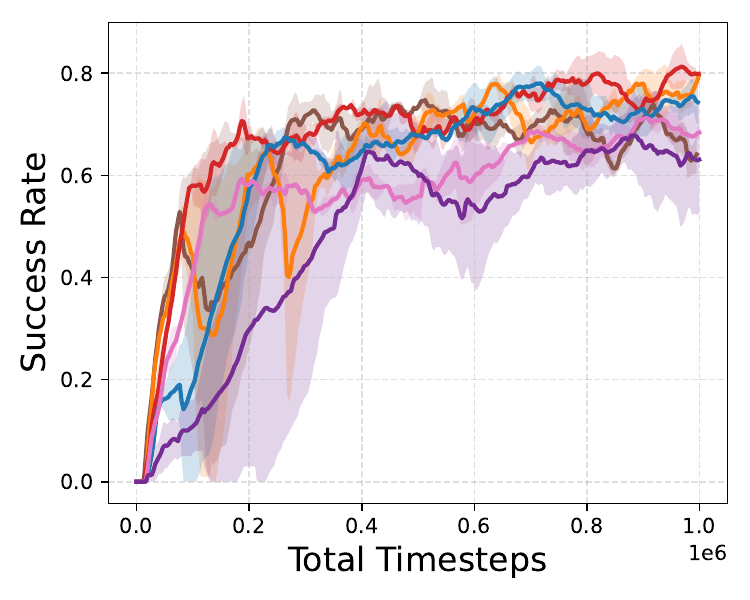}
\end{subfigure}
    \caption{Training performance of SAC with direct reference reuse compared with vanilla SAC and ODSE-based reward shaping. SAC(SAC-buf) and SAC(PPO-buf) mix reference transitions into each SAC minibatch with a fixed ratio of $p = 0.25$, using reference datasets collected by the SAC and PPO agents, respectively. CRI-SAC uses the calibrated critic of the SAC reference as the shaping potential. All methods follow the Q1 experimental setting. Details are shown in Table~\ref{tab:reference_replay}.}
    \label{fig:reference_replay}
\end{figure}

A natural alternative to learning an ODSE memory from the reference is to reuse the reference directly during policy optimization, and we examine whether the improvements obtained from ODSE can instead be achieved in this way. The first reuse replays the reference trajectories, which is possible for an off-policy learner such as SAC, whose updates can be performed using transitions generated by a different behavior policy. The second reuse takes the critic of the reference to replace the ODSE memory as the shaping potential.

For the first reference trajectory reuse, we maintain a reference buffer separately from the learner's online replay buffer. The reference buffer contains $5\times10^5$ environment steps collected by the same pre-trained reference agents used to train the ODSE memories in Q1, so the replay baseline and our method use the same reference source and reference-data budget. Each stored sample contains the reference agent's state, action, and transition information. Rather than retaining the reward received by the reference agent, we recompute the reward using the learning agent's local reward function, ensuring consistency with the learner's reward definition. At each SAC gradient update, a fraction $p=0.25$ of the minibatch is sampled from the reference buffer and the remaining $1-p$ is sampled from the learner's online replay buffer. We evaluate reference buffers generated by both the SAC and PPO reference agents from Q1, denoted as \textbf{SAC(SAC-buf)} and \textbf{SAC(PPO-buf)}, respectively. Since this mechanism relies on off-policy replay, it is evaluated only with SAC.

As shown in Figure~\ref{fig:reference_replay}, directly reusing the reference transitions provides a meaningful learning signal. Both reference-buffer variants reduce the collision rate from $0.94$ for vanilla SAC to $0.60$, and SAC(SAC-buf) also improves the success rate from $0.685$ to $0.738$. This confirms that the reference trajectories are informative even though they are off-policy with respect to the learning agent. However, collision rate alone does not fully characterize successful driving in this benchmark. Episodes can also terminate because the vehicle leaves the road or remains stationary, and therefore a lower collision rate does not necessarily imply more complete driving. This is also observed in our PPO experiments, where a policy that largely fails to drive can exhibit a deceptively low collision rate. Accordingly, CR should be considered together with the task-completion metrics. On the completion metrics, the two mechanisms show a different empirical profile. Both replay variants improve upon vanilla SAC to some extent, but MEM-SAC achieves larger gains in route completion, total traveled distance, and success rate. With the SAC reference, for example, direct replay reaches an SR of $0.738$, RC of $2.53$, and TD of $997$\,m, whereas MEM-SAC reaches $0.784$, $3.41$, and $1370$\,m, respectively. A similar difference is observed with the PPO reference data. The two approaches therefore exploit the same reference experience in different forms. Reference replay transfers the transitions themselves and lets the learner's critic evaluate these transitions under the learner's reward function. In contrast, ODSE first extracts an outcome-related state evaluation from the reference trajectories and transfers this learned evaluation to states visited by the learning agent through reward shaping. Empirically, direct transition reuse yields a larger reduction in collision rate in this experiment, whereas ODSE shaping yields larger improvements in the completion-related metrics. These observations suggest that the two mechanisms may capture complementary aspects of the reference experience rather than being interchangeable. Finally, reference replay is specific to off-policy learners that can train on transitions generated by another behavior policy. ODSE-based reward shaping does not have this restriction and can also be applied to on-policy learners. In Q1, applying ODSE shaping to PPO increases the success rate from $0.004$ to $0.518$. Thus, even when direct transition reuse is available for SAC, reward shaping provides a more general mechanism for transferring outcome-related information across learning algorithms.

For the second reference critic reuse, we extract a state value from the frozen SAC reference as $V(s) = \min_i Q_i(s, \mu(s))$, where $Q_i$ are the two critics of SAC and $\mu(s)$ is the action of the reference actor in the deterministic mode. Since $\mu(s)$ is the action the reference takes at $s$, this readout estimates the return the reference obtains from $s$, so it serves as a practical state value of the reference. Then the value is normalized to match the $[-1, 1]$ range of ODSE and replace ODSE to be the potential of PBRS.
 
As shown in Figure~\ref{fig:reference_replay}, this reuse does not reproduce the gains of our method. CRI-SAC reaches an SR of $0.641$, below vanilla SAC, with the largest variation across seeds, and its completion metrics are the lowest in the comparison (RC of $2.03$ and TD of $803$\,m). Its collision rate decreases to $0.76$, but as discussed above, CR must be read together with the completion metrics. The critic and the ODSE memory provide dense signals of the same potential form, and the difference lies in the content. The critic predicts the remaining discounted local rewards, while the ODSE predicts the route outcome, so reusing the reference's own value estimates does not substitute for the outcome information that the memory extracts.

\subsection{Experiment Details}

The details of the figures are provided on the subsequent pages.

\begin{table*}[h]
  \caption{Performance comparison between our method and baselines. For each seed, each metric is averaged over the final 10\% of training. We report the mean and standard deviation across seeds. The best results are marked in \textbf{bold}. PPO is excluded from this marking since it rarely drives.}
  \label{main_table}
  \begin{center}
    \begin{small}
      \begin{sc}
        \begin{tabular}{lccccccr}
          \toprule
          Model  & AS (km/h) $\uparrow$  & RC  $\uparrow$ & TD (m)  $\uparrow$ & CR  $\downarrow$ & CS (km/h) $\downarrow$ & SR  $\uparrow$ \\
          \midrule
          SAC    & \textbf{18.62$\pm$ 0.50} & 2.36$\pm$ 0.22 & 877.40$\pm$ 84.64 & 0.94$\pm$ 0.04 & 3.61$\pm$ 0.62 & 0.685$\pm$ 0.015 \\
          PPO & 16.27$\pm$ 0.04 & 0.20$\pm$ 0.04 & 19.72$\pm$ 2.45 & \textbf{0.08$\pm$ 0.04} & 10.63$\pm$ 1.40 & 0.004$\pm$ 0.001\\
          MEM-SAC & 17.53$\pm$ 0.18 & \textbf{3.41$\pm$ 0.17} & \textbf{1369.75$\pm$ 37.60} & 0.84$\pm$ 0.02 & 4.59$\pm$ 0.92 & \textbf{0.784$\pm$ 0.021}\\
          MEM-PPO & 18.60$\pm$ 0.13 & 1.53$\pm$ 0.03 & 539.59$\pm$ 22.05 & 0.99$\pm$ 0.00 & 3.88$\pm$ 0.25 & 0.518$\pm$ 0.012 \\
          ChatScene  & 16.60$\pm$ 0.13 & 1.86$\pm$ 0.09 & 621.48$\pm$ 18.92 & 0.74$\pm$ 0.10 & 8.81$\pm$ 0.13 & 0.567$\pm$ 0.011\\
          REvolve   & 17.77$\pm$ 0.01 & 1.17$\pm$ 0.11 & 343.04$\pm$ 32.52 & 0.73$\pm$ 0.06 & 9.01$\pm$ 0.41 & 0.418$\pm$ 0.021\\
          VLM-RL    & 18.59$\pm$ 0.63 & 3.15$\pm$ 0.36 & 1183.94$\pm$ 133.83 & 0.79$\pm$ 0.06 & \textbf{2.34$\pm$ 0.40} & 0.744$\pm$ 0.022\\
          LORD    & 18.30$\pm$ 1.74 & 2.14$\pm$ 0.09 & 766.30$\pm$ 41.28 & 0.92$\pm$ 0.00 & 8.71$\pm$ 2.18 & 0.610$\pm$ 0.006\\
          \bottomrule
        \end{tabular}
      \end{sc}
    \end{small}
  \end{center}
  \vskip -0.1in
\end{table*}

\begin{table*}[h]
  \caption{Performance comparison for the ablation of ODSE and PBRS. For each seed, each metric is averaged over the final 10\% of training. We report the mean and standard deviation across seeds.}
  \label{ablation_ODSE_table}
  \begin{center}
    \begin{small}
      \begin{sc}
        \begin{tabular}{lccccccr}
          \toprule
          Shaping Term  & AS (km/h) $\uparrow$  & RC  $\uparrow$ & TD (m)  $\uparrow$ & CR  $\downarrow$ & CS (km/h) $\downarrow$ & SR  $\uparrow$ \\
          \midrule
          Vanilla\_Local    & 18.62$\pm$ 0.50 & 2.36$\pm$ 0.22 & 877.40$\pm$ 84.64 & 0.94$\pm$ 0.04 & 3.61$\pm$ 0.62 & 0.685$\pm$ 0.015 \\
          ODSE & 19.09$\pm$ 1.79 & 1.91$\pm$ 0.54 & 678.59$\pm$ 245.27 & 0.94$\pm$ 0.05 & 4.84$\pm$ 1.01 & 0.570$\pm$ 0.093\\
          PBRS\_ODSE & 17.53$\pm$ 0.18 & 3.41$\pm$ 0.17 & 1369.75$\pm$ 37.60 & 0.84$\pm$ 0.02 & 4.59$\pm$ 0.92 & 0.784$\pm$ 0.021\\
          Sparse & 20.46$\pm$ 0.61 & 1.44$\pm$ 0.21 & 481.77$\pm$ 105.42 & 0.94$\pm$ 0.05 & 5.35$\pm$ 0.87 & 0.494$\pm$ 0.058\\
          PBRS\_Sparse & 19.71$\pm$ 0.52 & 1.83$\pm$ 0.34 & 652.18$\pm$ 144.06 & 0.97$\pm$ 0.01 & 5.24$\pm$ 0.98 & 0.578$\pm$ 0.062\\
          \bottomrule
        \end{tabular}
      \end{sc}
    \end{small}
  \end{center}
  \vskip -0.1in
\end{table*}

\begin{table*}[h]
  \caption{Performance comparison for the ablation of the two parts of our shaping. For each seed, each metric is averaged over the final 10\% of training. We report the mean and standard deviation across seeds.}
  \label{ablation_terminal_table}
  \begin{center}
    \begin{small}
      \begin{sc}
        \begin{tabular}{lccccccr}
          \toprule
          Variant  & AS (km/h) $\uparrow$  & RC  $\uparrow$ & TD (m)  $\uparrow$ & CR  $\downarrow$ & CS (km/h) $\downarrow$ & SR  $\uparrow$ \\
          \midrule
          ZT-SAC & 20.79$\pm$ 0.49 & 2.30$\pm$ 0.06 & 944.29$\pm$ 4.59 & 0.70$\pm$ 0.01 & 5.39$\pm$ 0.92 & 0.699$\pm$ 0.005\\
          TO-SAC & 21.80$\pm$ 0.02 & 2.01$\pm$ 0.26 & 805.70$\pm$ 103.76 & 0.81$\pm$ 0.08 & 4.95$\pm$ 1.53 & 0.656$\pm$ 0.028\\
          MEM-SAC & 17.53$\pm$ 0.18 & 3.41$\pm$ 0.17 & 1369.75$\pm$ 37.60 & 0.84$\pm$ 0.02 & 4.59$\pm$ 0.92 & 0.784$\pm$ 0.021\\
          \bottomrule
        \end{tabular}
      \end{sc}
    \end{small}
  \end{center}
  \vskip -0.1in
\end{table*}

\begin{table*}[h]
  \caption{Performance comparison for the ablation of local rewards. For each seed, each metric is averaged over the final 10\% of training. We report the mean and standard deviation across seeds.}
  \label{ablation_reward_table}
  \begin{center}
    \begin{small}
      \begin{sc}
        \begin{tabular}{lccccccr}
          \toprule
          Local Reward  & AS (km/h) $\uparrow$  & RC  $\uparrow$ & TD (m)  $\uparrow$ & CR  $\downarrow$ & CS (km/h) $\downarrow$ & SR  $\uparrow$ \\
          \midrule
          MEM-ChatScene & 17.53$\pm$ 0.82 & 2.70$\pm$ 0.73 & 1025.95$\pm$ 327.74 & 0.85$\pm$ 0.03 & 5.87$\pm$ 2.17 & 0.691$\pm$ 0.103\\
          ChatScene  & 16.60$\pm$ 0.13 & 1.86$\pm$ 0.09 & 621.48$\pm$ 18.92 & 0.74$\pm$ 0.10 & 8.81$\pm$ 0.13 & 0.567$\pm$ 0.011\\
          MEM-Sparse  & 0.05$\pm$ 0.05 & 0.02$\pm$ 0.01 & 0.56$\pm$ 0.50 & 0.01$\pm$ 0.00 & 3.23$\pm$ 0.32 & 0.000$\pm$ 0.000\\
          Sparse  & 6.92$\pm$ 6.83 & 0.04$\pm$ 0.03 & 3.76$\pm$ 2.97 & 0.04$\pm$ 0.02 & 6.90$\pm$ 3.79 & 0.000$\pm$ 0.000\\
          \bottomrule
        \end{tabular}
      \end{sc}
    \end{small}
  \end{center}
  \vskip -0.1in
\end{table*}
 
\begin{table*}[h]
  \caption{Performance comparison for the ablation of reference agents used for memory training. For each seed, each metric is averaged over the final 10\% of training. We report the mean and standard deviation across seeds.}
  \label{ablation_agent_table}
  \begin{center}
    \begin{small}
      \begin{sc}
        \begin{tabular}{lccccccr}
          \toprule
          Reference Agent  & AS (km/h) $\uparrow$  & RC  $\uparrow$ & TD (m)  $\uparrow$ & CR  $\downarrow$ & CS (km/h) $\downarrow$ & SR  $\uparrow$ \\
          \midrule
          SAC & 17.53$\pm$ 0.18 & 3.41$\pm$ 0.17 & 1369.75$\pm$ 37.60 & 0.84$\pm$ 0.02 & 4.59$\pm$ 0.92 & 0.784$\pm$ 0.021\\
          PPO & 17.42$\pm$ 0.56 & 3.10$\pm$ 0.31 & 1259.32$\pm$ 130.42 & 0.86$\pm$ 0.02 & 5.88$\pm$ 0.45 & 0.761$\pm$ 0.036\\
          ChatScene & 18.06$\pm$ 0.28 & 3.07$\pm$ 0.24 & 1164.69$\pm$ 73.70 & 0.91$\pm$ 0.01 & 4.45$\pm$ 2.02 & 0.741$\pm$ 0.019\\
          VLM-RL & 18.55$\pm$ 0.48 & 2.51$\pm$ 0.11 & 954.11$\pm$ 74.81 & 0.90$\pm$ 0.01 & 3.90$\pm$ 0.22 & 0.723$\pm$ 0.030\\
          \bottomrule
        \end{tabular}
      \end{sc}
    \end{small}
  \end{center}
  \vskip -0.1in
\end{table*}

\begin{table*}[h]
  \caption{Parameter analysis of 5 different shaping coefficients. For each seed, each metric is averaged over the final 10\% of training. We report the mean and standard deviation across seeds.}
  \label{parameter_epsilon_table}
  \begin{center}
    \begin{small}
      \begin{sc}
        \begin{tabular}{lccccccr}
          \toprule
          $\epsilon$  & AS (km/h) $\uparrow$  & RC  $\uparrow$ & TD (m)  $\uparrow$ & CR  $\downarrow$ & CS (km/h) $\downarrow$ & SR  $\uparrow$ \\
          \midrule
          0.1 & 18.44$\pm$ 0.47 & 2.56$\pm$ 0.03 & 980.73$\pm$ 74.85 & 0.94$\pm$ 0.01 & 3.59$\pm$ 1.35 & 0.683$\pm$ 0.011\\
          0.3 & 18.45$\pm$ 0.62 & 3.09$\pm$ 0.41 & 1201.93$\pm$ 159.21 & 0.93$\pm$ 0.02 & 2.84$\pm$ 0.44 & 0.711$\pm$ 0.005\\
          0.5 & 17.53$\pm$ 0.18 & 3.41$\pm$ 0.17 & 1369.75$\pm$ 37.60 & 0.84$\pm$ 0.02 & 4.59$\pm$ 0.92 & 0.784$\pm$ 0.021\\
          0.7 & 17.89$\pm$ 0.08 & 3.06$\pm$ 0.14 & 1244.27$\pm$ 37.15 & 0.85$\pm$ 0.02 & 4.17$\pm$ 0.35 & 0.774$\pm$ 0.033\\
          1.0 & 17.84$\pm$ 1.36 & 2.63$\pm$ 0.42 & 1137.87$\pm$ 207.27 & 0.86$\pm$ 0.05 & 4.27$\pm$ 0.09 & 0.721$\pm$ 0.056\\
          \bottomrule
        \end{tabular}
      \end{sc}
    \end{small}
  \end{center}
  \vskip -0.1in
\end{table*}
 
\begin{table*}[h]
  \caption{Parameter analysis of the total training steps of ODSE memory. For each seed, each metric is averaged over the final 10\% of training. We report the mean and standard deviation across seeds.}
  \label{parameter_memory_step_table}
  \begin{center}
    \begin{small}
      \begin{sc}
        \begin{tabular}{lccccccr}
          \toprule
          Steps  & AS (km/h) $\uparrow$  & RC  $\uparrow$ & TD (m)  $\uparrow$ & CR  $\downarrow$ & CS (km/h) $\downarrow$ & SR  $\uparrow$ \\
          \midrule
          1e5 & 19.62$\pm$ 0.29 & 2.63$\pm$ 0.71 & 1015.46$\pm$ 336.02 & 0.91$\pm$ 0.04 & 5.59$\pm$ 0.85 & 0.738$\pm$ 0.07\\
          3e5 & 18.28$\pm$ 0.21 & 2.92$\pm$ 0.39 & 1227.79$\pm$ 209.19 & 0.88$\pm$ 0.04 & 3.34$\pm$ 0.88 & 0.742$\pm$ 0.052\\
          5e5 & 17.53$\pm$ 0.18 & 3.41$\pm$ 0.17 & 1369.75$\pm$ 37.60 & 0.84$\pm$ 0.02 & 4.59$\pm$ 0.92 & 0.784$\pm$ 0.021\\
          7e5 & 18.59$\pm$ 0.51 & 3.07$\pm$ 0.29 & 1204.02$\pm$ 109.99 & 0.86$\pm$ 0.04 & 3.57$\pm$ 0.75 & 0.766$\pm$ 0.023\\
          1e6 & 18.75$\pm$ 0.29 & 2.84$\pm$ 0.08 & 1143.12$\pm$ 8.12 & 0.88$\pm$ 0.02 & 5.12$\pm$ 1.13 & 0.754$\pm$ 0.01\\
          \bottomrule
        \end{tabular}
      \end{sc}
    \end{small}
  \end{center}
  \vskip -0.1in
\end{table*}

\begin{table*}[h]
  \caption{Performance comparison between MEM-SAC, SAC, MEM-PPO and PPO trained in Town 1. For each seed, each metric is averaged over the final 10\% of training. We report the mean and standard deviation across seeds. The best results are marked in \textbf{bold}.}
  \label{town1_table}
  \begin{center}
    \begin{small}
      \begin{sc}
        \begin{tabular}{lccccccr}
          \toprule
          Model  & AS (km/h) $\uparrow$  & RC  $\uparrow$ & TD (m)  $\uparrow$ & CR  $\downarrow$ & CS (km/h) $\downarrow$ & SR  $\uparrow$ \\
          \midrule
          MEM-SAC & 20.54$\pm$ 0.12 & \textbf{2.42$\pm$ 0.29} & \textbf{1872.33$\pm$ 306.94} & 0.61$\pm$ 0.01 & \textbf{4.05$\pm$ 0.05} & \textbf{0.784$\pm$ 0.013}\\
          SAC    & \textbf{21.38$\pm$ 0.28} & 1.80$\pm$ 0.19 & 1336.93$\pm$ 147.87 & 0.80$\pm$ 0.07 & 4.95$\pm$ 1.21 & 0.642$\pm$ 0.042 \\
          MEM-PPO & 20.74$\pm$ 0.15 & 1.65$\pm$ 0.08 & 1147.44$\pm$ 45.51 & 0.91$\pm$ 0.03 & 5.51$\pm$ 1.37 & 0.558$\pm$ 0.01 \\
          PPO & 13.97$\pm$ 5.03 & 0.35$\pm$ 0.16 & 171.11$\pm$ 140.96 & \textbf{0.15$\pm$ 0.07} & 9.07$\pm$ 1.36 & 0.051$\pm$ 0.043\\
          \bottomrule
        \end{tabular}
      \end{sc}
    \end{small}
  \end{center}
  \vskip -0.1in
\end{table*}

\begin{table*}[h]
  \caption{Performance comparison between MEM-SAC, SAC, MEM-PPO and PPO trained in Town 3. For each seed, each metric is averaged over the final 10\% of training. We report the mean and standard deviation across seeds. The best results are marked in \textbf{bold}.}
  \label{town3_table}
  \begin{center}
    \begin{small}
      \begin{sc}
        \begin{tabular}{lccccccr}
          \toprule
          Model  & AS (km/h) $\uparrow$  & RC  $\uparrow$ & TD (m)  $\uparrow$ & CR  $\downarrow$ & CS (km/h) $\downarrow$ & SR  $\uparrow$ \\
          \midrule
          MEM-SAC & 15.98$\pm$ 1.24 & \textbf{1.06$\pm$ 0.21} & \textbf{648.82$\pm$ 112.84} & 0.29$\pm$ 0.02 & \textbf{6.13$\pm$ 1.18} & \textbf{0.417$\pm$ 0.051}\\
          SAC    & \textbf{16.85$\pm$ 1.34} & 0.82$\pm$ 0.01 & 504.44$\pm$ 19.28 & \textbf{0.23$\pm$ 0.02} & 7.30$\pm$ 0.85 & 0.33$\pm$ 0.015 \\
          MEM-PPO & 16.071$\pm$ 0.54 & 0.98$\pm$ 0.02 & 615.51$\pm$ 0.54 & 0.31$\pm$ 0.01 & 8.46$\pm$ 1.83 & 0.376$\pm$ 0.023 \\
          PPO & 14.38$\pm$ 0.12 & 0.49$\pm$ 0.28 & 286.13$\pm$ 170.80 & 0.24$\pm$ 0.05 & 8.17$\pm$ 0.21 & 0.113$\pm$ 0.111\\
          \bottomrule
        \end{tabular}
      \end{sc}
    \end{small}
  \end{center}
  \vskip -0.1in
\end{table*}

\begin{table*}[t]
    \centering
    \caption{Comparison between direct reuse of reference transitions and ODSE-based reward shaping in the Q1 setting. Reference-replay methods mix a fixed fraction $p=0.25$ of reference transitions into each SAC minibatch. Both approaches use the same $5\times10^5$-step reference datasets.}
    \label{tab:reference_replay}
    \begin{center}
    \begin{small}
    \begin{sc}
    \begin{tabular}{lcccccc}
        \toprule
        Model  & AS (km/h) $\uparrow$  & RC  $\uparrow$ & TD (m)  $\uparrow$ & CR  $\downarrow$ & CS (km/h) $\downarrow$ & SR  $\uparrow$ \\
        \midrule
        SAC & 18.62$\pm$0.50 & 2.36$\pm$0.22 & 877.40$\pm$84.64 & 0.94$\pm$0.04 & \textbf{3.61$\pm$0.62} & 0.685$\pm$0.015 \\
        SAC(SAC-buf) & \textbf{20.24$\pm$0.60} & 2.53$\pm$0.10 & 997.38$\pm$65.14 & \textbf{0.60$\pm$0.06} & 4.86$\pm$0.67 & 0.738$\pm$0.006 \\
        SAC(PPO-buf) & \textbf{20.24$\pm$0.43} & 2.46$\pm$0.09 & 917.37$\pm$58.09 & \textbf{0.60$\pm$0.04} & 6.26$\pm$1.08 & 0.695$\pm$0.017 \\
        MEM-SAC(SAC-ref) & 17.53$\pm$0.18 & \textbf{3.41$\pm$0.17} & \textbf{1369.75$\pm$37.60} & 0.84$\pm$0.02 & 4.59$\pm$0.92 & \textbf{0.784$\pm$0.021} \\
        MEM-SAC(PPO-ref) & 17.42$\pm$0.56 & 3.10$\pm$0.31 & 1259.32$\pm$130.42 & 0.86$\pm$0.02 & 5.88$\pm$0.45 & 0.761$\pm$0.036 \\
        CRI-SAC & 20.04$\pm$0.59 & 2.03$\pm$0.54 & 803.24$\pm$239.48 & 0.76$\pm$0.00 & 5.31$\pm$1.34 & 0.641$\pm$0.104 \\
        \bottomrule
    \end{tabular}
    \end{sc}
    \end{small}
  \end{center}
  \vskip -0.1in
\end{table*}

% \clearpage
% % \newpage
% \input{checklist.tex}

\end{document}